\documentclass[journal,10pt,letterpaper]{IEEEtran}
\usepackage[T1]{fontenc}
\usepackage[utf8]{inputenc}
\usepackage{newtxtext,newtxmath}
\usepackage{cite,graphicx,booktabs,array,multirow,tabularx}
\usepackage{amsmath,bm}
\usepackage{microtype,placeins}
\usepackage[table]{xcolor}
\usepackage{url,fancyhdr}
\usepackage[pass]{geometry}
\usepackage[hidelinks]{hyperref}
\graphicspath{{figures/}}

\newcommand{\unit}{\operatorname{norm}}
\newcommand{\tr}{\operatorname{tr}}

\makeatletter
\renewcommand\subsection{\@startsection{subsection}{2}{\z@}{1.65ex plus .8ex minus .4ex}{.55ex plus .3ex}{\normalfont\normalsize\itshape}}
\makeatother
\begin{document}
\setlength{\abovedisplayshortskip}{2pt}
\setlength{\belowdisplayshortskip}{3pt}
\setlength{\textfloatsep}{8pt plus 2pt minus 2pt}
\setlength{\floatsep}{7pt plus 2pt minus 2pt}
\setlength{\dbltextfloatsep}{9pt plus 2pt minus 2pt}
\setlength{\abovedisplayskip}{5pt plus 1pt minus 1pt}
\setlength{\belowdisplayskip}{5pt plus 1pt minus 1pt}
\bstctlcite{bstcontrol}
\title{IDS: Unsupervised Subspace Calibration for\\Cross-Domain Vehicle Re-Identification}
\author{Yu Wang and Hongyu Yang\\
\small E-mail: \href{mailto:wangyu@cn-es.com}{wangyu@cn-es.com}; \href{mailto:yanghongyu@cn-es.com}{yanghongyu@cn-es.com}%
\thanks{Yu Wang and Hongyu Yang are with Huahuan (Yunnan) Technology Co., Ltd., Yunnan, China.}}
\markboth{Wang and Yang: IDS for Vehicle Re-Identification}{Wang and Yang: IDS for Vehicle Re-Identification}
\maketitle
\begin{abstract}
Can a vehicle retrieval system trained on one dataset improve its rankings on another without labeled target images? We study cross-dataset transfer with encoders trained on VeRi-776 or VeRi-Wild and frozen at deployment. Two intuitive criteria can mislead calibration. In 53 of 54 model--target comparisons, four directions together supported above-chance retrieval yet reduced mean average precision (mAP) when restored to the full descriptor. Reweighting image pairs reduced the weight on incorrect matches from 74.68\% to 66.84\% but lowered mAP by 0.157 percentage points. We derive a condition for cosine-ranking reversal and separate estimation error due to incomplete coverage of same-vehicle changes from contamination by incorrect pairs. Our identity-discriminative subspace calibration (IDS) framework fits a projection from 400 target crops without using identity or camera labels. In IDS-Net, four branches nominate pairs offline and one supplies the retrieval vector. Across seven model configurations, six transfer directions and three seeds, IDS raised mAP from 32.947\% to 34.927\% without target retraining. It improved 109 of 126 transfers but reduced mAP in all 48 in-domain controls. Across three fixed-camera development targets (RoundaboutHD, VRIC and CityFlow-ReID), IDS-Net achieved 53.916\% mean cross-dataset mAP versus 52.221\% for raw features and 53.482\% for equal-weight neighbor projection. Single-head IDS (IDS-S) outperformed a camera-label baseline removing the same number of directions in all 36 fixed-camera diagnostic comparisons. In a prespecified nighttime test on NiVe1303, four-head voting without enhancement improved mAP by 0.047 percentage points over IDS-S.
\end{abstract}

\section{Introduction}\label{sec:intro}
\IEEEPARstart{V}{ehicle} re-identification (ReID) ranks images in a gallery by their similarity to a query vehicle. A wrong match across cameras can distort a travel-time estimate~\cite{laneTravelTime,huangTravelTime}. How can an operator adapt a trained system to a new site before anyone verifies which images show the same vehicle?

Consider a red sedan seen from two angles. Color can eliminate most of the gallery yet favor a different red sedan over the true match. A second difficulty arises when estimating which features change between views. Two nearly identical rear views may be easy to match but reveal little about the change from a rear to a side view. The calibration problem is to find variation that hurts the ranking and to sample pairs that expose that variation.

\begin{figure*}[t]
\centering\includegraphics[width=.98\textwidth]{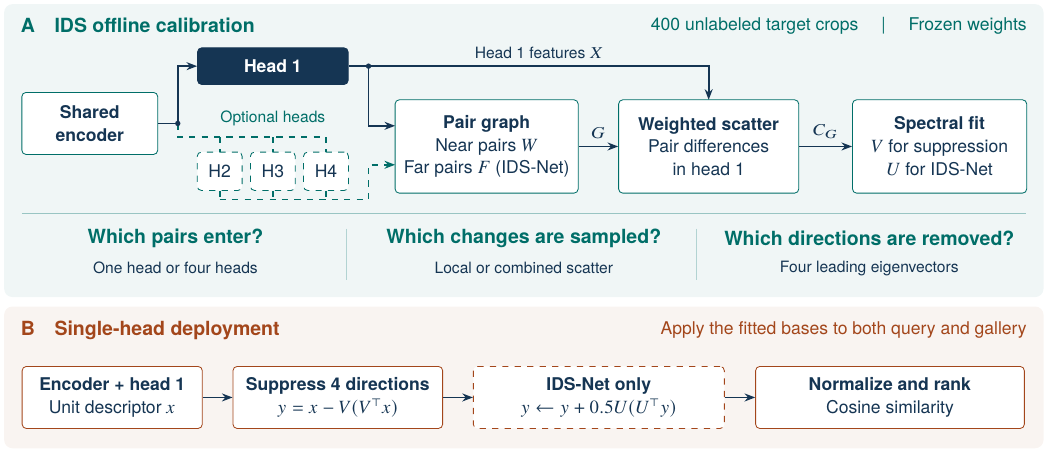}
\caption{IDS architecture. The graph determines which variations the projection sees. Head 1 supplies all coordinates. Optional heads 2--4 contribute only to pair selection and weighting. Dashed modules are optional. The same fitted map transforms query and gallery features.}

\label{fig:arch}
\end{figure*}

Our approach is identity-discriminative subspace calibration (IDS). We train on VeRi-776 or VeRi-Wild and evaluate on a different dataset. IDS adapts the retrieval vector while keeping the encoder frozen. From 400 unlabeled vehicle crops, we select pairs in which each image ranks among the other's five nearest neighbors. Several output branches (heads) can nominate pairs offline. We measure their differences in head one and transform only that head's features for search (Fig.~\ref{fig:arch}).

\begin{table}[t]
\caption{Cross-domain retrieval with frozen encoders. Each row compares raw and calibrated mAP (\%) over six transfer directions and three seeds. Wins count positive changes before rounding.}
\label{tab:transfergrid}\centering\footnotesize
\begin{tabular*}{\columnwidth}{@{\extracolsep{\fill}}lrrrr@{}}
\toprule
Source model & Raw & IDS & Gain (pp) & Wins\\\midrule
DINOv3, joint &37.690&\textbf{39.381}&+1.691&15/18\\
DINOv3, split losses &35.377&\textbf{37.425}&+2.048&16/18\\
DINOv2, single &38.977&\textbf{42.242}&\textbf{+3.265}&18/18\\
ResNet-50 + attention &26.016&\textbf{28.155}&+2.139&18/18\\
DINOv2 + DINOv3 &38.361&\textbf{41.119}&+2.758&18/18\\
CLIP, single &26.296&\textbf{28.324}&+2.028&18/18\\
CLIP, joint &\textbf{27.914}&27.844&$-0.070$&6/18\\\midrule
Overall &32.947&\textbf{34.927}&\textbf{+1.980}&109/126\\\bottomrule
\end{tabular*}
\end{table}

\begin{table}[t]
\caption{Calibration by deployment setting. Gains in mAP and rank-1 accuracy (R1) are in percentage points (pp). Wins refer to mAP. VehicleX results include development and final checkpoints.}
\label{tab:domainshift}\centering\footnotesize\setlength{\tabcolsep}{3pt}
\begin{tabular*}{\columnwidth}{@{\extracolsep{\fill}}lrrrrr@{}}
\toprule
Setting &Raw mAP&IDS mAP&$\Delta$ mAP&$\Delta$ R1&Wins\\\midrule
In-domain&\textbf{81.600}&81.333&$-0.268$&$-0.160$&0/48\\
Cross-domain&32.947&\textbf{34.927}&+1.980&+1.184&109/126\\
Synthetic to real&26.327&\textbf{26.770}&+0.443&$-0.008$&24/24\\\bottomrule
\end{tabular*}
\end{table}

Across seven source models, IDS improved mean average precision (mAP) in 109 of 126 cross-domain evaluations (Table~\ref{tab:transfergrid}). All 72 transfers with DINOv2, ResNet-50, the dual encoder or single-head CLIP improved. All 48 in-domain controls declined. A single DINOv2 head gained 3.265 percentage points (pp).

On RoundaboutHD, VRIC and CityFlow-ReID, IDS-Net averaged 53.916\% mAP, 0.434 pp above equal-weight nuisance attribute projection (NAP). Table~\ref{tab:gl} isolates the effects of voting and enhancement.

Two observations explain why we evaluate calibration by the rankings it changes. In 53 of 54 comparisons, the removed coordinates retrieved above chance in isolation yet lowered mAP when restored. In a separate intervention on the same 54 model--target combinations, increasing the weight share of correct pairs increased scatter error in every case. We test whether agreement between local and global variation offers an unlabeled signal for prioritizing directions.

Our contributions address three parts of this problem.
\begin{enumerate}
\item \textbf{Ranking.} We derive when a feature reverses a match and identify directions that distinguish vehicles yet reduce retrieval accuracy.
\item \textbf{Geometry.} We locate these effects in the spectrum and test how rotating a basis changes individual and joint deletion effects.
\item \textbf{Calibration.} We use unlabeled pair scatter to select a single-head projection, separate pair coverage from contamination and test an offline graph choice at night.
\end{enumerate}

\section{Related Work}
\subsection{Complementarity in vehicle retrieval}
Part alignment~\cite{pven}, transformer encoders~\cite{transreid} and complementary branches~\cite{mbr} address variation across observations of a vehicle. Joint training changes what each branch learns. Concatenation changes the score at inference. A normalization layer can further change which neighbors are retrieved from a fixed checkpoint~\cite{bnneck}. Our previous experiments on branch design~\cite{priorstudy} motivate keeping the output interface fixed throughout a comparison. IDS holds the deployed branch fixed. We evaluate auxiliary votes separately to distinguish the effect of graph construction from that of joint training.

\subsection{Projection and metric estimation}
Weighted nuisance attribute projection (NAP) estimates directions of variation from weighted differences and removes their span~\cite{nap}. Cross-view quadratic discriminant analysis (XQDA) compares within- and between-class statistics to learn a metric~\cite{xqda}. In image retrieval, whitening reduces the influence of correlated features~\cite{whiten,jegouChum}. For word vectors, All-but-the-Top removes dominant directions after centering~\cite{abtt}, while conceptor negation attenuates them continuously~\cite{conceptorNeg}. In dense text retrieval, dimension importance estimation (DIME) selects coordinates for each query~\cite{dime}. We instead estimate one subspace per site and measure how restoring it changes vehicle rankings.

IDS uses weighted NAP. IDS-GL combines a complete graph and a local graph after normalizing each scatter by its trace. Equal NAP assigns unit weight to reciprocal top-five pairs from head one. Verified NAP uses labeled same-vehicle pairs. Both remove four directions. Comparing Equal NAP with IDS-S isolates rank weighting on fixed pairs.

\subsection{Neighborhood evidence and target adaptation}
Feature calibration can aid clustering~\cite{cali}. Reciprocal re-ranking~\cite{reranking} revises distances using the query and gallery. For place recognition, Li et al. use coverage and agreement across visual vocabularies to calibrate aggregation~\cite{tfa}. GeoLIFT studies whitening and batch-level matching separately~\cite{geolift}. DART$^3$~\cite{dart3} optimizes affine parameters at test time for cameras or inferred camera groups. IDS fits a shared projection on a separate set of unlabeled crops, discards the graph and processes individual queries without camera assignments or optimizer updates. We test whether more accurate pairings also improve the estimated scatter.

Zhou et al.~\cite{dlvl2024} and Nguyen et al.~\cite{corev2} adapt VehicleID models by training on unlabeled target data. They report 37.8\% and 49.5\% mAP on VeRi-776 and 31.4\% and 40.2\% on VeRi-Wild Small, respectively. Our sources differ (S38). We isolate calibration gains by holding each encoder fixed.

\section{From Ranking Reversals to Unlabeled Calibration}\label{sec:method}
A feature direction is a unit vector $v$. The coordinate $v^\top x$ measures how much of descriptor $x$ lies along it. Several orthogonal directions span a subspace. Suppression removes the projection onto that space. Enhancement increases its weight.

\subsection{When does a useful feature reverse a match?}

Let $x_i\in\mathbb R^d$ denote the unit descriptor of image $i$. For any orthonormal basis $V\in\mathbb R^{d\times k}$, define $P=VV^\top$, $a_i=V^\top x_i$, $b_i=(I-P)x_i$ and $\rho_i=\|b_i\|_2$. Write $\unit(b)=b/\|b\|_2$ for nonzero vectors. For query $q$ and gallery item $g$, orthogonality gives
\begin{equation}
s(q,g)=a_q^\top a_g+\rho_q\rho_g\,s_\perp(q,g),
\label{eq:split}
\end{equation}
where $s_\perp(q,g)=\unit(b_q)^\top\unit(b_g)$. Thus removing a subspace and computing cosine similarity changes both an additive score and an item-specific scale.

For a same-vehicle match $p$ (positive) and a different vehicle $n$ (negative), let $m_\perp=s_\perp(q,p)-s_\perp(q,n)$. If $m_\perp>0$, restoring the deleted component reverses this ordering exactly when
\begin{align}
 a_q^\top(a_n-a_p) &> \rho_q\big[\rho_p s_\perp(q,p)\nonumber\\
 &\hspace{3.8em}-\rho_n s_\perp(q,n)\big].
\label{eq:flip}
\end{align}
With both residual norms equal to 0.9, a residual margin of 0.02 contributes only 0.0162 to the original margin. A projected advantage of 0.02 for the negative reverses the pair.

Average precision (AP) averages precision at the ranks of all valid matches. Let $M$ be mean AP across queries in percent and $M_0$ its expectation under random permutations. Standalone value measures retrieval above chance. Marginal value measures the change when the subspace is restored.
\begin{align}
D_{\rm alone}&=M(\unit(a))-M_0,\nonumber\\
D_{\rm add}&=M(x)-M(\unit(b)).
\label{eq:marg}
\end{align}
Here normalization acts per image. For a query with $N>1$ valid gallery items, $m$ positives and $H_N=\sum_{j=1}^N 1/j$, random expected AP on a unit scale is
\begin{equation}
\frac{1}{N}\left[H_N+\frac{m-1}{N-1}(N-H_N)\right].
\end{equation}
Indeed, conditional on a positive at rank $j$, the expected count of earlier positives is $(j-1)(m-1)/(N-1)$. Summing the expected precision contributions gives the expression. We average over valid queries and convert to percent. A positive $D_{\rm alone}$ and negative $D_{\rm add}$ can coexist. Neither statistic is available when calibrating an unlabeled site.

\subsection{From a labeled margin to an unlabeled proxy}
For any unit direction $v$, its contribution to the raw margin is
\begin{equation}
 \Delta_v
 = (v^\top x_q)\,[v^\top(x_p-x_q)-v^\top(x_n-x_q)] .
\label{eq:direction}
\end{equation}
A large change between views of the same vehicle can favor a closer impostor along $v$. We can estimate the size of local changes without knowing which competitor will win. We substitute reciprocal neighbors for candidate same-vehicle pairs and measure squared differences along each direction. This omits the signed query factor and the competitor term in~\eqref{eq:direction}. A large value therefore identifies a candidate for suppression, with no guarantee that suppression helps. Section~\ref{sec:mechanism} checks the approximation against verified pairs.

\subsection{Constructing the graph without identity labels}
In the matched comparison, IDS-S and global--local IDS (IDS-GL) use one head. Vote and IDS-Net use four heads to build the graph. For $n=400$ crops let $x_i^{(h)}$ be the unit descriptor from head $h$. Rank neighbors by the mean cosine over $H$ heads
\begin{equation}
S_{ij}=H^{-1}\sum_{h=1}^H (x_i^{(h)})^\top x_j^{(h)} .
\end{equation}
The rank $r_{ij}$ is the one-based position of $j$ for query $i$, excluding self and breaking ties by input order. Each head votes for its five nearest images. Let $v_{ij}$ count votes for $j$ given $i$. The near graph has weights
\begin{align}
W_{ij}&=\frac{\mathbf{1}\{\max(r_{ij},r_{ji})\leq5\}}{\sqrt{r_{ij}r_{ji}}}\,c_{ij},\label{eq:w}\\
c_{ij}&=\begin{cases}
1,&H=1,\\
0.1+(v_{ij}+v_{ji})/8,&H=4.
\end{cases}\nonumber
\end{align}
A reciprocal first neighbor receives five times the rank weight of a reciprocal fifth neighbor at the same vote count. The offset preserves an edge supported by averaged similarities even if individual top-five lists disagree. For enhancement we define $F_{ij}=1$ when $S_{ij}$ is strictly below the median of both its row and its column, and zero otherwise. Medians use the full similarity matrix. Neither graph asserts known matches.
To test the effect of concentrating weight on close pairs, we vary only the edge weights (IDS-D). Let $t_i$ be the fifth-neighbor similarity. On reciprocal edges set
\begin{equation}
 b_{ij}=\frac{S_{ij}-t_i}{1-t_i+10^{-7}},\quad
 W^D_{ij}=W_{ij}\left(0.05+\frac{b_{ij}+b_{ji}}2\right).
\end{equation}
The offset retains boundary pairs. Density weighting (IDS-D) replaces $W$ by $W^D$ without enhancement. D1 uses one head and D4 uses four (supplementary pages S9--S11 and S20).

\subsection{Fitting in one branch}
Let $X$ contain centered calibration descriptors from branch one as rows. Form an orthonormal basis $Q$ for their span from the eigendecomposition of $XX^\top$, keeping eigenvalues above $10^{-7}$. Write $Z=XQ$ and $r=\dim(\operatorname{span}(X^\top))$ after thresholding. For a symmetric matrix of pair weights $G$, scatter sums the outer products of pair differences with weights $G_{ij}$. We normalize by its trace
\begin{align}
T_G &= Z^\top(\operatorname{diag}(G\mathbf{1})-G)Z \nonumber\\
&=\sum_{i<j}G_{ij}(z_i-z_j)(z_i-z_j)^\top,\\
C_G &= T_G/\tr(T_G).
\end{align}
The vectors $z_i$ are columns corresponding to rows of $Z$. Let $E$ hold the four largest eigenvectors of $C_W$. We set $V=QE$. To see the objective, expand
\begin{equation}
\max_{E^\top E=I_4}\ \sum_{i<j}W_{ij}\|E^\top(z_i-z_j)\|^2.
\label{eq:obj}
\end{equation}
In the eigenbasis of $T_W$ the objective is a sum of eigenvalues weighted by diagonal entries of a rank-four projector. These weights lie in $[0,1]$ and sum to four. Assigning unit weight to the four largest eigenvalues attains the maximum. This guarantees maximal captured edge energy for the chosen graph. It does not guarantee a gain in AP. If the edges connect look-alike vehicles, the maximizer may erase useful distinctions.

\subsection{IDS-GL: balancing the two sources of variation}
For $H=1$, let $C_W$ be the local matrix above. Set $C_0=Z^\top Z/\tr(Z^\top Z)$. The centered rows satisfy
\begin{equation}
 \sum_{i<j}(z_i-z_j)(z_i-z_j)^\top=n Z^\top Z.
\end{equation}
Thus $C_0$ is the trace-normalized scatter of the complete graph. IDS-GL solves
\begin{align}
 C_\alpha&=\alpha C_0+(1-\alpha)C_W,\quad\alpha=1/2,\\
 E_\alpha&=\arg\max_{E^\top E=I_4}\tr(E^\top C_\alpha E),\quad
 V_\alpha=QE_\alpha,\\
 f_{\rm GL}(x)&=\unit\big(x-V_\alpha(V_\alpha^\top x)\big).
 \label{eq:gl}
\end{align}
Each trace-normalized matrix contributes equally before eigendecomposition. At $\alpha=0$ we recover IDS-S. At $\alpha=1$, principal component analysis (PCA) removes the four highest-variance directions while retaining 2048 coordinates (PCA-Remove). In contrast, PCA-Compress retains the leading 64, 128 or 256 coordinates. We chose the equal mixture retrospectively.

\subsection{IDS-Net and its graph-only ablation}
For full IDS-Net we also solve
\begin{equation}
C_F u=\lambda(C_W+0.1 I_r/r)u .
\end{equation}
We take the 16 largest generalized eigenvectors, orthonormalize them by QR factorization and map them back to head one with $Q$ to obtain $U$. The implementation rejects zero-trace scatters and requires at least 16 eigenvalues above $10^{-8}$ for this fit. It uses double precision for fitting. Full-length retrieval uses uncentered unit vectors.

\subsection{What is deployed?}
The settings $(H,\alpha,\beta)$ specify the number of calibration heads, global scatter weight and enhancement strength. With suppression basis $V_{H,\alpha}$ the deployed map is
\begin{equation}
 f_{H,\alpha,\beta}(x)=\unit\big((I+\beta UU^\top)
 (I-V_{H,\alpha}V_{H,\alpha}^\top)x\big).
\end{equation}
IDS-S uses $(1,0,0)$, IDS-GL uses $(1,1/2,0)$ and IDS-Net uses $(4,0,1/2)$. Vote uses $(4,0,0)$ to isolate graph construction. When $\beta=0$ we can omit $U$. For IDS-Net the two steps are
\begin{align}
y&=x-V(V^\top x),\\
f(x)&=\unit\!\left(y+0.5U(U^\top y)\right).\label{eq:full}
\end{align}
Since $U$ and $V$ need not be orthogonal to each other, enhancement can restore suppressed components. We therefore apply suppression first. In older tests the graph used every available head. Suppression alone then means IDS-S for a single-head model and Vote for a four-head model.

The graph requires $O(Hn^2d)$ similarity work and $O(Hn^2)$ score storage. The reduced eigensystems have at most $n-1$ dimensions. No dense $d\times d$ map is required online. With $d=2048$, four 32-bit floating-point (FP32) columns occupy 32 KiB and both bases occupy 160 KiB. Each indexed vector remains 8192 bytes. Changing the bases requires reprojecting the gallery if raw descriptors remain available, or re-encoding it otherwise.

\section{Evaluation Design}\label{sec:protocol}
\subsection{Source models and target comparisons}
Tables~\ref{tab:transfergrid} and~\ref{tab:domainshift} use a separate retrospective evaluation. Models trained on VeRi-776 or VeRi-Wild transfer to the other dataset, VRIC and an internal CityFlow-ReID split. We average 20 fits of 400 target training images per checkpoint, then weight directions and seeds equally. The graph uses one, two or four heads. We suppress four directions and enhance 16 in the first head. Single and joint CLIP (contrastive language--image pretraining)~\cite{clip} use one and four heads. The attention model follows Almeida et al.~\cite{mbr}. Split losses assign classification and metric learning to separate branches. S36--S38 detail the controls.

The original experiments use 18 development checkpoints~\cite{benchmark}. On VeRi-776~\cite{veri} and original VeRi-Wild~\cite{veriwild}, we trained DINOv2 ViT-B/14~\cite{dinov2,vit}, DINOv3 ConvNeXt-Base~\cite{dinov3,convnext} and its four-head variant with seeds 2027, 3407 and 7777. Table~\ref{tab:opening} uses the 12 DINOv3 checkpoints (S29--S30)~\cite{wildtwo,vehiclex,detrac,mtmc}. S1 trains one head. J4 trains four and reads either the first (J4-S) or their concatenation (J4-C).

For DINOv3, Adam~\cite{adam} updates the last two stages after 20 warm-up epochs. Seven devices each process 64 images with local triplet mining~\cite{triplet}. J4-S reads the first convolutional path before final normalization (2048 coordinates, FP32).

The main application covers RoundaboutHD~\cite{roundhd}, VRIC~\cite{vric} and CityFlow-ReID~\cite{cityflow,aic}. VRU~\cite{vru} and VRAI~\cite{vrai} test transfer to aerial imagery. All use the same calibration rule within each arm.

\textbf{Matched comparisons.} We hold weights, sampled crops and output head fixed to measure the effects of graph construction and enhancement (S16--S17). The broader single-head study compares local and global variation across encoders (S18--S19).

\textbf{Tests fixed before scoring.} We recorded the original IDS-Net fits and hashes before scoring RoundaboutHD and VRU (S21). We later specified individual comparisons on AI City video~\cite{mtmc} (S22, S23) and NiVe1303~\cite{nive} (S24). The video may share footage with CityFlow. For each test we recorded the comparison and decision rule before scoring.

\textbf{Scope.} Historical benchmarks used identity-organized pools (Table~\ref{tab:opening}). Mechanism tests and density weighting (S9--S11, S20) revisit scored targets. We report them separately from the internally locked comparisons.

\begin{table}[t]
\caption{Cross-dataset evaluation splits. E denotes external testing and D internal diagnostics on target data. CC excludes same-vehicle, same-camera matches. No filter means no camera-based exclusion. Counts include only queries with a valid match.}
\label{tab:data}\centering\footnotesize
\begin{tabular*}{\columnwidth}{@{\extracolsep{\fill}}llrrl@{}}
\toprule
Set & Target & Queries & Gallery & Filter\\\midrule
E & RoundaboutHD~\cite{roundhd} & 1,163 &23,225& CC\\
E & VRU~\cite{vru} &8,000&83,595& No filter\\\midrule
D & VRIC~\cite{vric} &2,811&2,811&CC\\
D & CityFlow-ReID~\cite{cityflow,aic} &66&7,536&CC\\
D & RoundaboutHD~\cite{roundhd} &150&1,632&CC\\
D & VRU~\cite{vru} &1,600&6,193&No filter\\
D & VRAI~\cite{vrai} &2,397&2,397&CC\\
\bottomrule
\end{tabular*}
\end{table}
\subsection{External data and independence audit}
Table~\ref{tab:data} gives the earlier splits. Both external fits used features from the first 400 anonymous training rows. On RoundaboutHD, eight of 1171 queries lacked a valid match. For VRU, we sampled one query per test identity (seed 721) and used the rest as gallery.

Calibration and test images had disjoint hashes on both targets. On RoundaboutHD, 184 of 310 test identity codes also occurred in calibration. We could not establish whether those codes refer to the same vehicles across splits. VRU had no overlapping identity codes. Before filtering, query and gallery sets shared 458 distinct image hashes on RoundaboutHD and one on VRU.

We timestamped and hashed manifests internally and retained identity mappings. Before scoring, we restored the 256-pixel adapter default in older DINOv3 configurations missing this field. The primary comparison skips test-time augmentation and re-ranking.

\subsection{Retrieval metrics and uncertainty}
Rank-1 and Rank-5 (R1 and R5) give the percentages of queries with a correct match in the first one or five results. Ties follow input order. For the earlier IDS-Net test on target $t$, the prespecified mean gain was
\begin{equation}
\Delta_t=\frac{1}{18}\sum_{j=1}^{18}
\left[M_{tj}(f)-M_{tj}(x)\right].
\end{equation}
Both domain means and both lower limits of the respective 95\% paired bootstrap intervals had to exceed zero. We resampled identity clusters with replacement 2000 times using seed 841, sharing draws across transformations and checkpoints within a domain. The gallery, calibration set and weights stayed fixed. These intervals describe sampling variation among queries. They do not capture new sites, different calibration samples or retraining. Secondary analyses are exploratory. S34 specifies its within-draw multiplicity correction.

\section{Single-Head Retrieval Across Camera Sites}\label{sec:sites}
\begin{table}[t]
\caption{Cross-dataset mAP (\%) at 2048 dimensions. Frozen joint DINOv3 models use three seeds per source. IDS uses 400 unlabeled target crops per draw (S16, S24). Raw skips calibration. Fixed mean weights the first three targets equally. At night only Vote versus IDS-S was prespecified.}
\label{tab:gl}\centering\footnotesize\setlength{\tabcolsep}{1pt}
\begin{tabular*}{\columnwidth}{@{\extracolsep{\fill}}llrrrrrr@{}}
\toprule
Target & Source & Raw & \shortstack{Equal\\NAP} & IDS-S & Vote & IDS-Net & IDS-GL\\\midrule
RoundaboutHD&Both&62.867&66.115&66.639&66.689&66.632&\textbf{66.759}\\
VRIC&VeRi&\textbf{42.645}&42.523&42.567&42.636&42.431&42.424\\
CityFlow&VeRi&51.150&51.808&52.060&52.261&\textbf{52.685}&50.282\\
Fixed mean&---&52.221&53.482&53.755&53.862&\textbf{53.916}&53.155\\\midrule
VRU&Both&37.611&38.116&38.156&38.220&38.008&\textbf{38.970}\\
VRAI&VeRi&39.259&39.388&39.377&39.451&39.259&\textbf{40.432}\\\midrule
NiVe1303&Both&15.009&15.505&15.576&15.623&15.544&\textbf{15.715}\\
\bottomrule
\multicolumn{8}{@{}l}{VeRi = VeRi-776. Both = mean over VeRi-776 and VeRi-Wild models.}\\
\end{tabular*}
\end{table}

\textbf{Transfer across architectures.} Table~\ref{tab:domainshift} compares each frozen model with its own raw output. Mean mAP rose in all six directions, from 0.403 pp for VeRi-776 to VeRi-Wild to 4.494 pp in reverse. All three seeds improved in 35 of 42 model--direction pairs. Joint CLIP lost 0.070 pp on average. In the 54 transfers with a matching target-trained control, cross-domain mAP still rose by 2.190 pp. Across the 108 transfers with both operations measured separately, suppression alone gained 2.093 pp and enhancement reduced this gain by 0.065 pp (S36--S38).

\subsection{Isolating the contribution of auxiliary branches}
Auxiliary votes improved mean mAP in all 20 target and dimension combinations. Gains over IDS-S ranged from 0.011 to 0.249 pp across five development targets at 64, 128, 256 and 2048 dimensions. Some individual checkpoints lost accuracy (S16--S17). Enhancement at full length added 0.425 pp on CityFlow but cost 0.057 pp on RoundaboutHD and 0.205 pp on VRIC.

Table~\ref{tab:gl} averages 20 shared draws per checkpoint, then weights checkpoints equally. We use six joint models on RoundaboutHD and VRU and three VeRi-776 models on each remaining development target. Vote changes only the graph, combining branch-averaged similarities with vote weights.

\subsection{A decision fixed before testing at night}
All six joint models benefited from auxiliary votes on NiVe1303. Before scoring, we chose Vote over IDS-S and required the lower paired 95\% confidence limit for the 2048-dimensional mAP gain to exceed zero. The gain was $0.047$ $[0.039,0.054]$ pp. In secondary comparisons, enhancement cost 0.079 pp and IDS-GL led the methods on supplementary page S24 at every size.

The test used 20 shared training-split draws, 2887 queries and 11\,778 gallery images. We excluded same-vehicle matches with the same view prefix. Four prefixes distinguish fewer views than the eight physical cameras. We resampled vehicle identities 2000 times with query weighting and a fixed gallery (S24).

\subsection{Global and local variation versus PCA}
We used the diagnostic rows (D) of Table~\ref{tab:data}. RoundaboutHD and VRU each contributed 18 checkpoints, VRIC and CityFlow nine each from VeRi-776. For each of these 54 combinations we drew 400 images without replacement 20 times, sharing the draws across methods. The fits used anonymous descriptors only. We checked calibration and test identity codes and image hashes for overlap. The diagnostic pools passed these checks. They differ from the earlier external partitions (E).

IDS-GL improved full-length mAP over removing four principal components on each original target. Gains were 0.970 pp on RoundaboutHD, 0.366 on VRIC, 1.356 on CityFlow and 0.052 on VRU (S18). Across the three equally weighted fixed-camera targets, mAP rose from 48.604\% to 49.502\% and Rank-1 from 57.926\% to 58.485\%. The baseline matters on CityFlow. IDS-GL trailed local suppression by 3.082 pp and raw features by 1.865 pp.

\subsection{Aerial boundary tests}
On VRU the mean advantage over PCA was 0.052 pp. For jointly trained DINOv3 it was $+0.169$ pp with VeRi-776 training and $-0.053$ pp with Wild training. We subsequently evaluated VRAI using nine VeRi-776 checkpoints and the same rule. The gain was 0.113 pp. We keep this extension outside the four-target mean because it followed the original analysis and drew from a paired archive. Neither aerial result identifies a causal effect of camera placement. S18 reports intervals, sampling and negative controls.

\subsection{Unlabeled projection and a separate video test}
In the broader set at 256 dimensions IDS-GL beat equal-weight NAP on four of five targets. Both methods used identical reciprocal edges without target labels. At this budget the gains were 0.390 pp on RoundaboutHD, 0.443 on VRIC, 0.757 on VRU and 1.001 on VRAI. A 2.526 pp loss on CityFlow left a five-target difference of $+0.013$ pp $[-0.260,0.295]$. The fixed-camera mean favored NAP by 0.564 pp (S19).

Before scoring, we fixed six J4 models and a cross-camera split for Scenes S01 and S04. At full length we required gains over equal-weight NAP in both scenes and a positive lower confidence limit for their mean. Neither scene met the criterion. The differences were $-2.626$ and $-1.416$ pp, averaging $-2.021$ $[-3.165,-0.959]$. IDS-GL exceeded direct PCA at every compressed size in both scenes (S22).

\subsection{External test of IDS-Net against raw features}\label{sec:external}
\begin{table}[t]
\caption{External cross-dataset scores (\%). Nine frozen models per source, 400 target images per fit. Only IDS-Net versus raw was primary. Suppress only uses every available head to form pairs. IDS-D changes the weights of those pairs. Bold marks column maxima.}
\label{tab:external}\centering\footnotesize
\setlength{\tabcolsep}{3.1pt}
\begin{tabular*}{\columnwidth}{@{\extracolsep{\fill}}lrrrrrr@{}}
\toprule
&\multicolumn{3}{c}{RoundaboutHD}&\multicolumn{3}{c}{VRU}\\
\cmidrule(lr){2-4}\cmidrule(lr){5-7}
Method &mAP&R1&R5&mAP&R1&R5\\\midrule
Raw &33.896&58.465&70.082&25.713&77.386&88.026\\
Random &33.871&58.449&70.018&25.706&77.362&88.020\\
PCA-Remove&34.707&59.253&71.291&\textbf{26.488}&\textbf{78.576}&\textbf{89.148}\\
Enhance only &34.049&58.656&70.087&25.611&77.158&87.932\\
Suppress only &35.975&60.017&71.472&25.973&77.797&88.434\\
IDS-D &\textbf{36.349}&\textbf{60.132}&\textbf{71.754}&25.929&77.739&88.337\\
IDS-Net &35.967&60.075&71.534&25.845&77.608&88.304\\
\bottomrule
\end{tabular*}
\end{table}
\begin{figure}[t]
\centering\includegraphics[width=\columnwidth]{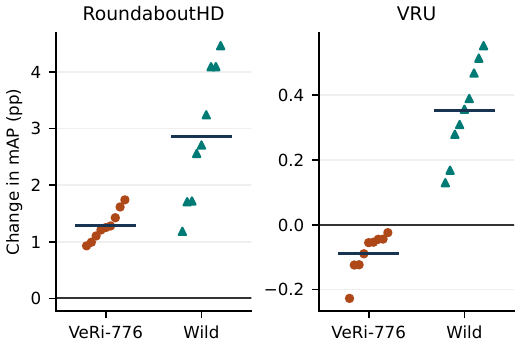}
\caption{Full IDS-Net minus raw mAP. Each group contains all nine checkpoints from a source. Short bars denote means. Points are ordered horizontally within a group only for visibility. The vertical scales differ.}
\label{fig:transfer}
\end{figure}
\subsection{Transfer from different training sources}
Table~\ref{tab:external} shows that the earlier IDS-Net criterion was met. RoundaboutHD gained 2.071 percentage points (pp), with a paired 95\% interval of $[1.884,2.264]$. VRU gained 0.132 pp $[0.113,0.153]$. All 18 RoundaboutHD comparisons improved, ranging from 0.927 to 4.459 pp. Nine of 18 VRU comparisons declined. Its range was $-0.227$ to $+0.553$ pp. None of the 36 comparisons lost more than 0.5 pp.

Figure~\ref{fig:transfer} shows why a small interval around the mean is insufficient for a deployment decision. On VRU every VeRi-776 checkpoint lost accuracy, averaging $-0.087$ pp $[-0.114,-0.061]$. Every VeRi-Wild checkpoint gained accuracy, averaging $+0.352$ pp $[0.324,0.380]$. On RoundaboutHD both sources gained, by 1.281 and 2.861 pp, respectively. Source choice changes many training conditions together. These observations cannot identify the effect of source size in isolation.

\subsection{Which parts of the transformation help?}
Random averages three random rank-four removals. IDS-D beat IDS-Net by 0.382 pp on RoundaboutHD and 0.084 pp on VRU. Against suppression alone the differences were $+0.375$ and $-0.043$ pp. The latter comparison holds enhancement off.

\subsection{Does emphasizing close pairs improve retrieval?}
After scoring NiVe1303, we reweighted fixed edges on six targets (S9--S11, S20). At 2048 dimensions, D1 gained 0.120 mAP points over IDS-S (23/27 checkpoint--target pairs) and D4 gained 0.061 over Vote (17/27). Both lost on compressed VRU. Pair purity, the fraction of edge weight on true matches, rose everywhere, yet overlap with the verified subspace increased only on VRIC. Section~\ref{sec:purity} examines why these measures can diverge.

\section{From Pair Coverage to Ranking Changes}\label{sec:mechanism}
\begin{figure}[t]
\centering\includegraphics[width=\columnwidth]{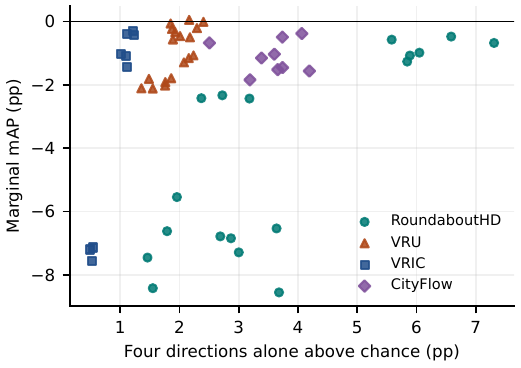}
\caption{Isolated and marginal retrieval value from~\eqref{eq:marg}. Each point represents one checkpoint and one diagnostic target. Points below zero on the vertical axis indicate that restoring the four directions reduced mAP.}
\label{fig:contrib}
\end{figure}
S6 matches the three diagnostic tests by checkpoint. We first measure the marginal value of restoring a subspace. We then ask how well unlabeled pairs reveal the variation observed in verified matches. Labels enter these retrospective checks only after the unlabeled fits.

\subsection{A comparison against the hardest negative}
We use both sources on VRU and RoundaboutHD and only VeRi-776 on VRIC and CityFlow-ReID, giving $18+18+9+9=54$ comparisons. The CityFlow data come from a local split of AI City 2021 Track 2 training data, with no challenge server scores. On VRU and RoundaboutHD the archived sampling rule selects 100 dispersed anchors and three neighbors per anchor from 2400 candidates using seed 1001. The other two domains use fixed 400-image pools. We compute the suppression basis with all available heads and evaluate one query per identity. In this subsection averages weight the 54 combinations equally.

Across these comparisons, the four coordinates alone achieved 3.252\% mAP against a random expectation of 0.595\%. Figure~\ref{fig:contrib} shows that in 53 cases the removed coordinates retrieved above chance while contributing negatively to the intact descriptor. The exception was the VeRi-776 DINOv2 checkpoint trained with seed 2027 on the VRU task, with a marginal gain of 0.051 pp. These observations share images and models and should not be treated as independent Bernoulli trials.

Holding the best original positive fixed, the mean projected positive-minus-negative inner product was $+0.03244$ against the first different identity in gallery order. It became $-0.01023$ against the highest-scoring different identity. The latter negative is selected by the original descriptor itself. This comparison measures a conditional effect and does not establish a physical source of variation such as lighting.

\subsection{Changes after full re-ranking by cosine similarity}
After deleting the four directions and recomputing all scores, 2.832\% of valid queries changed from a wrong first match to a correct one and 1.046\% changed in the opposite direction. The average mAP gain was 2.418 pp. Using $b_q^\top b_g$ instead of $s_\perp(q,g)$ reduced the gain by 1.023 pp. The scale factors in~\eqref{eq:split} therefore account for a substantial part of the measured change. Increasing the original projected component by 50\% instead of removing it reduced mAP by 2.752 pp. This intervention changes scores with fixed weights and data. It cannot establish how training created the directions.

Across 54 checkpoint--target pairs, we tested individual global, local and mixed directions (S34). Removing a discriminative direction improved mAP in 1,132 cases after within-draw Holm correction. Of these, 1,131 (99.91\%) fell within the first 12 spectral positions. Larger effects are easier to detect. Rotating four-dimensional bases changed how many individual directions helped in 960 of 1,080 draws. Joint removal changed by less than 0.010 pp.

\subsection{A supervised geometric reference}
We next ask whether nearest-neighbor differences actually track within-vehicle variation. We restrict this comparison to the three roadside datasets and nine VeRi-776 checkpoints. Protocol A uses 200 identities with two images each. Identity labels organize the calibration pool, even though the shuffled descriptors passed to IDS-S omit labels. The supervised NAP reference uses the 200 verified edges from exactly those images. Calibration and evaluation identities are separated in this replay. VRIC and CityFlow each use one fixed pool and RoundaboutHD uses ten, giving 108 paired fits. We average pools within checkpoint, checkpoints within target and targets equally.

Let $V_I$ and $V_N$ be the IDS-S and same-vehicle NAP bases. We compute
\begin{align}
V_I^\top V_N&=L\operatorname{diag}(\sigma_1,\dots,\sigma_4)R^\top,\\
\Omega&=\tfrac14\|V_I^\top V_N\|_F^2
=\tfrac14\sum_{j=1}^4\cos^2\theta_j .
\end{align}
The principal angles $\theta_j$ between subspaces satisfy $\cos\theta_j=\sigma_j$, with singular values in descending order. This measure describes alignment of two subspaces, independent of basis orientation. A second measure compares same-vehicle scatter energy captured by each basis. With $T$ the sum of verified outer products of differences in descriptor space, the ratio is
\begin{equation}
\eta=\frac{\tr(V_I^\top T V_I)}{\tr(V_N^\top T V_N)}.
\end{equation}
Since NAP optimizes the denominator on these very pairs, this ratio describes in-sample fit. Neither measure estimates the fraction of vehicle identity information recovered.

\begin{table}[t]
\caption{VeRi-776 transfer, target subspace overlap and energy with identity-paired sampling (percent). Columns show IDS-S versus NAP, PCA versus NAP, IDS-S versus shuffled NAP, and the energy ratio.}
\label{tab:geo}\centering\footnotesize
\begin{tabular*}{\columnwidth}{@{\extracolsep{\fill}}lrrrr@{}}
\toprule
Target & $\Omega_{\rm IDS}$ & $\Omega_{\rm PCA}$ & $\Omega_{\rm shuffle}$ & $\eta$\\\midrule
VRIC&40.98&16.21&18.42&68.13\\
CityFlow-ReID&35.13&23.08&22.78&60.59\\
RoundaboutHD&41.63&12.62&13.93&69.40\\\midrule
Mean&39.25&17.31&18.38&66.04\\\bottomrule
\end{tabular*}
\end{table}
Table~\ref{tab:geo} compares the estimates with a control that permutes the second image of each pair without fixed points, repeated 20 times. Real alignment exceeds mean shuffled alignment in all 27 checkpoint--target combinations and PCA alignment in 26. Mean principal angles are $30.25^\circ$, $43.65^\circ$, $60.37^\circ$ and $78.94^\circ$. Thus the last direction can be nearly orthogonal even when the first one aligns well.

\subsection{Intervening on matched and divergent directions}
Rotate the IDS-S basis to $V_I L$. The first two directions now form the closer pair and the last two the more divergent pair relative to $V_N R$. This is a supervised diagnostic because computing $L$ requires the true pairs. We remove each group separately from the original vector, normalize and repeat retrieval.

\begin{table}[t]
\caption{Transfer from VeRi-776, mAP after direction interventions on identity-paired samples. The last two columns give equal-target means in percent. The closer and divergent groups use label information to define the rotation.}
\label{tab:swap}\centering\footnotesize
\setlength{\tabcolsep}{2pt}
\begin{tabular*}{\columnwidth}{@{\extracolsep{\fill}}lrrrrr@{}}
\toprule
Removed & VRIC & CityFlow & RoundaboutHD & mAP & R1\\\midrule
None &38.974&46.304&71.153&52.144&59.720\\
IDS-S all four&41.911&47.383&72.891&54.062&61.249\\
Closer two &42.007&47.894&73.050&54.317&61.287\\
Divergent two &38.898&45.762&70.954&51.871&59.592\\
NAP all four &42.894&51.883&74.149&56.309&62.685\\\bottomrule
\end{tabular*}
\end{table}
Removing the closer pair improved on raw in all 27 combinations and surpassed removal of all four directions in 21 (Table~\ref{tab:swap}). Removing the divergent pair in isolation reduced mean mAP by 0.273 pp. A simple label-free alternative, retaining only the two highest scatter eigenvectors for removal, achieved 54.056\% mAP and beat the four-direction rule in 13 of 27 comparisons. We therefore cannot implement the advantage of the supervised rotation by simply halving the rank.

Replacing the two groups in each possible order and averaging each group's incremental gains assigns 1.551 of the 2.247 pp gap to the divergent pair. This allocation splits interaction effects between groups. Its magnitude depends on the two-plus-two partition and the small CityFlow sample. It suggests a specific direction for improvement, estimating which local differences will agree with verified matches before deleting them.

\subsection{Does a purer graph estimate a better subspace?}
\label{sec:purity}
Two graphs can assign the same total weight to incorrect pairs yet emphasize different kinds of vehicle variation. Coverage here describes the range of same-vehicle changes represented by the selected pairs. Normalize edge weights to sum to one over unordered edges. Let $S$ be the weighted mean of the outer products of descriptor differences. This rescaling leaves its eigenvectors unchanged. Let $T$ denote the corresponding mean over 200 verified pairs. Unlike the sum used for $\eta$, this mean fixes the scale across graphs.

Let $\epsilon$ be the weight on different-vehicle edges. Write $C$ and $W_{\rm err}$ for the conditional means over correct and incorrect edges, respectively. When both groups are nonempty,
\begin{align}
 S-T&=(C-T)+\epsilon(W_{\rm err}-C),\label{eq:bias}\\
 \|S-T\|_2&\leq \|C-T\|_2+\epsilon\|W_{\rm err}-C\|_2 .
\end{align}
Even a graph of verified matches can miss relevant variation. The term $C-T$ can remain nonzero. It measures how well correct edges represent the reference variation. The second term captures contamination. Reweighting changes both terms and their cancellation, so a smaller $\epsilon$ need not reduce scatter error.

\textit{Controlled rewiring.} We used the same 54 checkpoint--target combinations as in Fig.~\ref{fig:contrib}, with one paired calibration sample per target (protocol A). Starting from 200 disjoint same-vehicle pairs, we cyclically permuted one endpoint of a fixed fraction of the pairs. Every image retained degree one. We averaged three permutations per nonzero fraction. At 0, 10, 50 and 100\% rewiring, mean subspace overlap $\Omega$ fell from 1 to 0.675, 0.367 and 0.256. Mean mAP fell from 51.151\% to 50.481\%, 48.668\% and 47.582\%, respectively. Even the last value exceeded the raw 46.629\%. Randomly mismatched pairs need not resemble errors among visually similar neighbors.

\textit{Reweighting observed edges.} We next used one random draw of 400 images per target (protocol B). We increased the weight of pairs separated from their sixth neighbors by a larger similarity margin and capped each edge's spectral contribution before normalizing the weights (S7). The change reduced the weight on incorrect edges in all 54 comparisons, yet increased the spectral error in all 54. The mean incorrect weight fell from 74.68\% to 66.84\%. Mean mAP fell from 48.663\% for IDS-S to 48.506\%, a paired change of $-0.157$ pp $[-0.234,-0.083]$. The reference $T$ used the paired sample, so the error includes differences in sampling. On the same images as $T$, reweighting also reduced mAP by 0.218 pp. This sixth-neighbor control and the fifth-neighbor density test in S10 differ. The latter improved mean retrieval despite lower overlap on five targets. Pair purity, subspace recovery and ranking gain measure distinct outcomes.

\subsection{When does a change of subspace preserve an order?}
\label{sec:certificate}
Let $P$ and $P_\star$ project onto the leading four directions of $S$ and $T$. For $\delta=\lambda_4(T)-\lambda_5(T)>0$, the Davis--Kahan perturbation bound~\cite{dkvariant} gives $\|P-P_\star\|_2\leq 2\|S-T\|_2/\delta$. If every residual norm is at least $\rho>0$, the two normalized residuals of a given image differ by at most $2\|P-P_\star\|_2/\rho$ in Euclidean norm. Applying the triangle inequality to the two cosines bounds the margin change by $8\|P-P_\star\|_2/\rho$. This uniform bound certified no orders in our tests.

\textit{Proposition (fixed-pair stability).} For $J\in\{P,P_\star\}$ let $s_J$ be the cosine after suppression and set $R_J(g)=\|(I-J)x_q\|_2\|(I-J)x_g\|_2>0$. Define
\begin{equation}
 B_g=\frac{|x_q^\top(P-P_\star)x_g|+|R_P(g)-R_{P_\star}(g)|}
 {\max\{R_P(g),R_{P_\star}(g)\}}.\label{eq:localcert}
\end{equation}
For a fixed positive $p$ and negative $n$, their order is preserved if the absolute reference margin exceeds $B_p+B_n$.

\textit{Proof.} Orthogonality gives $R_J(g)s_J(q,g)=x_q^\top(I-J)x_g$. Subtract the two identities. Factoring out the larger norm product from the cosine difference leaves the difference of norm products times a cosine of magnitude at most one. Thus $|s_P(q,g)-s_{P_\star}(q,g)|\le B_g$. Summing over $p,n$ proves the claim.\hfill$\square$

For each query we fixed the highest-scoring positive and negative under the verified reference. The pair-specific bound certified 42.43\% of these orders under A and 38.77\% under B for IDS-S. Across all groups the observed reversal rates were 3.62\% and 3.99\%. A certificate guarantees agreement with the reference order, which may itself be wrong. No certified order reversed. Other gallery items can still overtake either candidate.

\section{Compression and the Value of Pair Weights}\label{sec:controls}
\subsection{Calibration before compression}
\begin{table}[!ht]
\caption{Historical cross-dataset retrieval (\%, S29). VeRi-Wild models transfer to VeRi-776 and VeRi-776 models to eight other splits. Identities organized calibration pools. We report three-seed macro mAP (mean and sample standard deviation) and mean rank scores.}
\label{tab:opening}\centering\footnotesize
\begin{tabular*}{\columnwidth}{@{\extracolsep{\fill}}lrrrr@{}}
\toprule
Readout & Dimensions & mAP & Rank-1 & Rank-5\\\midrule
Independent S1 &2048&$53.871\pm0.388$&66.930&75.968\\
Joint J4-S &2048&$55.770\pm0.169$&68.055&77.482\\
Raw J4-C &8192&$56.281\pm0.206$&68.179&77.613\\
\textbf{IDS-Net} &2048&$\mathbf{57.094}\pm0.119$&\textbf{68.491}&\textbf{78.229}\\\bottomrule
\end{tabular*}
\end{table}

We fitted centered PCA directly or after four-direction removal, using the same 400 images and normalizing after compression. At 64, 128 and 256 dimensions IDS-GL followed by PCA improved on direct compression by 1.295, 1.473 and 1.429 pp across fixed cameras. CityFlow lost accuracy at all three budgets. The earlier IDS-Net compression tests used identity-organized pools (S30).

\subsection{Does rank weighting add value?}
In protocol B, we draw 400 images without requiring pairs from each target pool of 1200 images. Ten draws for each of nine checkpoints across three roadside domains yield 270 fits. Draws can overlap. These curated pools need not resemble a random stream of passing vehicles. Protocol A instead uses 200 verified pairs per pool. Both average draws before checkpoints.

\begin{table}[t]
\caption{Transfer from VeRi-776. HD denotes RoundaboutHD. The first three columns report mAP by target. The final two are equal-target means. Asterisks mark identity labels used in fitting. Bold marks the best mean mAP among label-free fits within each sampling protocol.}
\label{tab:controls}\centering\footnotesize
\setlength{\tabcolsep}{2pt}
\begin{tabular*}{\columnwidth}{@{\extracolsep{\fill}}lrrrrr@{}}
\toprule
Method & VRIC& CityFlow& HD& mAP& R1\\\midrule
\multicolumn{6}{l}{B. Image sampling}\\
Raw &38.974&46.304&71.153&52.144&59.720\\
PCA-Remove &39.971&43.188&70.477&51.212&60.073\\
PCA whitening &41.760&45.216&72.078&53.018&60.093\\
ZCA whitening &42.042&45.183&72.243&53.156&60.274\\
Equal NAP &40.517&47.146&72.746&53.470&60.927\\
IDS-S &40.492&47.547&73.094&53.711&61.003\\
\textbf{IDS-Net} &40.199&48.011&73.168&\textbf{53.793}&60.952\\
Reciprocal re-ranking &29.809&49.240&81.229&53.426&58.326\\\midrule
\multicolumn{6}{l}{A. Identity-organized sampling}\\
Equal NAP &41.515&46.793&72.285&53.531&60.927\\
IDS-S &41.911&47.383&72.891&54.062&61.249\\
\textbf{IDS-Net} &41.850&47.895&73.100&\textbf{54.282}&61.106\\
Verified NAP* &42.894&51.883&74.149&56.309&62.685\\
XQDA two groups* &38.143&53.682&71.645&54.490&60.766\\
XQDA cross-camera* &38.170&53.691&70.751&54.204&60.753\\
\bottomrule
\end{tabular*}
\end{table}

On the same reciprocal edges, equal weights gained 1.326 pp over raw features under protocol B. Reciprocal weighting added 0.241 pp on average but lost 0.025 pp on VRIC. Enhancement and auxiliary votes together added 0.082 pp. Under protocol A, verified-pair NAP led full IDS-Net by 2.027 pp. S15 distinguishes the sampling policies.

PCA and zero-phase component analysis (ZCA) whitening used a 0.001 ridge. Reciprocal re-ranking~\cite{reranking} used 20 and 6 neighbors and a mixing weight of 0.3. It gained 10.076 pp on RoundaboutHD and lost 9.165 pp on VRIC relative to raw descriptors. This operation requires the retrieval batch. XQDA and verified NAP require verified pairs.

\subsection{Do camera offsets explain the gains?}
Camera-specific normalization~\cite{songCamera} and low-rank camera removal~\cite{viditCamera} motivate a control on the three fixed-camera diagnostic splits. From the same 400 crops, we projected out the leading directions of the centered camera means. Four cameras on RoundaboutHD allow only three independent offsets, so both methods removed three directions there and four elsewhere.

Without camera labels, IDS-S achieved higher mean mAP than the camera projection for all 36 checkpoint--target pairs. Gains averaged 2.182 pp on RoundaboutHD, 0.550 on VRIC and 1.074 on CityFlow. After camera projection, removing the remaining IDS-S span added 2.735, 0.198 and 0.173 pp, respectively. Only the first two paired intervals excluded zero (S32--S33). Thus camera means alone leave useful variation to suppress. Vehicle composition also varies by camera, so these offsets cannot isolate a causal camera effect.

\subsection{Can unlabeled agreement prioritize directions?}\label{sec:agree}
For each matched pair of global and local principal vectors, the cosine of their angle measures agreement. We normalize their sum to obtain a bisector. High and Low remove the two bisectors with the largest and smallest cosines. Agreement ($f_c$) scales suppression along each bisector by its cosine. All use unlabeled features (S12--S13).

\begin{table}[t]
\caption{Cross-dataset mAP (\%) for retrospective direction controls. Random removes two random orthogonal directions in the bisector span. Reverse assigns the four cosines in reverse order. Uniform assigns their mean.}
\label{tab:agree}\centering\footnotesize\setlength{\tabcolsep}{3pt}
\begin{tabular*}{\columnwidth}{@{\extracolsep{\fill}}lrrrrrr@{}}
\toprule
Task &Low&Random&High&Reverse&Uniform&$f_c$\\\midrule
RoundaboutHD&60.253&61.707&63.674&60.954&62.716&63.761\\
VRU&37.344&37.611&38.003&37.539&37.876&38.027\\
VRIC&38.855&39.770&40.801&39.414&40.585&40.983\\
CityFlow&45.721&46.164&46.536&46.265&46.708&46.765\\
\bottomrule
\end{tabular*}
\end{table}

Removing the two most aligned directions beat removing the least aligned or random directions on all four tasks (Table~\ref{tab:agree}, 54 model--target pairs, 20 draws each). This relative ordering did not establish absolute gains on CityFlow. High versus raw gained 0.231 pp $[-0.275,0.755]$ and $f_c$ versus uniform gained 0.057 pp $[-0.091,0.213]$.

The rule $f_c$ trailed PCA-Remove on VRU by 0.311 pp and IDS-S on CityFlow by 0.756 pp.

\section{Single-Head Deployment and Retrieval Cost}\label{sec:cost}
S17 measures cached costs for the original variants. We timed only IDS-S end to end, stripping auxiliary heads, classifiers and the normalization neck from the VeRi-776 joint model (seed 3407). With paired VRIC calibration, all 6022 re-encoded crops matched archived features within $1.6\times10^{-7}$.

\begin{table}[t]
\caption{VeRi-776 to VRIC deployment. Accuracy uses full rankings. P50 and P95 are the median and 95th percentile of latency from decoding to the top ten results for the same checkpoint.}
\label{tab:cost}\centering\footnotesize
\begin{tabular*}{\columnwidth}{@{\extracolsep{\fill}}lrrrrr@{}}
\toprule
&\multicolumn{3}{c}{Retrieval (\%)}&\multicolumn{2}{c}{Online (ms)}\\
\cmidrule(lr){2-4}\cmidrule(lr){5-6}
Method&mAP&R1&R5&P50&P95\\\midrule
Raw &42.380&33.227&52.188&13.86&14.84\\
PCA-Remove&41.443&32.729&51.121&13.96&14.95\\
IDS-S &42.670&33.333&52.401&13.86&14.61\\\bottomrule
\end{tabular*}
\end{table}
An RTX 3090 ran FP32 inference. One Threadripper 2990WX thread ran exact inner-product search with Facebook AI Similarity Search (FAISS) 1.11.0~\cite{faiss}. We timed warm-cache decoding through top-ten search, excluding detection, transport and queuing (eight warmups, 64 matched queries, interleaved methods).

Raw and IDS-S both took 13.86 ms at the median, including 0.077 ms for projection with IDS-S (Table~\ref{tab:cost}). IDS-S gained 0.290 pp over raw (paired 95\% interval $[-0.137,0.721]$) and 1.227 pp over PCA-Remove $[0.721,1.786]$.

Calibration extraction took 2.29 s, PCA fitting 0.043 s, IDS fitting 1.191 s (including unused enhancement) and gallery extraction 18.57 s. Repeating 2811 vectors to one million rows tested load only (7.63 GiB per index). Exact search took 883.34 of 897.10 ms for IDS-S (S25).

On AI City 2022 Track 1~\cite{mtmc}, replaying annotated tracks changed mean absolute error in time between first observations by $-0.246$ s $[-0.759,0.289]$ and link F1 from 40.081\% to 39.967\% (S26).

\section{Discussion and Conclusion}\label{sec:end}
Which directions can a site identify without labels? In a retrospective audit of the first 64 local directions, IDS-S selected four per draw and recovered 200 of 213 harmful yet discriminative cases (93.90\% recall). A correlation score adapted from counterfactual dimension importance estimation (CoDIME)~\cite{codime} recovered 118 and a proxy ranking test recovered 67 (S35). Both used unlabeled neighbors. VRU supplied 163 cases and CityFlow none.

Across the diagnostic models in S35, IDS-S improved mean mAP over raw on all four internal splits (0.489 to 3.925 pp). The night test supports one graph choice, while two video splits favored the single head. RoundaboutHD identity ambiguity and coarse night view codes limit transfer.

\section*{Code and Data Availability}
\url{https://gitee.com/robertwangwang/Dinov3ForMBR}. Dataset access follows provider terms.

\section*{Acknowledgment}
OpenAI Codex assisted with manuscript drafting, mathematical exposition, LaTeX preparation and figure code. Quantitative figures use recorded measurements. The authors are responsible for checking the analysis and approving the manuscript.
\begingroup
\linespread{0.96}\selectfont
\bibliographystyle{IEEEtran}
\bibliography{references}

@inproceedings{veri,
  author = {Liu, Xinchen and Liu, Wu and Mei, Tao and Ma, Huadong},
  title = {A Deep Learning-Based Approach to Progressive Vehicle Re-identification for Urban Surveillance},
  booktitle = {Computer Vision -- ECCV 2016},
  year = {2016},
  pages = {869--884},
  doi = {10.1007/978-3-319-46475-6_53},
  archiveurl = {https://xinchenliu.com/papers/2016_ECCV_PVID.pdf}
}

@inproceedings{veriwild,
  author = {Lou, Yihang and Bai, Yan and Liu, Jun and Wang, Shiqi and Duan, Lingyu},
  title = {{VERI-Wild}: A Large Dataset and a New Method for Vehicle Re-Identification in the Wild},
  booktitle = {Proc. IEEE/CVF Conf. Computer Vision and Pattern Recognition (CVPR)},
  year = {2019},
  pages = {3235--3243},
  archiveurl = {https://openaccess.thecvf.com/content_CVPR_2019/html/Lou_VERI-Wild_A_Large_Dataset_and_a_New_Method_for_Vehicle_CVPR_2019_paper.html}
}

@inproceedings{vric,
  author = {Kanaci, Aytac and Zhu, Xiatian and Gong, Shaogang},
  title = {Vehicle Re-Identification in Context},
  booktitle = {Pattern Recognition -- German Conference (GCPR)},
  year = {2018},
  url = {https://qmul-vric.github.io/index.html}
}

@inproceedings{cityflow,
  author = {Tang, Zheng and Naphade, Milind and Liu, Ming-Yu and Yang, Xiaodong and Birchfield, Stan and Wang, Shuo and Kumar, Ratnesh and Anastasiu, David and Hwang, Jenq-Neng},
  title = {{CityFlow}: A City-Scale Benchmark for Multi-Target Multi-Camera Vehicle Tracking and Re-Identification},
  booktitle = {Proc. IEEE/CVF Conf. Computer Vision and Pattern Recognition (CVPR)},
  year = {2019},
  pages = {8797--8806},
  archiveurl = {https://openaccess.thecvf.com/content_CVPR_2019/html/Tang_CityFlow_A_City-Scale_Benchmark_for_Multi-Target_Multi-Camera_Vehicle_Tracking_and_CVPR_2019_paper.html}
}

@inproceedings{mbr,
  author = {Almeida, Eurico and Silva, Bruno and Batista, Jorge},
  title = {Strength in Diversity: Multi-Branch Representation Learning for Vehicle Re-Identification},
  booktitle = {Proc. IEEE Int. Conf. Intelligent Transportation Systems (ITSC)},
  year = {2023},
  pages = {4690--4696},
  doi = {10.1109/ITSC57777.2023.10422175},
  archiveurl = {https://arxiv.org/abs/2310.01129}
}

@inproceedings{pven,
  author = {Meng, Dechao and Li, Liang and Liu, Xuejing and Li, Yadong and Yang, Shijie and Zha, Zheng-Jun and Gao, Xingyu and Wang, Shuhui and Huang, Qingming},
  title = {Parsing-Based View-Aware Embedding Network for Vehicle Re-Identification},
  booktitle = {Proc. IEEE/CVF Conf. Computer Vision and Pattern Recognition (CVPR)},
  year = {2020},
  pages = {7103--7112},
  archiveurl = {https://openaccess.thecvf.com/content_CVPR_2020/html/Meng_Parsing-Based_View-Aware_Embedding_Network_for_Vehicle_Re-Identification_CVPR_2020_paper.html}
}

@inproceedings{transreid,
  author = {He, Shuting and Luo, Hao and Wang, Pichao and Wang, Fan and Li, Hao and Jiang, Wei},
  title = {{TransReID}: Transformer-Based Object Re-Identification},
  booktitle = {Proc. IEEE/CVF Int. Conf. Computer Vision (ICCV)},
  year = {2021},
  pages = {15013--15022},
  archiveurl = {https://openaccess.thecvf.com/content/ICCV2021/html/He_TransReID_Transformer-Based_Object_Re-Identification_ICCV_2021_paper.html}
}

@inproceedings{bnneck,
  author = {Luo, Hao and Gu, Youzhi and Liao, Xingyu and Lai, Shenqi and Jiang, Wei},
  title = {Bag of Tricks and a Strong Baseline for Deep Person Re-Identification},
  booktitle = {Proc. IEEE/CVF Conf. Computer Vision and Pattern Recognition Workshops (CVPRW)},
  year = {2019},
  pages = {1487--1495},
  doi = {10.1109/CVPRW.2019.00190},
  archiveurl = {https://openaccess.thecvf.com/content_CVPRW_2019/html/TRMTMCT/Luo_Bag_of_Tricks_and_a_Strong_Baseline_for_Deep_Person_CVPRW_2019_paper.html}
}

@article{dinov2,
  author = {Oquab, Maxime and Darcet, Timoth{\'e}e and Moutakanni, Th{\'e}o and Vo, Huy V. and Szafraniec, Marc and Khalidov, Vasil and Fernandez, Pierre and Haziza, Daniel and Massa, Francisco and El-Nouby, Alaaeldin and Assran, Mahmoud and Ballas, Nicolas and Galuba, Wojciech and Howes, Russell and Huang, Po-Yao and Li, Shang-Wen and Misra, Ishan and Rabbat, Michael and Sharma, Vasu and Synnaeve, Gabriel and Xu, Hu and J{\'e}gou, Herv{\'e} and Mairal, Julien and Labatut, Patrick and Joulin, Armand and Bojanowski, Piotr},
  title = {{DINOv2}: Learning Robust Visual Features without Supervision},
  journal = {Transactions on Machine Learning Research},
  year = {2024},
  archiveurl = {https://arxiv.org/abs/2304.07193}
}

@article{dinov3,
  author = {Sim{\'e}oni, Oriane and Vo, Huy V. and Seitzer, Maximilian and Baldassarre, Federico and Oquab, Maxime and Jose, Cijo and Khalidov, Vasil and Szafraniec, Marc and Yi, Seungeun and Ramamonjisoa, Micha{\"e}l and Massa, Francisco and Haziza, Daniel and Wehrstedt, Luca and Wang, Jianyuan and Darcet, Timoth{\'e}e and Moutakanni, Th{\'e}o and Sentana, Leonel and Roberts, Claire and Vedaldi, Andrea and Tolan, Jamie and Brandt, John and Couprie, Camille and Mairal, Julien and J{\'e}gou, Herv{\'e} and Labatut, Patrick and Bojanowski, Piotr},
  title = {{DINOv3}},
  journal = {arXiv preprint arXiv:2508.10104},
  year = {2025},
  archiveurl = {https://arxiv.org/abs/2508.10104}
}

@inproceedings{clip,
  author = {Radford, Alec and Kim, Jong Wook and Hallacy, Chris and Ramesh, Aditya and Goh, Gabriel and Agarwal, Sandhini and Sastry, Girish and Askell, Amanda and Mishkin, Pamela and Clark, Jack and Krueger, Gretchen and Sutskever, Ilya},
  title = {Learning Transferable Visual Models from Natural Language Supervision},
  booktitle = {Proc. Int. Conf. Machine Learning (ICML)},
  series = {Proceedings of Machine Learning Research},
  volume = {139},
  year = {2021},
  pages = {8748--8763},
  url = {https://proceedings.mlr.press/v139/radford21a.html}
}

@inproceedings{convnext,
  author = {Liu, Zhuang and Mao, Hanzi and Wu, Chao-Yuan and Feichtenhofer, Christoph and Darrell, Trevor and Xie, Saining},
  title = {A {ConvNet} for the 2020s},
  booktitle = {Proc. IEEE/CVF Conf. Computer Vision and Pattern Recognition (CVPR)},
  year = {2022},
  archiveurl = {https://openaccess.thecvf.com/content/CVPR2022/papers/Liu_A_ConvNet_for_the_2020s_CVPR_2022_paper.pdf}
}

@inproceedings{vit,
  author = {Dosovitskiy, Alexey and Beyer, Lucas and Kolesnikov, Alexander and Weissenborn, Dirk and Zhai, Xiaohua and Unterthiner, Thomas and Dehghani, Mostafa and Minderer, Matthias and Heigold, Georg and Gelly, Sylvain and Uszkoreit, Jakob and Houlsby, Neil},
  title = {An Image is Worth 16x16 Words: Transformers for Image Recognition at Scale},
  booktitle = {Proc. Int. Conf. Learning Representations (ICLR)},
  year = {2021},
  archiveurl = {https://arxiv.org/abs/2010.11929}
}

@article{triplet,
  author = {Hermans, Alexander and Beyer, Lucas and Leibe, Bastian},
  title = {In Defense of the Triplet Loss for Person Re-Identification},
  journal = {arXiv preprint arXiv:1703.07737},
  year = {2017},
  archiveurl = {https://arxiv.org/abs/1703.07737}
}

@inproceedings{adam,
  author = {Kingma, Diederik P. and Ba, Jimmy},
  title = {{Adam}: A Method for Stochastic Optimization},
  booktitle = {Proc. Int. Conf. Learning Representations (ICLR)},
  year = {2015},
  archiveurl = {https://arxiv.org/abs/1412.6980}
}

@inproceedings{reranking,
  author = {Zhong, Zhun and Zheng, Liang and Cao, Donglin and Li, Shaozi},
  title = {Re-Ranking Person Re-Identification with $k$-Reciprocal Encoding},
  booktitle = {Proc. IEEE Conf. Computer Vision and Pattern Recognition (CVPR)},
  year = {2017},
  pages = {1318--1327},
  archiveurl = {https://openaccess.thecvf.com/content_cvpr_2017/html/Zhong_Re-Ranking_Person_Re-Identification_CVPR_2017_paper.html}
}

@article{priorstudy,
  author = {Wang, Yu and Yang, Hongyu},
  title = {Rethinking Multi-Branch and Cross-Backbone Fusion for Vehicle Re-Identification under Foundation-Model Pretraining},
  journal = {arXiv preprint arXiv:2607.22068v3},
  year = {2026},
  url = {https://arxiv.org/abs/2607.22068v3}
}

@article{faiss,
  author = {Douze, Matthijs and Guzhva, Alexandr and Deng, Chengqi and Johnson, Jeff and Szilvasy, Gergely and Mazar{\'e}, Pierre-Emmanuel and Lomeli, Maria and Hosseini, Lucas and J{\'e}gou, Herv{\'e}},
  title = {The {Faiss} Library},
  journal = {arXiv preprint arXiv:2401.08281},
  year = {2024},
  archiveurl = {https://arxiv.org/abs/2401.08281}
}

@IEEEtranBSTCTL{bstcontrol,
  CTLuse_forced_etal = {yes},
  CTLmax_names_forced_etal = {6},
  CTLnames_show_etal = {1}
}

@article{laneTravelTime,
  author = {Zhang, Cheng and Chen, Bi Yu and Lam, William H. K. and Ho, H. W. and Shi, Xiaomeng and Yang, Xiaoguang and Ma, Wei and Wong, S. C. and Chow, Andy H. F.},
  title = {Vehicle Re-identification for Lane-level Travel Time Estimations on Congested Urban Road Networks Using Video Images},
  journal = {IEEE Transactions on Intelligent Transportation Systems},
  year = {2022},
  volume = {23},
  number = {8},
  pages = {12877--12893},
  doi = {10.1109/TITS.2021.3118206}
}

@article{huangTravelTime,
 author = {Huang, Xiaohui and He, Pan and Rangarajan, Anand and Ranka, Sanjay},
 title = {Machine-Learning-Based Real-Time Multi-Camera Vehicle Tracking and Travel-Time Estimation},
 journal = {Journal of Imaging},
 volume = {8}, number = {4}, pages = {101}, year = {2022},
 doi = {10.3390/jimaging8040101},
 archiveurl = {https://www.mdpi.com/2313-433X/8/4/101}
}

@misc{roundhd,author={Y. Lin and S. Lockyer and {Starwit Technologies GmbH}},title={Dataset for {RoundaboutHD}: High-resolution real-world urban environment benchmark for multi-camera vehicle tracking},howpublished={University of Bath Research Data Archive},year={2025},doi={10.15125/BATH-01574},url={https://doi.org/10.15125/BATH-01574}}

@article{vru,author={Mingming Lu and Yongchuan Xu and Haifeng Li},title={Vehicle re-identification based on {UAV} viewpoint: Dataset and method},journal={Remote Sensing},year={2022},volume={14},number={18},pages={4603},doi={10.3390/rs14184603}}

@inproceedings{vrai,author={Peng Wang and Bingliang Jiao and Lu Yang and Yifei Yang and Shizhou Zhang and Wei Wei and Yanning Zhang},title={Vehicle re-identification in aerial imagery: Dataset and approach},booktitle={Proc. IEEE/CVF Int. Conf. Computer Vision (ICCV)},year={2019}}

@misc{aic,author={{AI City Challenge}},title={2021 data and evaluation, Track 2: City-scale multi-camera vehicle re-identification},year={2021},url={https://www.aicitychallenge.org/2021-data-and-evaluation/}}

@inproceedings{nap,author={William M. Campbell},title={Weighted nuisance attribute projection},booktitle={Proc. Odyssey},year={2010},url={https://www.isca-archive.org/odyssey_2010/campbell10_odyssey.pdf}}

@inproceedings{xqda,author={Shengcai Liao and Yang Hu and Xiangyu Zhu and Stan Z. Li},title={Person re-identification by local maximal occurrence representation and metric learning},booktitle={Proc. IEEE Conf. Computer Vision and Pattern Recognition (CVPR)},year={2015}}

@inproceedings{cali,author={Huafeng Li and Qingsong Hu and Zhanxuan Hu},title={Catalyst for clustering-based unsupervised object re-identification: Feature calibration},booktitle={Proc. AAAI Conf. Artificial Intelligence},year={2024},doi={10.1609/aaai.v38i4.28092}}

@article{whiten,author={Filip Radenovi{\'c} and Giorgos Tolias and Ond{\v r}ej Chum},title={Fine-tuning {CNN} image retrieval with no human annotation},journal={IEEE Trans. Pattern Anal. Mach. Intell.},year={2019},volume={41},number={7},pages={1655--1668},doi={10.1109/TPAMI.2018.2846566}}

@misc{benchmark,author={Yu Wang and Hongyu Yang},title={Useful complementarity in vehicle re-identification: Accuracy and computational cost},howpublished={arXiv:2612.12596},year={2026}}

@article{wildtwo,author={Yan Bai and Jun Liu and Yihang Lou and Ce Wang and Ling-Yu Duan},title={Disentangled feature learning network and a comprehensive benchmark for vehicle re-identification},journal={IEEE Trans. Pattern Anal. Mach. Intell.},year={2022},volume={44},number={10},doi={10.1109/TPAMI.2021.3099253},url={https://doi.org/10.1109/TPAMI.2021.3099253}}

@inproceedings{vehiclex,author={Yue Yao and Liang Zheng and Xiaodong Yang and Milind Naphade and Tom Gedeon},title={Simulating content consistent vehicle datasets with attribute descent},booktitle={Proc. European Conf. Computer Vision (ECCV)},year={2020},pages={775--791},doi={10.1007/978-3-030-58539-6_46}}

@article{detrac,author={Longyin Wen and Dawei Du and Zhaowei Cai and Zhen Lei and Ming-Ching Chang and Honggang Qi and Jongwoo Lim and Ming-Hsuan Yang and Siwei Lyu},title={{UA-DETRAC}: A new benchmark and protocol for multi-object detection and tracking},journal={Computer Vision and Image Understanding},volume={193},pages={102907},year={2020},doi={10.1016/j.cviu.2020.102907}}

@misc{mtmc,author={{AI City Challenge}},title={2022 Track 1: City-scale multi-camera vehicle tracking},year={2022},url={https://www.aicitychallenge.org/2022-track1-download/}}

@article{dkvariant,
 author={Yi Yu and Tengyao Wang and Richard J. Samworth},
 title={A useful variant of the {Davis--Kahan} theorem for statisticians},
 journal={Biometrika}, volume={102}, number={2}, pages={315--323},
 year={2015}, doi={10.1093/biomet/asv008}}

@misc{nive,
 author={Li, Ruozheng},
 title={{NiVe1303}},
 year={2026},
 howpublished={Mendeley Data, version 1},
 doi={10.17632/42wv2svztx.1},
 url={https://doi.org/10.17632/42wv2svztx.1}
}

@inproceedings{songCamera,
 author={Myungseo Song and Jin-Woo Park and Jong-Seok Lee},
 title={Exploring the Camera Bias of Person Re-identification},
 booktitle={Proc. Int. Conf. Learning Representations (ICLR)}, year={2025}}

@misc{viditCamera,
 author={Vidit Vidit and Alain Komaty and {\"U}nsal {\"O}zt{\"u}rk and S{\'e}bastien Marcel},
 title={Low-Rank Camera Removal for Foundation-Model Gait Recognition},
 howpublished={arXiv preprint arXiv:2612.26682},year={2026}}

@inproceedings{abtt,
 author={Jiaqi Mu and Pramod Viswanath},
 title={All-but-the-Top: Simple and effective postprocessing for word representations},
 booktitle={Proc. Int. Conf. Learning Representations (ICLR)},year={2018}}

@inproceedings{conceptorNeg,
 author={Tianlin Liu and Lyle Ungar and Jo{\~a}o Sedoc},
 title={Unsupervised post-processing of word vectors via conceptor negation},
 booktitle={Proc. AAAI Conf. Artificial Intelligence},year={2019},pages={6778--6785},
 doi={10.1609/aaai.v33i01.33016778}}

@inproceedings{jegouChum,
 author={Herv{\'e} J{\'e}gou and Ond{\v r}ej Chum},
 title={Negative evidences and co-occurences in image retrieval: The benefit of {PCA} and whitening},
 booktitle={Proc. Eur. Conf. Computer Vision (ECCV)},year={2012},pages={774--787},
 doi={10.1007/978-3-642-33709-3_55}}

@article{dime,
 author={Guglielmo Faggioli and Nicola Ferro and Raffaele Perego and Nicola Tonellotto},
 title={Getting off the {DIME}: Dimension pruning via dimension importance estimation for dense information retrieval},
 journal={ACM Trans. Inf. Syst.},volume={44},number={1},year={2026},pages={9:1--9:34},doi={10.1145/3765619}}

@misc{tfa,
 author={Xin Li and Zhimin Mao and Shang Wang and Siyuan Duan and Geng Zhang},
 title={Calibrating retrieval geometry: Reliability-guided training-free aggregation for visual place recognition},
 howpublished={arXiv:2609.25937},year={2026}}

@misc{geolift,
 author={Yehong Jiang and Wilson Cao},
 title={Diagnose, then correct: Training-free post-processing for cross-view geo-localization},
 howpublished={arXiv:2611.40191},year={2026}}

@article{dart3,
 author={Rajarshi Bhattacharya and Shakeeb Murtaza and Aryan Shukla and Christian Desrosiers and Jose Dolz and Maguelonne Heritier and Eric Granger},
 title={{DART}$^3$: Test-time latent geometry adaptation for re-identification},
 journal={Pattern Recognition},volume={183},pages={115013},year={2027},doi={10.1016/j.patcog.2026.115013}}

@inproceedings{codime,
 author={Guglielmo Faggioli and Nicola Ferro and Raffaele Perego and Nicola Tonellotto},
 title={{CoDIME}: A counterfactual approach for dimension importance estimation through click logs},
 booktitle={Proc. ACM SIGIR Conf. Research and Development in Information Retrieval},
 year={2025},doi={10.1145/3726302.3729926}}

@article{dlvl2024,author={Ruihua Zhou and Qi Wang and Lei Cao and Jianqiang Xu and Xiaogang Zhu and Xin Xiong and Huiqi Zhang and Yuling Zhong},title={Dual-Level Viewpoint-Learning for Cross-Domain Vehicle Re-Identification},journal={Electronics},volume={13},number={10},pages={1823},year={2024},doi={10.3390/electronics13101823}}

@article{corev2,author={Trinh Quoc Nguyen and Oky Dicky Ardiansyah Prima and Syahid Al Irfan and Hindriyanto Dwi Purnomo and Radius Tanone},title={{CORE-ReID V2}: Advancing the Domain Adaptation for Object Re-Identification with Optimized Training and Ensemble Fusion},journal={AI Sensors},volume={1},number={1},pages={4},year={2025},doi={10.3390/aisens1010004}}
\endgroup
\clearpage
\onecolumn
\newgeometry{twocolumn=false,margin=.86in,top=.9in,bottom=.88in,headheight=15pt}
\providecommand{\theHpage}{S\arabic{page}}
\hypersetup{pageanchor=false}
\renewcommand{\small}{\fontsize{10}{12}\selectfont}
\renewcommand{\footnotesize}{\fontsize{9}{11}\selectfont}
\renewcommand{\large}{\fontsize{12}{14}\selectfont}
\fontsize{10.95}{13.6}\selectfont
\pdfbookmark[0]{Supplementary Material}{supplement}
\definecolor{ink}{HTML}{163750}
\definecolor{sea}{HTML}{006D69}
\definecolor{shade}{HTML}{EAF4F3}
\pagestyle{fancy}\fancyhf{}
\fancyhead[L]{\sffamily\small\color{ink}WANG AND YANG \quad / \quad VEHICLE RE-IDENTIFICATION}
\fancyhead[R]{\sffamily\small\color{sea}SUPPLEMENTARY MATERIAL}
\fancyfoot[L]{\sffamily\footnotesize\color{ink}IDS \quad / \quad Calibration and retrieval diagnostics}
\fancyfoot[R]{\sffamily\bfseries S\thepage}
\setlength{\parindent}{0pt}\setlength{\parskip}{5pt}
\renewcommand{\arraystretch}{1.19}
\newcommand{\idsBest}[1]{{\color{sea}\bfseries\boldmath #1}}
\newcommand{\panel}[2]{\clearpage\hypertarget{ids.\thepage}{}\pdfbookmark[1]{#2}{page\thepage}{\sffamily\bfseries\color{sea}#1\par}{\fontsize{19}{22}\selectfont\bfseries\color{ink}#2\par}}
\newcommand{\sub}[1]{\par\smallskip{\sffamily\bfseries\color{sea}#1\par}}
\newenvironment{grid}[1]{\par\begingroup\small\setlength{\tabcolsep}{3pt}\begin{tabular*}{\linewidth}{@{\extracolsep{\fill}}#1@{}}\toprule\rowcolor{shade}}{\bottomrule\end{tabular*}\par\endgroup}
\newcommand{\note}[1]{\par\smallskip{\small\color{ink}\textbf{Interpretation.} #1\par}}

\setcounter{page}{0}
\panel{S0 \quad Supplementary material}{IDS: Unsupervised Subspace Calibration for Cross-Domain Vehicle Re-Identification}
Yu Wang and Hongyu Yang \hfill \hyperlink{ids.0a}{\textbf{S0a\quad Methods, notation and metrics}}\par
\textbf{Cross-dataset protocol.} The main transfers use frozen VeRi-776 and VeRi-Wild models. IDS fits target features without identity or camera labels. \par
\textbf{Which features hurt a match?} In 53 of 54 comparisons, the removed directions alone beat chance yet reduced mean average precision (mAP) when restored. See the per-model effects on \hyperlink{ids.6}{\textbf{S6}}.

\textbf{Do better matches give better projections?} On fixed edges, one reweighting reduced incorrect weight but raised scatter error in all 54 comparisons. A separate density test improved mean retrieval despite lower subspace overlap on five targets (\hyperlink{ids.9}{\textbf{S9--S11}}).

\textbf{Can we prioritize directions without labels?} Removing highly aligned directions beat removing weakly aligned ones on four targets. The gain over raw remained uncertain on CityFlow (\hyperlink{ids.12}{\textbf{S12--S13}}).
\renewcommand{\arraystretch}{1.09}
\sub{Navigation \quad Select a page number}
\begin{grid}{llll}
Page & Topic & Page & Topic\\\midrule
\hyperlink{ids.0}{\textbf{S0}} & A\quad Guide and main findings & \hyperlink{ids.16}{\textbf{S16}} & E\quad Graph versus enhancement\\
\hyperlink{ids.1}{\textbf{S1}} & A\quad Populations and filters & \hyperlink{ids.17}{\textbf{S17}} & E\quad Uncertainty and fitting cost\\
\hyperlink{ids.2}{\textbf{S2}} & A\quad Overlap and duplicate audit & \hyperlink{ids.18}{\textbf{S18}} & E\quad Full-length PCA comparison\\
\hyperlink{ids.3}{\textbf{S3}} & B\quad Standalone and marginal mAP & \hyperlink{ids.19}{\textbf{S19}} & E\quad Compression budgets\\
\hyperlink{ids.4}{\textbf{S4}} & B\quad Coordinate interventions & \hyperlink{ids.20}{\textbf{S20}} & E\quad Neighborhood sensitivity\\
\hyperlink{ids.5}{\textbf{S5}} & B\quad Rank and transfer & \hyperlink{ids.21}{\textbf{S21}} & F\quad Original external evaluation\\
\hyperlink{ids.6}{\textbf{S6}} & B\quad 54 paired model results & \hyperlink{ids.22}{\textbf{S22}} & F\quad First video test\\
\hyperlink{ids.7}{\textbf{S7}} & C\quad Rewiring and weight changes & \hyperlink{ids.23}{\textbf{S23}} & F\quad Second video test\\
\hyperlink{ids.8}{\textbf{S8}} & C\quad Verified geometry & \hyperlink{ids.24}{\textbf{S24}} & F\quad Nighttime decision\\
\hyperlink{ids.9}{\textbf{S9}} & C\quad Purity versus overlap & \hyperlink{ids.25}{\textbf{S25}} & G\quad Single-head latency\\
\hyperlink{ids.10}{\textbf{S10}} & C\quad Density and retrieval & \hyperlink{ids.26}{\textbf{S26}} & G\quad Traffic replay\\
\hyperlink{ids.11}{\textbf{S11}} & C\quad 27 density comparisons & \hyperlink{ids.27}{\textbf{S27}} & H\quad Sampling and source effects\\
\hyperlink{ids.12}{\textbf{S12}} & D\quad Local and global agreement & \hyperlink{ids.28}{\textbf{S28}} & H\quad Gallery composition\\
\hyperlink{ids.13}{\textbf{S13}} & D\quad Residual information & \hyperlink{ids.29}{\textbf{S29}} & H\quad Historical benchmarks\\
\hyperlink{ids.14}{\textbf{S14}} & D\quad Axis scores and shrinkage & \hyperlink{ids.30}{\textbf{S30}} & H\quad Historical compression\\
\hyperlink{ids.15}{\textbf{S15}} & E\quad NAP and metric baselines & \hyperlink{ids.31}{\textbf{S31}} & H\quad Reproduction index\\
\hyperlink{ids.32}{\textbf{S32}} & H\quad Camera offsets & \hyperlink{ids.33}{\textbf{S33}} & H\quad Residual directions\\
\hyperlink{ids.34}{\textbf{S34}} & I\quad Spectrum and rotation & \hyperlink{ids.35}{\textbf{S35}} & I\quad Direction selection\\
\hyperlink{ids.36}{\textbf{S36}} & J\quad Transfer and seeds & \hyperlink{ids.37}{\textbf{S37}} & J\quad Domain and enhancement\\
\hyperlink{ids.38}{\textbf{S38}} & J\quad Sources and published results & &\\
\end{grid}
\renewcommand{\arraystretch}{1.19}
\idsBest{Bold teal} marks the highest comparable score or the lowest error, latency or storage cost. Ties at displayed precision share the mark. Highlights indicate numerical results only.
\sub{How to read the evidence}
Section F identifies comparisons fixed internally before scoring. Only Vote versus IDS-S at 2048 dimensions was primary on NiVe1303. B--E and H--J revisit existing data. G reports deployment. Draws share images and checkpoints.

\clearpage
\begingroup
\renewcommand{\thepage}{0a}
\panel{S0a \quad A \quad Protocol and evidence}{Notation and terminology}
\small\setlength{\parskip}{4pt}
\textbf{Vehicle re-identification (ReID).} The query is a vehicle image. The gallery is the collection searched for the same vehicle. A descriptor is a vector representing one image. A head is an output branch of the encoder. Calibration fits a transformation of descriptors to a target site while keeping the encoder frozen.
\sub{Which parts of IDS change?}
For a jointly trained model, the table counts heads used to fit the transformation. Each method stores one vector from head one. Two crops form a reciprocal pair if each ranks the other among its five closest neighbors. A vote counts a head that lists the other crop as a neighbor.
\begin{grid}{lclll}
Method & Heads & Local pair weights & Global scatter & Enhancement\\\midrule
Equal NAP & 1 & Unit weights & No & No\\
IDS-S (S) & 1 & Reciprocal ranks & No & No\\
Vote & 4 & Ranks and votes & No & No\\
IDS-GL (GL, Mix) & 1 & Reciprocal ranks & Half & No\\
IDS-D (D1) & 1 & Ranks and density & No & No\\
IDS-D (D4) & 4 & Ranks, votes and density & No & No\\
IDS-Net (Net) & 4 & Ranks and votes & No & Yes\\
\end{grid}
\textbf{IDS-Net} denotes the full procedure, with no additional target training. IDS-S denotes single-head suppression and IDS-GL combines global and local variation. The original comparison on S21 used the available heads, including just one for independent models. Density measures how much closer a pair is than the neighborhood boundary. Verified nuisance attribute projection (NAP) uses labeled matches. Equal NAP is our unlabeled control.
\sub{What happens to a descriptor?}
\textbf{Suppression and enhancement.} A direction $v$ is a unit vector. The coordinate $v^\top x$ measures a descriptor $x$ along it. IDS subtracts $VV^\top x$ for four orthogonal directions in $V$. IDS-Net then increases the remaining vector's projection onto the 16 directions in $U$ by 50\%. The final vector is normalized to unit length.

\textbf{Local and global.} Local scatter summarizes differences across graph edges. Global scatter uses the whole pool. IDS-GL averages the two trace-normalized matrices. Agreement instead weights directions halfway between matched local and global axes by the cosine of their angle. Purity is the fraction of edge weight on correct pairs. Coverage describes which same-vehicle changes those pairs represent.

\textbf{Two PCA controls.} Principal component analysis (PCA) orders directions by variance. PCA-Remove subtracts the leading four while keeping 2048 dimensions. At 64, 128 or 256 dimensions, PCA-Compress retains the leading coordinates. Base means raw at 2048 and direct compression otherwise. IDS + PCA fits compression after calibration.
\sub{How to read the tables}
\textbf{Models and samples.} D2 and D3 denote DINOv2 and DINOv3. S1 as a model means one independently trained head. J4-S uses the first of four jointly trained heads and J4-C concatenates them. Page S1 lists datasets. S01--S05 are video scenes. Protocol A assembles labeled pairs. Protocol B samples images without grouping by identity. A draw is one calibration sample. P followed by an experiment number refers to a study in the repository.

\textbf{Metrics.} Average precision (AP) averages precision at each correct rank. Its query mean is mAP. R1 and R5 count the percentage of queries with a match by rank one or five. Mean inverse negative penalty (mINP) averages precision at the last correct rank. Differences are percentage points (pp). CI denotes confidence interval. P50 is median latency. P95 is its 95th percentile. \hyperlink{ids.0}{\textbf{Return to S0}}
\clearpage\endgroup
\setcounter{page}{1}

\panel{S1 \quad A \quad Protocol and evidence}{Populations and filters}
\sub{Table S1. Cross-dataset evaluation splits and target filters}
CC removes same-vehicle, same-camera matches. Counts exclude queries without eligible positives.
\begin{grid}{llrrl}
Use & Target & Valid queries & Gallery & Filtering\\\midrule
External & HD [36] &1163&23225&CC, eight queries excluded\\
External & VRU [40] &8000&83595&No camera filter\\\midrule
Internal & HD [36] &150&1632&CC\\
Internal & VRU [40] &1600&6193&No camera filter\\
Internal & VRIC [37] &2811&2811&CC\\
Internal & CityFlow-ReID [38, 39] &66&7536&CC, training-side split\\
Internal & VRAI [41] &2397&2397&CC\\
Night & NiVe1303 [42] &2887&11778&Same ID and view prefix excluded\\
\end{grid}
S22 and S23 describe the separate traffic video splits.
Encoders trained on VeRi-776 [24] or VeRi-Wild [25] stay frozen. Internal and external refer to evaluation splits on other datasets. Neither uses the source test split. HD refers to the University of Bath RoundaboutHD release (doi:10.15125/BATH-01574). VRU is the aerial dataset of Lu, Xu and Li (doi:10.3390/rs14184603). The external VRU query list uses one image per identity sampled with seed 721. The CityFlow figures are internal diagnostics on AI City 2021 Track 2 and should not be compared with official challenge scores.
\sub{How to reproduce the comparisons}
\textbf{Calibration.} Normalize each output, omit self matches and construct the mutual top-five graph. Use stable input order to break ties. Measure near-pair differences in branch one, remove four directions and normalize again. For the earlier IDS-Net method, apply the sixteen-direction enhancement before final normalization as specified in main-paper Section III.

\textbf{Evaluation.} Use the same gallery, filtering and query list for every arm of a paired comparison. Rank by cosine similarity. Aggregate repeat draws within checkpoints before combining models for the three-domain controls. Avoid pooling queries across datasets of very different sizes. The raw values on S21 and S27 refer to different populations.

\textbf{Checks.} The P1304--P1320 replay compared per-query AP, rank one, rank five and inverse negative penalty with historical hard suppression for all 378 pools. The maximum absolute discrepancy was zero. This check verifies numerical consistency on those inputs only.
\sub{Sources and model key}
The manuscript cites weighted NAP [8], cross-view quadratic discriminant analysis (XQDA) [9], reciprocal re-ranking [16] and Facebook AI Similarity Search (FAISS) [46]. Training seeds are 2027, 3407 and 7777. See S0a for model codes.
\url{https://gitee.com/robertwangwang/Dinov3ForMBR}

\panel{S2 \quad A \quad Protocol and evidence}{Overlap and duplicate audit}
We revisited the same external retrieval lists after scoring. The analysis contains 1596 readouts for 36 checkpoint--target combinations. Suppression uses all available heads for the graph unless stated otherwise. All differences below are paired mAP changes with 95\% intervals in pp.
\sub{Table S2. External transfer to HD and VRU, paired mAP changes}
\begin{grid}{lll}
Contrast & HD & VRU\\\midrule
Suppression minus raw & +2.078 [1.902, 2.267] & +0.260 [0.242, 0.277]\\
Selected minus control, one axis & +0.515 [0.474, 0.559] & +0.056 [0.051, 0.061]\\
Suppression minus energy control & +1.613 [1.447, 1.778] & +0.086 [0.069, 0.102]\\
Suppression minus PCA-Remove & +1.268 [1.052, 1.480] & $-0.515$ [$-0.545,-0.483$]\\
Full minus suppression & $-0.007$ [$-0.080$, 0.071] & $-0.127$ [$-0.138,-0.117$]\\
Four heads minus one, suppression & +0.062 [$-0.001$, 0.126] & +0.011 [$-0.002$, 0.023]\\
\end{grid}
Only the final row restricts the comparison to joint models. Suppression alone improved 18 of 18 HD checkpoints and 15 of 18 VRU checkpoints. On VRU the VeRi-776 group gained 0.017 pp from suppression and then lost 0.104 pp from enhancement. The Wild group gained 0.503 pp and then lost 0.151 pp. Rounding can affect the sum.
\sub{Table S3. Direction and first-match diagnostics on external targets}
\begin{grid}{lrr}
Measurement & HD & VRU\\\midrule
Mean within-model Spearman correlation, score vs.\ removal gain &0.351&0.376\\
Beneficial single removals among four selected axes per model &50/72&52/72\\
Wrong to correct, share of all valid queries &2.608\%&1.285\%\\
Correct to wrong, share of all valid queries &1.056\%&0.874\%\\
Distinct identity codes among 400 calibration images &261&388\\
Codes appearing only once &164&376\\
Fraction of edge weight linking identical codes &35.58\%&1.71\%\\
\end{grid}
\sub{What survived the duplicate audit?}
All 458 HD query--gallery identical-content pairs had the same identity code and camera. Filtering already excluded them. The single VRU identical-content pair carried different codes. Excluding it left the mean gain unchanged to five decimal places.

HD still has 184 identity codes shared between calibration and evaluation. The 733 queries whose code appeared in calibration gained 2.010 pp on average. The remaining 430 gained 2.194 pp. Code equality across partitions still needs semantic verification.
\note{The hash audit answers whether a duplicate could influence the ranking. Subgrouping the queries cannot replace a fresh calibration pool with verified identity separation.}

\panel{S3 \quad B \quad Ranking effects}{Standalone and marginal mAP}
The four-dimensional basis $V$ comes from the reciprocal graph. For a unit descriptor $x$ we evaluate normalized $V^\top x$ alone and the normalized residual $(I-VV^\top)x$. Alone is the four-dimensional mAP. Excess subtracts the exact expectation of random ranking. Marginal subtracts residual mAP from unmodified mAP.
\sub{Table S4. Cross-dataset mAP, isolated features and marginal effects}
\begin{grid}{lrrrrrr}
Target & Models & Chance & Alone & Excess & Residual & Marginal\\\midrule
VRIC & 9 & 0.303 & 1.232 & 0.929 & 41.928 & -2.953\\
CityFlow & 9 & 1.261 & 4.826 & 3.564 & 47.428 & -1.124\\
HD & 18 & 0.807 & 4.595 & 3.788 & 64.263 & -4.238\\
VRU & 18 & 0.197 & 2.133 & 1.937 & 38.202 & -0.978\\
\end{grid}
In 53 of 54 comparisons the projected descriptor exceeded chance while restoring it to the residual lowered mAP. The exception was DINOv2 S1, VeRi-776 seed 2027, on VRU ($+0.051$ pp). Each HD and VRU fit used the P1018 sampler (S27), seed 1001. CityFlow and VRIC used fixed pools. These samples differ from the external test.
\sub{Table S5. Target retrieval as the removed component is rescaled}
For coefficient $a$ we rank by cosine after applying $x-aVV^\top x$. Negative $a$ amplifies the component. Values are mean mAP changes in pp across the 54 comparisons.
\begin{grid}{lrrrrrr}
Basis & $-0.50$ & 0 & 0.25 & 0.50 & 0.75 & 1.00\\\midrule
Local differences & $-2.752$ & \idsBest{0} &\idsBest{1.104}&\idsBest{1.884}&\idsBest{2.309}&\idsBest{2.418}\\
Global PCA & $-1.779$ & \idsBest{0} &0.586&0.858&0.757&0.591\\
Random & \idsBest{$-0.002$} & \idsBest{0} & $-0.001$ &0.000&$-0.001$&$-0.002$\\
\end{grid}
At full removal, replacing residual dot products by cosine added 1.023 pp. The mean gain therefore reflects both deletion and the change in scale. In the 18 joint comparisons, a probe using the other three heads predicted the four coordinates with mean $R^2=0.99485$. Shuffling test correspondence reduced this to $-0.97680$. Predictability applies only to these coordinates.
\sub{Table S6. Selecting a rule with one target held out (P1249--P1250)}
A soft rule trained on labeled gains from the other three domains used only calibration statistics at inference. The final column compares its mAP with fixed local suppression on the same images.
\begin{grid}{lrrrrr}
Held-out target &mAP &R1 &R5 &mINP & Difference (pp)\\\midrule
HD &63.102&76.667&85.815&40.546&$-1.161$\\
VRU &38.169&66.566&77.427&14.047&$-0.033$\\
CityFlow &47.364&67.003&73.906&13.518&$-0.064$\\
VRIC &41.938&32.689&52.093&41.938&+0.011\\
\end{grid}
\note{The learned rule improved on raw descriptors but fell short of fixed local suppression on three domains. The held-out folds can share source weights.}

\panel{S4 \quad B \quad Ranking effects}{Coordinate interventions}
This is the same intervention as on S3, with $\alpha=1-a$. The extended sweep reports absolute scores. The 54 checkpoint--target combinations comprised 18 each on VRU and RoundaboutHD and nine each on VRIC and CityFlow-ReID. Each combination received equal weight. We retained the original calibration draw and used all available heads to estimate the directions. No enhancement was applied.
\sub{Table S7. Restoring the projected component on target galleries}
For each unit descriptor $x$, let $P$ project onto the four selected directions. We normalized $(I-P)x+\alpha Px$ and recomputed the full gallery ranking. Scores are percentages.
\begin{grid}{rrrrr}
Amplitude $\alpha$ & mAP & Rank-1 & Rank-5 & mINP\\\midrule
0.00 &\idsBest{49.048}&\idsBest{64.580}&75.723&\idsBest{27.787}\\
0.10 &49.035&64.561&\idsBest{75.724}&27.785\\
0.25 &48.938&64.550&75.639&27.716\\
0.50 &48.513&64.214&75.445&27.356\\
0.75 &47.733&63.572&75.065&26.607\\
1.00 &46.629&62.793&74.120&25.595\\
1.25 &45.325&61.615&73.023&24.434\\
1.50 &43.877&60.252&71.666&23.149\\
2.00 &40.770&57.679&68.765&20.353\\
3.00 &34.637&52.951&63.545&15.034\\
\end{grid}
\sub{Table S8. Restoring individual directions on target galleries}
We ordered the axes by decreasing eigenvalue of the local scatter and scored all 16 subsets. The first column of gains adds a single axis to the residual. The Shapley contribution averages its marginal gain over all 24 insertion orders. Gains are mAP percentage points.
\begin{grid}{lrrr}
Axis & Added alone & Shapley contribution & Positive contributions\\\midrule
1 & $-2.028$ & $-1.948$ & 5/54\\
2 & $-0.477$ & $-0.427$ & 7/54\\
3 & $-0.153$ & $-0.121$ & 17/54\\
4 & \idsBest{$+0.066$} & \idsBest{$+0.077$} & \idsBest{37}/54\\
\end{grid}
\sub{Choice of negative}
A separate architecture selected both the best positive and the strongest competing vehicle. The mean projected margin was $-0.00321$, compared with $+0.02867$ when replacing the competitor with a random different vehicle. The margin fell in all 54 combinations but became negative in only 32. The selector used DINOv3 S1 for DINOv2 and DINOv2 for both DINOv3 models, with matched training source and seed.
\note{Three within-subspace rotations changed the mean number of negative contributions from 2.78 to 3.22 while preserving the total. Individual axis signs depend on the basis.}

\panel{S5 \quad B \quad Ranking effects}{Rank and transfer}
The same 54 combinations as on S4 were evaluated with new calibration pools. Protocol A used 200 identities with two images each. Protocol B sampled 400 images without identity grouping. Each used the first archived draw (1001) per target. We ranked directions by decreasing eigenvalue of the first-head reciprocal scatter. Queries and gallery images remained fixed. This replay concerns the rank of the removed space. The output still has 2048 coordinates.
\sub{Table S9. Suppression rank with random target calibration images}
\begin{grid}{rrrrrr}
Rank & mAP (\%) & Rank-1 (\%) & Rank & mAP (\%) & Rank-1 (\%)\\\midrule
0&46.629&62.793&10&48.498&64.218\\
1&48.052&63.906&12&48.453&64.197\\
2&48.433&64.180&16&48.387&64.164\\
3&48.595&64.254&24&48.067&64.178\\
4&48.663&64.300&32&47.681&63.949\\
5&\idsBest{48.680}&\idsBest{64.325}&48&47.000&63.325\\
6&48.648&64.255&64&46.466&63.108\\
7&48.633&64.165&96&45.380&62.508\\
8&48.533&64.133&128&44.187&61.695\\
\end{grid}
\sub{Table S10. Rule transfer from three development targets to a fourth}
The rank rule chose from Table S9. The broader rule also included PCA removal, equal reciprocal weights, full IDS-Net, ten covariance adjustments and five strengths based on eigenvalues. Each training target received equal weight. Ties favored the lower experiment number. All differences below are relative to fixed rank four under B.
\begin{grid}{lrrr}
Held target & Selected rank & Rank gain (pp) & Broader rule gain (pp)\\\midrule
VRU &4&\idsBest{0.000}&\idsBest{0.000}\\
RoundaboutHD &4&\idsBest{0.000}&$-0.112$\\
VRIC &5&\idsBest{$-0.140$}&\idsBest{$-0.140$}\\
CityFlow-ReID &4&\idsBest{0.000}&\idsBest{0.000}\\
Combination mean &--&\idsBest{$-0.023$}&$-0.061$\\
\end{grid}
The broader rule used eigenvalue-based soft suppression on RoundaboutHD. Its mean paired change was $-0.061$ pp $[-0.094,-0.027]$ under B and $-0.051$ pp $[-0.124,0.028]$ under A. Intervals resample query identities within each target 2000 times, sharing the draws across checkpoints and holding the selected rule fixed.

With access to the scores, the best common ranks were five under B and eight under A. Choosing independently for each combination added 0.410 and 0.371 pp over these respective common ranks.

\panel{S6 \quad B \quad Ranking effects}{54 paired model results}
\sub{Table S11. Three matched diagnostics per source checkpoint and target}
\begingroup\fontsize{9}{10}\selectfont
V/W indicate VeRi-776/Wild. D2 and D3 are independent DINOv2 and DINOv3 models. J4 uses head one. Excess and marginal effects follow S3. Noise, error and Pair compare margin plus cap with IDS-S (S7). High contrasts average 20 draws (S12). Units are pp except scaled error. See S31 for definitions.
\renewcommand{\small}{\fontsize{8.4}{9.2}\selectfont}\renewcommand{\arraystretch}{0.97}
\begin{grid}{llrrrrrrr}
Target & Model & Excess & Marginal & Noise & $10^3\Delta e$ & Pair & High$-$Low & High$-$Raw\\\midrule
HD&V D2 2027&$+2.370$&$-2.423$&$-11.645$&$+0.236$&$-0.762$&$+1.172$&$+1.259$\\
&V D2 3407&$+3.182$&$-2.433$&$-11.933$&$+0.231$&$-0.605$&$+0.952$&$+0.950$\\
&V D2 7777&$+2.724$&$-2.331$&$-12.001$&$+0.208$&$-0.151$&$+1.202$&$+1.385$\\
&V J4 2027&$+6.049$&$-0.985$&$-13.204$&$+1.722$&$-0.161$&$+0.022$&$+0.341$\\
&V J4 3407&$+6.585$&$-0.476$&$-13.844$&$+1.774$&$-0.089$&$+0.152$&$+0.369$\\
&V J4 7777&$+5.581$&$-0.573$&$-14.044$&$+1.849$&$-0.088$&$-0.193$&$+0.523$\\
&V D3 2027&$+7.308$&$-0.678$&$-12.827$&$+1.925$&$+0.315$&$+0.096$&$+0.417$\\
&V D3 3407&$+5.889$&$-1.075$&$-13.822$&$+1.620$&$-0.034$&$+0.060$&$+0.461$\\
&V D3 7777&$+5.843$&$-1.265$&$-13.870$&$+1.787$&$+0.277$&$+0.284$&$+0.649$\\
&W D2 2027&$+1.792$&$-6.621$&$-12.516$&$+2.038$&$+0.144$&$+5.819$&$+6.191$\\
&W D2 3407&$+1.462$&$-7.455$&$-12.577$&$+1.982$&$+0.106$&$+6.207$&$+6.656$\\
&W D2 7777&$+1.551$&$-8.422$&$-12.102$&$+2.346$&$-0.102$&$+7.487$&$+7.604$\\
&W J4 2027&$+2.870$&$-6.845$&$-13.908$&$+2.319$&$-0.310$&$+6.503$&$+6.558$\\
&W J4 3407&$+3.681$&$-8.555$&$-12.545$&$+2.337$&$-0.761$&$+7.905$&$+8.105$\\
&W J4 7777&$+3.002$&$-7.291$&$-12.810$&$+2.174$&$-0.736$&$+7.009$&$+7.113$\\
&W D3 2027&$+3.639$&$-6.535$&$-13.364$&$+2.037$&$-0.710$&$+5.555$&$+5.649$\\
&W D3 3407&$+2.690$&$-6.786$&$-11.101$&$+2.281$&$-0.549$&$+5.529$&$+5.808$\\
&W D3 7777&$+1.958$&$-5.544$&$-12.718$&$+1.830$&$-0.502$&$+5.829$&$+5.655$\\
\midrule
VRIC&V D2 2027&$+0.493$&$-7.200$&$-7.558$&$+0.216$&$-0.247$&$+6.099$&$+5.508$\\
&V D2 3407&$+0.541$&$-7.136$&$-7.498$&$+0.176$&$-0.052$&$+6.110$&$+5.705$\\
&V D2 7777&$+0.525$&$-7.562$&$-7.373$&$+0.169$&$-0.843$&$+5.593$&$+5.283$\\
&V J4 2027&$+1.123$&$-0.383$&$-8.141$&$+1.230$&$+0.044$&$+0.055$&$-0.119$\\
&V J4 3407&$+1.233$&$-0.439$&$-8.655$&$+1.188$&$+0.223$&$-0.306$&$-0.213$\\
&V J4 7777&$+1.212$&$-0.291$&$-8.285$&$+0.949$&$+0.347$&$-0.016$&$-0.012$\\
&V D3 2027&$+1.099$&$-1.095$&$-8.128$&$+1.175$&$+0.193$&$+0.016$&$+0.079$\\
&V D3 3407&$+1.022$&$-1.027$&$-8.356$&$+0.689$&$+0.371$&$-0.101$&$+0.032$\\
&V D3 7777&$+1.115$&$-1.446$&$-8.377$&$+1.655$&$-0.156$&$+0.062$&$+0.176$\\
\midrule
CityFlow&V D2 2027&$+3.190$&$-1.842$&$-9.231$&$+0.131$&$+0.025$&$-0.932$&$-1.317$\\
&V D2 3407&$+4.066$&$-0.380$&$-8.948$&$+0.225$&$-0.513$&$+1.045$&$+0.102$\\
&V D2 7777&$+3.741$&$-1.454$&$-9.396$&$+0.181$&$+0.037$&$+1.143$&$+0.283$\\
&V J4 2027&$+3.602$&$-1.033$&$-10.692$&$+1.147$&$+0.060$&$+0.121$&$-0.145$\\
&V J4 3407&$+4.193$&$-1.562$&$-11.275$&$+1.515$&$+0.187$&$+2.046$&$+1.440$\\
&V J4 7777&$+3.659$&$-1.521$&$-10.493$&$+1.694$&$-1.778$&$+0.404$&$+0.009$\\
&V D3 2027&$+3.386$&$-1.152$&$-10.718$&$+1.639$&$-0.411$&$+0.651$&$+0.362$\\
&V D3 3407&$+3.738$&$-0.493$&$-10.858$&$+1.926$&$-0.494$&$+1.313$&$+0.810$\\
&V D3 7777&$+2.507$&$-0.676$&$-10.520$&$+1.339$&$-0.410$&$+1.541$&$+0.538$\\
\midrule
VRU&V D2 2027&$+2.165$&$+0.051$&$-1.282$&$+0.086$&$-0.006$&$+0.256$&$+0.306$\\
&V D2 3407&$+2.012$&$-0.460$&$-1.193$&$+0.084$&$-0.213$&$+0.403$&$+0.347$\\
&V D2 7777&$+1.876$&$-0.234$&$-1.583$&$+0.091$&$+0.263$&$+0.441$&$+0.521$\\
&V J4 2027&$+1.891$&$-0.566$&$-3.660$&$+0.764$&$+0.194$&$-0.111$&$+0.058$\\
&V J4 3407&$+2.178$&$-0.499$&$-2.663$&$+1.093$&$-0.071$&$+0.208$&$+0.197$\\
&V J4 7777&$+1.853$&$-0.063$&$-2.486$&$+0.754$&$-0.083$&$+0.235$&$+0.240$\\
&V D3 2027&$+2.406$&$-0.010$&$-2.684$&$+0.721$&$-0.101$&$+0.078$&$+0.173$\\
&V D3 3407&$+2.296$&$-0.209$&$-3.010$&$+0.858$&$+0.119$&$+0.056$&$+0.214$\\
&V D3 7777&$+1.930$&$-0.334$&$-2.413$&$+0.378$&$-0.075$&$+0.127$&$+0.272$\\
&W D2 2027&$+2.077$&$-1.292$&$-0.895$&$+0.202$&$-0.079$&$+0.644$&$+0.847$\\
&W D2 3407&$+2.238$&$-1.071$&$-0.783$&$+0.424$&$-0.022$&$+0.542$&$+0.825$\\
&W D2 7777&$+2.158$&$-1.156$&$-0.640$&$+0.193$&$+0.002$&$+0.300$&$+0.682$\\
&W J4 2027&$+1.550$&$-2.116$&$-0.243$&$+0.589$&$-0.025$&$+1.751$&$+1.760$\\
&W J4 3407&$+1.486$&$-1.811$&$-1.145$&$+0.330$&$+0.118$&$+1.441$&$+1.561$\\
&W J4 7777&$+1.359$&$-2.109$&$-0.938$&$+0.673$&$-0.209$&$+1.687$&$+1.794$\\
&W D3 2027&$+1.759$&$-2.022$&$-0.793$&$+0.440$&$+0.025$&$+1.158$&$+1.358$\\
&W D3 3407&$+1.862$&$-1.792$&$-1.199$&$+1.066$&$-0.110$&$+1.266$&$+1.380$\\
&W D3 7777&$+1.762$&$-1.913$&$-0.663$&$+0.340$&$-0.053$&$+1.379$&$+1.478$\\
\end{grid}\endgroup

\panel{S7 \quad C \quad Pair coverage}{Rewiring and weight changes}
We compared first-head suppression rules on the S5 pools. Pair purity is one minus the fraction of weight on incorrect matches. The reference used the 200 verified pairs from A. For B, a difference from that reference includes the effect of sampling different images. In both tests we fixed the four-dimensional projection rank. Means give equal weight to each of the 54 combinations.
\sub{Table S12. Rewiring verified target pairs at fixed graph degrees}
For seeds 1501, 1502 and 1503 we shuffled the 200 pairs, randomized their orientation and cyclically shifted the second endpoints of the first $m$ pairs. We averaged over permutations. Error is the spectral norm of the difference between mean scatters. Flip is the percentage of fixed positive--negative pairs that changed order relative to the verified reference.
\begin{grid}{rrrrr}
Changed pairs & Error & Overlap & Flip (\%) & mAP (\%)\\\midrule
0   &\idsBest{0.00000}&\idsBest{1.000}&\idsBest{0.000}&\idsBest{51.151}\\
10  &0.01336&0.792&1.509&50.765\\
20  &0.01727&0.675&2.042&50.481\\
50  &0.03068&0.494&3.031&49.682\\
100 &0.05161&0.367&3.781&48.668\\
200 &0.09041&0.256&4.225&47.582\\
\end{grid}
\sub{Table S13. Reweighting fixed target edges under image sampling (B)}
For an edge with cosine $s$, subtract the larger of the two endpoints' sixth-neighbor similarities. Divide this margin by the median edge margin and clip to $[0.25,2]$. Margin multiplies the original rank weight by this factor. Cap limits the product of edge weight and squared descriptor distance to the median such product under the original weights. The combined rule applies Margin before Cap. All rules then normalize edge weights to sum to one.
\begin{grid}{lrrrrr}
Rule & Incorrect weight (\%) & Error & Overlap & mAP (\%) & Rank-1 (\%)\\\midrule
Equal &81.68&\idsBest{0.03168}&0.253&48.298&64.010\\
IDS-S &74.68&0.03213&0.268&\idsBest{48.663}&\idsBest{64.300}\\
Margin &\idsBest{66.51}&0.03281&0.223&48.525&64.190\\
Cap &74.36&0.03246&\idsBest{0.270}&48.497&64.197\\
Margin then Cap &66.84&0.03318&0.255&48.506&64.237\\
\end{grid}
For the combined rule, the two terms on the right of the scatter error bound fell on average from 0.04019 and 0.02785 to 0.03507 and 0.01797. The error itself increased. The combined rule reduced mAP in 35 of 54 combinations. Its changes on VRU, RoundaboutHD, VRIC and CityFlow-ReID were $-0.018$, $-0.262$, $-0.013$ and $-0.366$ pp, respectively.
\note{The fixed-pair bound was developed after examining the uniform bound. Its coverage uses the verified reference. Neither bound certifies a gain in average precision.}

\panel{S8 \quad C \quad Pair coverage}{Verified geometry}
Protocol A supplies 108 paired fits over 27 checkpoint--target combinations. Write the orthonormal IDS-S and NAP bases as $V_I,V_N$. Factor their cross-product as
\[
 V_I^\top V_N=L\,\mathrm{diag}(\sigma_1,\ldots,\sigma_4)R^\top,
 \qquad \sigma_1\geq\cdots\geq\sigma_4 .
\]
The columns of $V_I L$ and $V_N R$ are paired principal directions. The first two pairs are closer and the last two more divergent. Mean principal angles were $30.25^\circ$, $43.65^\circ$, $60.37^\circ$ and $78.94^\circ$. The rotation requires verified pairs even when the columns ultimately removed belong to IDS-S.
\sub{Table S14. Four-axis replacements using verified target directions}
Every row removes four axes from the same original descriptor and then normalizes. Each group contributes two columns. Orthogonality follows from the zero off-diagonal entries of the rotated cross-product.
\begin{grid}{llrrr}
Closer pair & Divergent pair & mAP & Rank-1 & Change from IDS-S (pp)\\\midrule
IDS-S & IDS-S & 54.062 &61.249&0\\
NAP & IDS-S & 54.756 &61.655&+0.695\\
IDS-S & NAP & 55.611 &62.408&+1.549\\
NAP & NAP & \idsBest{56.309} &\idsBest{62.685}&\idsBest{+2.247}\\
\end{grid}
For scores $M_{ab}$, where one denotes a NAP replacement and zero keeps the original group, the attribution to the divergent pair is
\[
 C_D=\tfrac12[(M_{01}-M_{00})+(M_{11}-M_{10})].
\]
The analogous closer attribution sums with $C_D$ to the total gap. We average the two possible replacement orders so that neither group always enters first.
\sub{Table S15. Paired target mAP changes (pp) with 95\% intervals}
The first two rows remove only the named IDS-S pair relative to raw. The last two rows give replacement contributions within the fixed four-axis budget above.
\begin{grid}{llll}
Pair & VRIC & CityFlow & HD\\\midrule
Closer & \idsBest{+3.032} [+2.783, +3.303] & \idsBest{+1.589} [+0.976, +2.278] & \idsBest{+1.897} [+1.316, +2.499]\\
Divergent & -0.077 [-0.190, +0.041] & -0.542 [-0.956, -0.164] & -0.200 [-0.368, -0.023]\\
Closer & +0.402 [+0.285, +0.527] & +1.215 [+0.730, +1.718] & +0.472 [+0.338, +0.611]\\
Divergent & \idsBest{+0.581} [+0.436, +0.722] & \idsBest{+3.285} [+2.481, +4.124] & \idsBest{+0.786} [+0.574, +1.000]\\
\end{grid}
The divergent pair accounts for $1.551/2.247$, approximately 69\% of the equal-domain supervised gap. Removing just the closer pair yielded 54.317\% mAP. Removing the leading two local eigenvectors without the supervised rotation yielded 54.056\%.
\note{The 69\% figure allocates an observed performance difference under one grouping. It does not measure the fraction of nuisance information in the descriptor.}

\panel{S9 \quad C \quad Pair coverage}{Purity versus overlap}
We used identity labels only after fitting. Pair purity is the share of graph weight assigned to true same-vehicle pairs. Energy additionally weights each pair by its squared feature distance. Effective edge count is $(\sum w)^2/\sum w^2$ over undirected edges.
\sub{Table S16. Target graph changes from IDS-S to D1}
\begin{grid}{lrrrrrrr}
Target & Purity & New & Energy & New & Edges & New & $\Delta O$\\\midrule
HD&46.927&\idsBest{67.818}&35.570&\idsBest{54.051}&410.033&301.645&-1.763\\
VRIC&9.534&\idsBest{23.300}&5.259&\idsBest{12.578}&463.898&319.863&2.180\\
CityFlow&39.823&\idsBest{60.437}&30.466&\idsBest{46.651}&487.787&340.112&-3.873\\
NiVe1303&16.208&\idsBest{27.902}&13.589&\idsBest{22.930}&358.732&244.881&-1.829\\
VRU&4.960&\idsBest{10.170}&3.607&\idsBest{6.766}&363.137&248.787&-1.096\\
VRAI&9.628&\idsBest{18.182}&7.567&\idsBest{13.813}&443.186&295.300&-1.977\\
\end{grid}
\sub{Table S17. Target graph changes from Vote to D4}
\begin{grid}{lrrrrrrr}
Target & Purity & New & Energy & New & Edges & New & $\Delta O$\\\midrule
HD&47.904&\idsBest{68.098}&36.453&\idsBest{54.465}&401.798&295.317&-1.646\\
VRIC&10.344&\idsBest{24.000}&5.698&\idsBest{13.018}&431.306&294.913&1.842\\
CityFlow&42.430&\idsBest{62.060}&32.942&\idsBest{48.711}&459.548&319.974&-4.172\\
NiVe1303&16.803&\idsBest{28.323}&14.113&\idsBest{23.342}&348.179&237.452&-2.165\\
VRU&5.171&\idsBest{10.312}&3.780&\idsBest{6.896}&354.753&242.481&-1.204\\
VRAI&10.082&\idsBest{18.586}&7.884&\idsBest{14.088}&428.258&282.952&-2.090\\
\end{grid}
Each New column reports the preceding quantity after density weighting. Purity and energy are percentages. Overlap $O=100\|V^\top V_{\rm ID}\|_F^2/4$ compares the fitted rank-four basis to the leading four directions of verified within-vehicle differences in the same pool. The final column gives its change in pp.
\sub{Interpretation and checks}
The density weights on S10 concentrated on fewer edges and increased the same-vehicle share of both mass and energy in every domain. Only VRIC gained overlap for both graphs. In CityFlow, four-head purity rose from 42.430\% to 62.060\% while overlap fell by 4.172 pp.

We reconstructed all 36 earlier density bases with overlap error below $10^{-12}$. In 216 compression checks covering one checkpoint and draw per target, the largest cosine discrepancy between combined and sequential transforms was below $10^{-8}$.
\note{Close same-vehicle pairs can cover a narrow range of appearances. The verified reference also depends on which vehicles recur in the pool. Neither overlap nor purity proves why a ranking changed.}

\panel{S10 \quad C \quad Pair coverage}{Density and retrieval}
We reused the joint checkpoints and pools from S16 and S24. Each of 27 checkpoint--target combinations has 20 draws of 400 images. HD, VRU and NiVe1303 use six models each. VRIC, CityFlow and VRAI use three each. Table V used a different model set, pool and evaluation split. NiVe1303 was already scored.
\sub{Table S18. Cross-dataset mAP (\%) with one 2048-dimensional head}
\begin{grid}{lrrrrrrr}
Target & Equal & S & D1 & Vote & D4 & Net & GL\\\midrule
HD&66.115&66.639&66.833&66.689&\idsBest{66.839}&66.632&66.759\\
VRIC&42.523&42.567&\idsBest{42.694}&42.636&42.682&42.431&42.424\\
CityFlow&51.808&52.060&52.275&52.261&52.367&\idsBest{52.685}&50.282\\
NiVe1303&15.505&15.576&15.671&15.623&15.696&15.544&\idsBest{15.715}\\
VRU&38.116&38.156&38.169&38.220&38.193&38.008&\idsBest{38.970}\\
VRAI&39.388&39.377&39.452&39.451&39.465&39.259&\idsBest{40.432}\\
\end{grid}
\sub{Table S19. Target mAP change from IDS-S to D1 (pp)}
\begin{grid}{lrrrrrr}
Target & 64 & 128 & 256 & 2048 & 2048-D 95\% interval & Wins\\\midrule
HD&0.193&0.092&0.069&0.194&$[+0.077,+0.320]$&4/6\\
VRIC&0.142&0.101&0.097&0.127&$[+0.074,+0.180]$&3/3\\
CityFlow&0.282&0.261&0.245&0.215&$[-0.082,+0.519]$&3/3\\
NiVe1303&0.049&0.025&0.015&0.095&$[+0.079,+0.111]$&6/6\\
VRU&-0.043&-0.057&-0.045&0.012&$[-0.006,+0.032]$&4/6\\
VRAI&0.050&0.083&0.058&0.076&$[+0.019,+0.136]$&3/3\\
\end{grid}
\sub{Table S20. Target mAP change from Vote to D4 (pp)}
\begin{grid}{lrrrrrr}
Target & 64 & 128 & 256 & 2048 & 2048-D 95\% interval & Wins\\\midrule
HD&0.130&0.067&0.048&0.151&$[+0.047,+0.262]$&4/6\\
VRIC&0.071&0.041&0.064&0.046&$[-0.009,+0.103]$&2/3\\
CityFlow&0.169&0.149&0.165&0.107&$[-0.167,+0.375]$&2/3\\
NiVe1303&0.028&0.006&-0.006&0.073&$[+0.059,+0.088]$&6/6\\
VRU&-0.080&-0.078&-0.082&-0.027&$[-0.048,-0.007]$&2/6\\
VRAI&-0.006&-0.017&0.006&0.015&$[-0.040,+0.069]$&1/3\\
\end{grid}
We average draws within each checkpoint. Wins count positive checkpoint means at 2048 dimensions. Intervals use 2000 paired identity resamples with query weighting and fixed models, draws and galleries. They are unadjusted for multiple comparisons.
\note{On the same edges, D1 gained 0.120 pp over IDS-S and D4 gained 0.061 pp over Vote across six equally weighted targets. D4 versus Equal changes both graph and weights.}

\panel{S11 \quad C \quad Pair coverage}{27 density comparisons}
At 2048 dimensions, compare D1 with IDS-S and D4 with Vote. Each contrast changes weights on fixed reciprocal edges. All columns are differences in percentage points averaged over 20 draws per checkpoint. V and W indicate VeRi-776 and Wild training. J4 deploys only the first head.
\sub{Table S21. Transfer gains and geometry by checkpoint and target}
$P$ is the fraction of weight on true pairs and $O$ is verified subspace overlap. Subscripts identify the number of heads used offline. Night denotes NiVe1303 after unblinding.
\begin{grid}{llrrrrrrrr}
&&\multicolumn{4}{c}{D1 minus IDS-S}&\multicolumn{4}{c}{D4 minus Vote}\\
Target & Model & mAP & R1 & $\Delta P_1$ & $\Delta O_1$ & mAP & R1 & $\Delta P_4$ & $\Delta O_4$\\\midrule
HD&V J4 2027&$+0.104$&$+0.133$&$+20.875$&$-2.390$&$+0.056$&$+0.133$&$+19.746$&$-2.503$\\
&V J4 3407&$-0.168$&$-0.533$&$+20.947$&$-1.581$&$-0.184$&$-0.133$&$+19.786$&$-1.407$\\
&V J4 7777&$-0.052$&$+0.300$&$+21.038$&$-2.817$&$-0.155$&$+0.033$&$+19.856$&$-2.206$\\
&W J4 2027&$+0.363$&$+0.133$&$+21.391$&$-1.521$&$+0.257$&$+0.033$&$+21.065$&$-1.696$\\
&W J4 3407&$+0.591$&$+0.200$&$+20.451$&$-0.272$&$+0.608$&$+0.467$&$+20.247$&$-0.169$\\
&W J4 7777&$+0.328$&$+0.367$&$+20.648$&$-1.995$&$+0.322$&$+0.300$&$+20.465$&$-1.894$\\
\midrule
VRIC&V J4 2027&$+0.159$&$+0.146$&$+13.976$&$+2.626$&$+0.136$&$+0.146$&$+13.954$&$+2.102$\\
&V J4 3407&$+0.134$&$+0.091$&$+13.758$&$+2.274$&$+0.197$&$+0.183$&$+13.633$&$+2.255$\\
&V J4 7777&$+0.089$&$+0.004$&$+13.561$&$+1.639$&$-0.194$&$-0.361$&$+13.382$&$+1.169$\\
\midrule
CityFlow&V J4 2027&$+0.256$&$-0.379$&$+20.276$&$-4.245$&$+0.210$&$-0.152$&$+19.456$&$-4.593$\\
&V J4 3407&$+0.001$&$-0.152$&$+20.697$&$-2.968$&$-0.007$&$-0.152$&$+19.735$&$-2.909$\\
&V J4 7777&$+0.388$&$+0.152$&$+20.867$&$-4.408$&$+0.116$&$-0.076$&$+19.699$&$-5.013$\\
\midrule
VRU&V J4 2027&$+0.010$&$+0.147$&$+5.578$&$-1.099$&$-0.053$&$+0.100$&$+5.505$&$-1.148$\\
&V J4 3407&$+0.021$&$+0.169$&$+5.447$&$-1.238$&$-0.057$&$-0.016$&$+5.397$&$-1.377$\\
&V J4 7777&$-0.060$&$-0.075$&$+5.465$&$-0.994$&$-0.123$&$-0.184$&$+5.442$&$-1.028$\\
&W J4 2027&$+0.038$&$+0.169$&$+4.662$&$-1.100$&$+0.010$&$+0.066$&$+4.613$&$-1.484$\\
&W J4 3407&$-0.019$&$-0.016$&$+5.045$&$-0.862$&$-0.018$&$-0.084$&$+4.932$&$-0.914$\\
&W J4 7777&$+0.084$&$+0.088$&$+5.060$&$-1.284$&$+0.078$&$+0.084$&$+4.961$&$-1.275$\\
\midrule
VRAI&V J4 2027&$+0.076$&$+0.111$&$+8.695$&$-1.819$&$+0.062$&$+0.119$&$+8.536$&$-1.707$\\
&V J4 3407&$+0.067$&$+0.115$&$+8.425$&$-2.064$&$-0.001$&$+0.060$&$+8.446$&$-1.566$\\
&V J4 7777&$+0.084$&$+0.075$&$+8.541$&$-2.048$&$-0.017$&$-0.025$&$+8.528$&$-2.996$\\
\midrule
Night&V J4 2027&$+0.094$&$+0.121$&$+12.378$&$-1.063$&$+0.053$&$+0.128$&$+12.167$&$-0.813$\\
&V J4 3407&$+0.054$&$+0.140$&$+12.530$&$-1.055$&$+0.030$&$+0.107$&$+12.371$&$-1.849$\\
&V J4 7777&$+0.043$&$+0.047$&$+12.584$&$-1.979$&$+0.039$&$+0.005$&$+12.374$&$-2.834$\\
&W J4 2027&$+0.200$&$+0.185$&$+10.801$&$-1.571$&$+0.167$&$+0.156$&$+10.672$&$-1.742$\\
&W J4 3407&$+0.135$&$+0.102$&$+11.055$&$-2.422$&$+0.125$&$+0.132$&$+10.893$&$-2.556$\\
&W J4 7777&$+0.043$&$-0.047$&$+10.813$&$-2.883$&$+0.026$&$+0.012$&$+10.642$&$-3.200$\\
\end{grid}
\note{D1 improved mAP in 23 of 27 comparisons and D4 in 17. Each row holds the scoring population fixed. Rows within a target share queries and gallery images.}

\panel{S12 \quad D \quad Direction priority}{Local and global agreement}
\sub{Retrospective design}
RoundaboutHD and VRU motivated the agreement hypothesis. We reused their diagnostic splits and extended the analysis to VRIC and the local CityFlow-ReID split. All four tasks had been examined previously. These are separate from the frozen external comparison in Table V. No test outcomes entered the construction of a basis or its coefficients.

Each draw sampled 400 images without replacement. Draws could overlap. We took the first 400 entries of a random permutation of 2400 images for RoundaboutHD and VRU (seeds 150200--150219), or 1200 for VRIC and CityFlow (150600--150619). Calibration and evaluation shared neither identity codes nor file hashes on these diagnostic splits. Each query represented one identity. We removed same-identity, same-camera gallery entries except on VRU, which lacks camera labels. All queries had valid positives.

\sub{Table S22. Cross-dataset projection controls on the same first head}
Entries are mAP (\%). PCA and IDS-S remove four directions. Mix (IDS-GL) uses the four leading eigenvectors of the equally weighted global covariance and local scatter after each is divided by its trace. The last two columns give mAP and Rank-1 for Agreement ($f_c$ in Table X). A bisector is the unit vector along the sum of two matched principal vectors. Their cosine sets its suppression strength. Each checkpoint and draw receives equal weight within a task.
\begin{grid}{lrrrrrrrr}
Task & Queries & Models & Raw & PCA-Remove & IDS-S & Mix & Agreement & Rank-1\\\midrule
RoundaboutHD &150&18&60.025&62.738&\idsBest{63.950}&63.708&63.761&77.126\\
VRU &1600&18&37.224&38.339&37.713&\idsBest{38.390}&38.027&66.427\\
VRIC &2811&9&38.974&39.992&40.457&40.359&\idsBest{40.983}&31.813\\
CityFlow &66&9&46.304&43.082&\idsBest{47.521}&44.439&46.765&66.860\\
\end{grid}
\sub{Table S23. Target retrieval effects of direction and weight changes}
High and Low delete the two most and least aligned bisectors. Random deletes two orthogonal directions obtained by a Gaussian QR rotation within the four-bisector span. Reverse assigns the four principal cosines in reverse order. Uniform assigns their mean to each bisector. Reversal preserves both the sum and squared norm of the coefficients. The energy removed from an image can still change.
\begin{grid}{lrrr}
Task & High minus Low (pp) & High minus Random (pp) & Agreement minus Reverse (pp)\\\midrule
RoundaboutHD &3.422 [2.800, 4.088]&1.968 [1.589, 2.378]&2.807 [2.306, 3.354]\\
VRU &0.659 [0.591, 0.730]&0.392 [0.351, 0.433]&0.489 [0.438, 0.542]\\
VRIC &1.946 [1.764, 2.123]&1.031 [0.925, 1.135]&1.569 [1.422, 1.722]\\
CityFlow &0.815 [0.308, 1.387]&0.371 [0.108, 0.680]&0.500 [0.157, 0.875]\\
\end{grid}
We computed differences before rounding. Intervals use 2000 paired bootstrap samples of query identities after averaging the differences over draws and checkpoints. They condition on the models, calibration draws and gallery. No multiplicity adjustment was made. The 1080 fits share data and model weights.

\note{All three contrasts in Table S23 remained positive in mean when restricted to the nine VeRi-776 checkpoints common to all tasks. For example, High minus Low was 0.416 pp on RoundaboutHD and 0.188 pp on VRU. The magnitude of the advantage depends on the source models included.}

\panel{S13 \quad D \quad Direction priority}{Residual information}
\sub{Two tests with explicit failure conditions}
For hard suppression, we required positive mean gains and positive lower identity-bootstrap limits for High against both Low and Raw on every task. For soft suppression, we required the same for agreement against Reverse and Uniform. We specified these criteria for the retrospective study after the two-domain pilot. Both failed on the local CityFlow split.

\sub{Table S24. Cross-dataset mAP gains over raw and uniform weighting (pp)}
The final column gives the mean within-fit Spearman correlation between the four principal cosines and the four mAP changes obtained by suppressing one bisector at a time.
\begin{grid}{lrrr}
Task & High minus Raw & Agreement minus Uniform & Mean correlation\\\midrule
RoundaboutHD &3.650 [3.019, 4.303]&1.045 [0.797, 1.323]&0.518\\
VRU &0.779 [0.707, 0.854]&0.151 [0.128, 0.175]&0.462\\
VRIC &1.827 [1.630, 2.016]&0.398 [0.332, 0.461]&0.162\\
CityFlow &0.231 [$-0.275$, 0.755]&0.057 [$-0.091$, 0.213]&0.269\\
\end{grid}
\sub{Separating directions specific to each estimator}
For each of the two least aligned pairs, project the global principal vector onto the orthogonal complement of the local space and normalize. This gives two global residual directions. Exchange global and local to obtain the two local residual directions. Each pair is orthogonal to the two bisectors removed by High. The two residual spaces can overlap each other, so we test them separately.

\sub{Table S25. Target retrieval with and without residual features}
Chance is expected mAP under random permutations. Global and Local report mAP using only the corresponding two coordinates, normalized before retrieval. The last two columns subtract the mAP after deleting the additional residual pair from the mAP of High. Positive values favor retaining that pair.
\begin{grid}{lrrrrr}
Task & Chance (\%) & Global (\%) & Local (\%) & Keep global (pp) & Keep local (pp)\\\midrule
RoundaboutHD &0.807&\idsBest{4.440}&1.621&\idsBest{0.391}&$-0.675$\\
VRU &0.197&\idsBest{0.940}&0.440&$-0.214$&\idsBest{$-0.024$}\\
VRIC &0.303&\idsBest{1.177}&0.589&\idsBest{0.427}&0.051\\
CityFlow &1.261&\idsBest{5.523}&2.177&\idsBest{2.264}&$-0.333$\\
\end{grid}
Both residual pairs retrieved above chance on all tasks. Keeping the global residuals gained 2.264 pp [1.545, 3.087] on CityFlow but lost 0.214 pp on VRU, with a signed interval of [$-0.267$, $-0.162$]. Keeping the local residuals cost 0.675 pp on RoundaboutHD [$-0.841$, $-0.516$].

\note{Agreement provides an ordering within a candidate space. It cannot identify a physical nuisance or guarantee that retaining a distinctive direction protects the final match. Neither the agreement rule nor selection between PCA and IDS-S was part of the frozen external test.}

\panel{S14 \quad D \quad Direction priority}{Axis scores and shrinkage}
\begingroup\small\setlength{\parskip}{3pt}\renewcommand{\arraystretch}{1.1}
P1304--P1320. Order the six pairs of four IDS-S axes by verified overlap or single-axis removal gain. Reference ties are omitted, predicted ties receive half credit and chance is 50\%. A uses verified pools and B random images.
\sub{Table S26. Direction ordering against target references (\%)}
\begin{grid}{llrrr}
ID & Signal & A geometry & A retrieval & B retrieval\\\midrule
P1304 & B2 graph & 78.70 & \idsBest{80.37} & 66.85\\
P1305 & B3 graph & 82.78 & 80.00 & \idsBest{67.41}\\
P1306 & B4 graph & \idsBest{83.15} & 78.52 & 64.07\\
P1307 & 50\% subsample & 75.25 & 72.84 & 70.00\\
P1308 & 75\% subsample & 80.62 & 78.95 & 68.95\\
P1309 & 90\% subsample & \idsBest{82.22} & 80.43 & \idsBest{70.86}\\
P1310 & Top-1 retention & 32.25 & 32.93 & 36.42\\
P1311 & Top-5 retention & 21.70 & 26.20 & 30.90\\
P1312 & Top-10 retention & 24.44 & 28.15 & 31.64\\
Control & Eigenvalue & 80.19 & \idsBest{80.99} & 70.43\\
\end{grid}
B2--B4 denote heads 2--4. Support measures projection onto an auxiliary graph basis in head-one coordinates (joint models only). Bold separates these three rows from the other signals. Stability averages projection energy across five random subsamples. Retention measures neighborhood preservation after deleting one axis. The eigenvalue control needs no second fit.
\sub{Table S27. Fixed-basis interventions across nine source checkpoints}
Rank each signal within a pool. Average ranks, rerank and apply coefficients 0.25, 0.50, 0.75 and 1, averaging ties. The primary rule combines stability and retention plus support when available. Hard denotes IDS-S. Means weight targets equally.
\begin{grid}{lrrrrrrrr}
&\multicolumn{4}{c}{A. Paired sampling}&\multicolumn{4}{c}{B. Image sampling}\\
Method &mAP&R1&R5&mINP&mAP&R1&R5&mINP\\\midrule
Raw & 52.144 & 59.720 & 71.013 & 34.081 & 52.144 & 59.720 & 71.013 & 34.081\\
Hard & 54.062 & 61.249 & 72.801 & 35.544 & 53.711 & 61.003 & \idsBest{72.488} & 35.195\\
Uniform & 53.962 & 61.174 & \idsBest{72.894} & 35.525 & 53.638 & 60.929 & 72.331 & 35.178\\
Eigenvalue & \idsBest{54.201} & 61.409 & 72.874 & \idsBest{35.738} & \idsBest{53.782} & \idsBest{61.062} & 72.419 & \idsBest{35.282}\\
Stability & 54.183 & 61.391 & 72.855 & 35.699 & 53.773 & 61.042 & 72.393 & 35.279\\
Retention & 53.257 & 60.575 & 72.151 & 34.949 & 53.150 & 60.589 & 71.867 & 34.780\\
Two signals & 53.978 & \idsBest{61.440} & 72.470 & 35.534 & 53.639 & 60.977 & 72.254 & 35.183\\
Primary & 54.017 & 61.429 & 72.588 & 35.575 & 53.660 & 60.993 & 72.286 & 35.197\\
Reversed & 53.668 & 61.022 & 72.639 & 35.308 & 53.423 & 60.734 & 72.244 & 35.023\\
\end{grid}
\sub{Joint checkpoints only}
For the three J4-S checkpoints, the two-signal, auxiliary-only and three-signal rules scored 57.466, 57.656 and 57.582\% mAP under A. Under B they scored 57.431, 57.491 and 57.496\%. Hard suppression scored 57.533 and 57.405\%. The mixed primary rule in Table S27 missed the 55\% target under A and left a 2.292 pp gap to supervised NAP, exceeding the planned limit of 1.309 pp.
\sub{Why the energy target failed}
For any verified difference $d$ and orthonormal $v_i$, the removed energy $\sum_i\alpha_i^2(v_i^\top d)^2$ cannot exceed $\sum_i(v_i^\top d)^2$ when $0\leq\alpha_i\leq1$. Relative to verified NAP, the maximum averaged 66.04\%, below the 75\% target. The primary rule removed 33.15\%. This bound applies to energy alone.
\par\endgroup

\panel{S15 \quad E \quad Matched comparisons}{NAP and metric baselines}
The nine VeRi-776 checkpoints are fixed. Each dataset receives equal weight after averaging pools within checkpoint and checkpoints within dataset. We compare predictions on matched images using the first branch. The equal-edge control retains the reciprocal top-five graph and replaces all nonzero weights by one. IDS-S assigns $1/\sqrt{r_{ij}r_{ji}}$ to each reciprocal pair with directed ranks $r_{ij}$ and $r_{ji}$.
\sub{Table S28. Transfer from VeRi-776, IDS-S minus reference (mAP pp, 95\% interval)}
The first four rows use random image sampling (B). The final row uses paired sampling (A), supplying true pairs only to supervised nuisance attribute projection (NAP).
{\footnotesize
\begin{grid}{llll}
Reference & VRIC & CityFlow & HD\\\midrule
Raw & +1.517 [+1.350, +1.694] & +1.243 [+0.557, +1.988] & +1.940 [+1.318, +2.627]\\
PCA & +0.521 [+0.333, +0.707] & +4.359 [+3.049, +5.763] & +2.617 [+2.003, +3.273]\\
Equal edges & -0.025 [-0.065, +0.013] & +0.401 [+0.223, +0.577] & +0.347 [+0.250, +0.452]\\
ZCA & -1.550 [-1.906, -1.201] & +2.364 [+0.110, +4.750] & +0.850 [-0.346, +2.091]\\
NAP & -0.983 [-1.181, -0.793] & -4.500 [-5.607, -3.451] & -1.258 [-1.584, -0.949]\\
\end{grid}}
\sub{Separating graph construction from weighting}
Under protocol B, mean mAP was 52.144\% for raw features, 53.470\% for equal edges and 53.711\% for IDS-S. The gain decomposes into $1.326+0.241=1.567$ pp. IDS-S exceeded raw in 24 of 27 combinations and equal weights in 21 of 27. Only on VRIC did the weighted mean trail equal edges. The interval there includes zero.
\sub{Table S29. Target information used in fitting and inference}
\begin{grid}{lrrl}
Reference & mAP & Rank-1 & Additional information or computation\\\midrule
B, PCA whitening &53.018&60.093&Nonzero covariance spectrum\\
B, ZCA whitening &53.156&\idsBest{60.274}&Full descriptor space\\
B, reciprocal re-ranking &\idsBest{53.426}&58.326&Joint query and gallery graph\\
A, XQDA two groups &54.490&60.766&Verified pairs and group membership\\
A, XQDA cross-camera &54.204&60.753&Identities and camera codes\\
A, verified NAP &\idsBest{56.309}&\idsBest{62.685}&Known within-vehicle variation\\
\end{grid}
Zero-phase component analysis (ZCA) and PCA whitening used a covariance regularizer of 0.001. XQDA used within-class regularization of 0.001 and retained generalized eigenvalues above one. HD contributed 47--62 cross-camera positive pairs per draw compared with 200 in VRIC and CityFlow. The two XQDA variants are local adaptations.
\sub{Full IDS-Net versus reciprocal-pair and verified-pair projection}
IDS-Net versus Equal NAP reached 53.793 versus 53.470\% mAP under B and 54.282 versus 53.531\% under A. These contrasts also vary enhancement. Verified NAP led IDS-Net by 2.027 pp under A.
\sub{Batch re-ranking cost}
With parameters 20, 6 and 0.3, dense reciprocal re-ranking took median batch times of 5.631 s on VRIC, 7.308 s on CityFlow and 1.124 s on HD. Direct GPU scoring and metrics took 0.0057, 0.0010 and 0.0009 s, respectively. Both used cached features. The re-ranking path included CPU work and transfers.
\note{Batch timing excludes encoding and cannot be compared directly with the per-request measurements on S25.}

\panel{S16 \quad E \quad Matched comparisons}{Graph versus enhancement}
\sub{Table S30. Cross-dataset mAP, six calibration choices with one deployed head}
We restricted S19 to jointly trained DINOv3 models so that every method could use the same checkpoints. RoundaboutHD and VRU include both sources and three seeds each. VRIC, CityFlow-ReID and VRAI use three VeRi-776 models each. NiVe1303 is reported separately on S24. Each of the 21 combinations uses 20 draws of 400 images. The scores are mAP (\%). Base denotes raw features at 2048 and direct PCA otherwise. Equal is unlabeled equal-edge NAP. S, Net and GL are IDS-S, IDS-Net and IDS-GL. Vote uses the IDS-Net graph with enhancement switched off.
\begin{grid}{lrrrrrrr}
Target & $d$ & Base & Equal & S & Vote & Net & GL\\\midrule
RoundaboutHD&64&58.464&62.384&63.032&63.087&\idsBest{63.089}&62.203\\
&128&62.023&65.417&65.959&\idsBest{65.990}&65.979&65.509\\
&256&64.404&67.347&67.789&\idsBest{67.801}&67.721&67.527\\
&2048&62.867&66.115&66.639&66.689&66.632&\idsBest{66.759}\\
\midrule
VRIC&64&37.271&37.077&37.231&\idsBest{37.390}&37.069&36.814\\
&128&40.910&40.759&40.881&\idsBest{40.981}&40.680&40.598\\
&256&42.492&42.384&42.427&\idsBest{42.518}&42.294&42.249\\
&2048&\idsBest{42.645}&42.523&42.567&42.636&42.431&42.424\\
\midrule
CityFlow&64&48.726&49.530&49.898&50.147&\idsBest{50.655}&47.245\\
&128&51.169&51.664&51.957&52.167&\idsBest{52.540}&49.960\\
&256&52.156&52.571&52.858&53.021&\idsBest{53.313}&51.194\\
&2048&51.150&51.808&52.060&52.261&\idsBest{52.685}&50.282\\
\midrule
VRU&64&34.339&35.035&35.058&35.133&34.943&\idsBest{35.636}\\
&128&36.836&37.470&37.478&37.543&37.348&\idsBest{38.062}\\
&256&38.209&38.739&38.748&38.816&38.613&\idsBest{39.323}\\
&2048&37.611&38.116&38.156&38.220&38.008&\idsBest{38.970}\\
\midrule
VRAI&64&36.128&36.221&36.197&36.287&36.026&\idsBest{36.906}\\
&128&38.557&38.691&38.659&38.775&38.564&\idsBest{39.445}\\
&256&39.556&39.758&39.736&39.814&39.600&\idsBest{40.500}\\
&2048&39.259&39.388&39.377&39.451&39.259&\idsBest{40.432}\\
\end{grid}
\sub{How to reproduce the intervention}
First fit each map on one draw. At full length, normalize the output of the linear map. For compression, center the mapped calibration vectors, fit PCA, project using the corresponding mean, then normalize. Apply no intermediate length normalization. All arms share the same query and gallery images. We checked the four shared arms against the earlier runs and compared the combined compression matrix with a separate sequential calculation on draws 1 and 20 of each model and target. The largest sampled absolute difference in cosine similarity was below $10^{-7}$.
\note{The graph comparison changes both the similarity ranking and the vote weights. Vote versus S isolates their joint effect. Net versus Vote changes only enhancement. None of these comparisons changes training or the deployed branch.}

\panel{S17 \quad E \quad Matched comparisons}{Uncertainty and fitting cost}
\sub{Table S31. Cross-dataset mAP changes at 2048 dimensions (pp)}
Intervals resample paired query identities 2000 times. Wins count checkpoints with a positive change after averaging over 20 calibration draws. The 20 target by dimension means in S16 share data, weights and nested compression bases. They do not represent independent replications.
\begin{grid}{lrrr}
Target & Vote $-$ S [95\% CI] & Wins & Net $-$ Vote [95\% CI]\\\midrule
RoundaboutHD&$+0.050$ [$+0.008,+0.098$]&4/6&$-0.057$ [$-0.183,+0.061$]\\
VRIC&$+0.069$ [$+0.018,+0.115$]&2/3&$-0.205$ [$-0.266,-0.140$]\\
CityFlow&$+0.201$ [$+0.021,+0.391$]&3/3&$+0.425$ [$+0.127,+0.748$]\\
VRU&$+0.064$ [$+0.051,+0.076$]&6/6&$-0.212$ [$-0.240,-0.183$]\\
VRAI&$+0.074$ [$+0.028,+0.120$]&3/3&$-0.192$ [$-0.254,-0.129$]\\
\end{grid}
\sub{Table S32. Cross-dataset Rank-1 at 2048 dimensions (\%)}
\begin{grid}{lrrrrrr}
Target & Raw & Equal & S & Vote & Net & GL\\\midrule
RoundaboutHD&77.000&78.994&79.328&79.344&79.378&\idsBest{79.767}\\
VRIC&33.333&33.342&33.344&33.394&33.174&\idsBest{33.446}\\
CityFlow&68.182&69.116&69.293&69.217&69.444&\idsBest{69.520}\\
VRU&65.323&66.006&66.061&66.127&65.888&\idsBest{67.030}\\
VRAI&31.206&31.268&31.222&31.243&31.065&\idsBest{32.203}\\
\end{grid}
\sub{Table S33. VeRi-776 to VRU, CPU fitting and retrieval from cached descriptors}
We measured one VRU draw with the joint VeRi-776 model (seed 2027). Fit times are medians of ten repetitions after one warm-up. We used one CPU thread on a Threadripper 2990WX and randomized method order on each request. Each FAISS 1.15.0 FlatIP index held the same 7537 images at 2048 dimensions. After 32 warm-ups we timed 512 serial requests cycling through 256 other images. Retrieval includes calibration of one vector and top-ten search. It excludes decoding, extraction and index construction. This timing partition is separate from the accuracy evaluation.
\begin{grid}{lrrrrr}
Method & Fit (ms) & Basis (KiB) & Map ($\mu$s) & Retrieval p50 (ms) & p95 (ms)\\\midrule
IDS-S &\idsBest{155.0}&\idsBest{32}&81.5&\idsBest{5.550}&9.544\\
IDS-GL &160.9&\idsBest{32}&\idsBest{81.4}&5.604&\idsBest{9.536}\\
IDS-Net &1502.7&160&121.2&5.570&9.555\\
\end{grid}
\note{Map times are medians. IDS-Net fits both bases. Vote needs only the suppression basis online. These measurements were taken during other workloads and cannot resolve small latency differences. Section VIII reports separate end-to-end measurements for IDS-S.}

\panel{S18 \quad E \quad Matched comparisons}{Full-length PCA comparison}
\sub{What the comparison measures}
IDS-GL is the equal mixture called Mix on S12. Its two components are trace-normalized before addition. Removing the leading four directions of the resulting scatter keeps the vector length at 2048. PCA removes four global directions at the same length. The first head supplies the global scatter and the reciprocal top-five graph. The fit uses no target identities, labels or camera metadata. Both input and output are unit vectors. There is no branch vote, enhancement or target training.

\sub{Table S34. Cross-dataset mAP gains over PCA removal (pp)}
The first three rows are the fixed-camera application. VRU completes the original four targets. We ran VRAI later with the same estimator. Intervals resample query identities 2000 times with the gallery and models fixed. Wins count positive changes in the checkpoint mean over 20 overlapping calibration draws.
\begin{grid}{lrrrrr}
Target & Models & Gain & 95\% interval & Wins & Setting\\\midrule
RoundaboutHD &18&+0.970&[0.756, 1.176]&20&Fixed\\
VRIC &9&+0.366&[0.311, 0.423]&20&Fixed\\
CityFlow-ReID &9&+1.356&[0.991, 1.723]&20&Fixed\\
VRU &18&+0.052&[0.031, 0.073]&19&Aerial\\\midrule
VRAI &9&+0.113&[0.060, 0.165]&19&Aerial extension\\
\end{grid}
\sub{Sampling and scope}
Use the diagnostic partitions on S1 and sampling on S12. The VRAI extension uses the first 400 entries of each permutation of 1200 archived images, seeds 150600--150619. The archive was assembled from previously paired images. No identity guided selection within these permutations. VRAI uses nine VeRi-776 checkpoints, 2397 queries and 2397 gallery entries. We verified disjoint calibration and evaluation identity codes and image hashes. Rank-1 was 30.425\% for IDS-GL versus 30.375\% for PCA. This differs from the IDS-S comparison on S28.
\sub{Table S35. Unlabeled and identity-supervised fits on four targets}
Equal NAP uses unweighted reciprocal edges. Same-ID NAP uses every available same-vehicle pair from the identical 400 images and requires labels. Bold includes this supervised reference. Pairs is the mean count per draw. Scores are mAP (\%).
\begin{grid}{lrrrrr}
Target & IDS-GL & Local IDS-S & Equal NAP & Same-ID NAP & Pairs\\\midrule
RoundaboutHD&63.708&63.950&63.402&\idsBest{65.719}&308.45\\
VRIC&40.359&40.457&40.389&\idsBest{40.633}&38.90\\
CityFlow-ReID&44.439&47.521&47.222&\idsBest{48.784}&347.55\\
VRU&\idsBest{38.390}&37.713&37.714&38.311&30.20\\
\end{grid}
\note{On VRU, the jointly trained Wild models lost 0.053 pp against PCA [$-0.082$,$-0.025$]. The corresponding VeRi-776 models gained 0.169 [0.118,0.220]. The original four-target mean excludes VRAI.}

\panel{S19 \quad E \quad Matched comparisons}{Compression budgets}
\sub{Table S36. Cross-dataset retrieval at matched compression budgets}
All entries except the last column are percentages. For each of 63 model--target combinations, we reused the 20 draws of 400 images on S18. PCA-Compress retains the leading coordinates of centered unit features. Each other method first projects out four directions, then fits centered PCA to those projected features on the same draw. There is no intermediate normalization. The first 64, 128 and 256 coordinates of each basis are nested. We normalize the compressed vector before cosine retrieval. These results differ from removing four principal directions at full length.

\begin{grid}{lrrrrrrr}
Target & $d$ & PCA & Equal NAP & Local & IDS-GL & GL R1 & GL $-$ NAP [95\% CI]\\\midrule
RoundaboutHD&64&55.026&59.487&\idsBest{60.269}&59.432&73.278&-0.055 [-0.644,+0.563]\\
&128&58.959&62.839&\idsBest{63.449}&63.156&76.407&+0.316 [-0.204,+0.885]\\
&256&61.378&64.735&\idsBest{65.245}&65.125&78.117&+0.390 [-0.071,+0.902]\\
VRIC&64&33.038&34.580&\idsBest{34.760}&34.741&25.828&+0.161 [-0.049,+0.367]\\
&128&37.219&38.837&38.977&\idsBest{39.182}&30.021&+0.345 [+0.156,+0.543]\\
&256&39.119&40.732&40.835&\idsBest{41.175}&31.961&+0.443 [+0.257,+0.632]\\
CityFlow&64&44.351&45.702&\idsBest{46.134}&42.128&62.189&-3.575 [-5.042,-2.183]\\
&128&46.926&48.070&\idsBest{48.401}&45.185&65.513&-2.885 [-4.287,-1.683]\\
&256&48.079&49.089&\idsBest{49.385}&46.564&66.540&-2.526 [-3.862,-1.403]\\
VRU&64&33.908&34.514&34.505&\idsBest{35.215}&62.488&+0.701 [+0.588,+0.815]\\
&128&36.290&36.894&36.873&\idsBest{37.627}&65.528&+0.733 [+0.624,+0.839]\\
&256&37.608&38.171&38.150&\idsBest{38.928}&67.109&+0.757 [+0.656,+0.858]\\
VRAI&64&33.379&33.977&33.986&\idsBest{34.857}&27.096&+0.880 [+0.651,+1.120]\\
&128&36.030&36.629&36.662&\idsBest{37.645}&29.757&+1.015 [+0.796,+1.254]\\
&256&37.186&37.820&37.843&\idsBest{38.820}&30.772&+1.001 [+0.786,+1.231]\\
\end{grid}
\sub{Comparison with unlabeled nuisance attribute projection}
Equal NAP gives all reciprocal top-five edges weight one. Local denotes IDS-S. PCA denotes PCA-Compress. Both use the same head and neighbors as IDS-GL. The four method columns give mAP. The final column reports paired mAP differences in percentage points. At full length on VRAI, IDS-GL scored 37.880 versus 37.326 for Equal NAP, a difference of 0.555 points [0.344, 0.768]. S18 reports the other 2048-dimensional results.
\sub{What averaging changes}
At 256 dimensions, mean mAP over five targets was 46.122 for IDS-GL and 46.109 for Equal NAP. Mean Rank-1 was 54.900 versus 54.603. For the three fixed cameras, mAP was 50.955 versus 51.519. Paired differences were $+0.013$ [$-0.260,0.295$] over all five and $-0.564$ [$-1.020,-0.113$] over fixed cameras. Intervals resample query identities within targets 2000 times with fixed models, draws and galleries. Each target has equal weight.
\note{The two aerial datasets favor IDS-GL at every budget. The fixed-camera results vary by site. The intervals are descriptive and unadjusted for multiple comparisons.}

\panel{S20 \quad E \quad Matched comparisons}{Neighborhood sensitivity}
$k$ counts neighbors. D1 and D4 use one and four heads. GL adds equal global scatter. D4U reuses the original enhancement basis. D4E refits it with density weights. Both enhance 16 directions by 50\%.
\sub{Table S37. Macro mAP across six transfer targets by dimension (\%)}
\begin{grid}{lrrrr}
Method & 64 & 128 & 256 & 2048\\\midrule
IDS-S&39.261&41.780&43.031&42.396\\
Vote&39.374&41.875&43.106&42.480\\
IDS-GL&38.844&41.588&42.945&42.430\\
IDS-Net&39.319&41.802&43.017&42.426\\
D1, $k=3$&39.264&41.758&43.016&42.413\\
D1, $k=5$&39.373&41.864&43.104&42.516\\
D1, $k=10$&39.430&41.925&43.159&42.569\\
D1, $k=20$&39.395&41.912&43.149&42.553\\
D4, $k=3$&39.290&41.784&43.034&42.429\\
D4, $k=5$&39.426&41.903&43.139&42.541\\
D4, $k=10$&39.506&41.982&43.198&42.609\\
D4, $k=20$&\idsBest{39.510}&\idsBest{41.998}&\idsBest{43.223}&\idsBest{42.628}\\
D1GL&38.940&41.668&43.006&42.510\\
D4GL&39.013&41.725&43.049&42.561\\
D4U&39.365&41.830&43.040&42.490\\
D4E&39.346&41.801&43.015&42.474\\
\end{grid}
We used the same six targets as S10, with equal dataset weights. We fitted centered PCA after calibration for the three smaller sizes. Varying $k$ changes edge membership and the reference similarity, so the comparison with the original graph isolates weighting only at $k=5$.
\sub{Table S38. Target mAP change from five-neighbor D4 at 2048 dimensions (pp)}
\begin{grid}{lrrr}
Target & D4GL & D4U & D4E\\\midrule
HD&\idsBest{0.104}&-0.038&-0.043\\
VRIC&\idsBest{-0.158}&-0.199&-0.250\\
CityFlow&-1.738&0.407&\idsBest{0.455}\\
NiVe1303&\idsBest{0.123}&-0.086&-0.110\\
VRU&\idsBest{0.807}&-0.205&-0.242\\
VRAI&\idsBest{0.986}&-0.181&-0.211\\
\end{grid}
\note{D4 at twenty neighbors had the highest macro mAP at each size in this sweep. Selecting it after seeing these scores would require a fresh test.}

\panel{S21 \quad F \quad Transfer tests}{Original external evaluation}
We used the first 400 anonymous training images of each target. The feature transformation and the primary contrast were locked before either target was scored. We fitted each checkpoint separately. D2 denotes DINOv2 and D3 denotes DINOv3. Each row uses the same source weights for both targets. The Net columns report IDS-Net mAP and $\Delta$ is IDS-Net minus raw.
\sub{Table S39. External cross-dataset mAP by training source and checkpoint}
\begin{grid}{lllrrrrrr}
& & & \multicolumn{3}{c}{RoundaboutHD}&\multicolumn{3}{c}{VRU}\\
Source & Model & Seed & Raw & Net &$\Delta$ & Raw & Net &$\Delta$\\\midrule
VeRi-776 & D2 S1 & 2027 & 34.299 & \idsBest{36.038} & +1.739 & \idsBest{28.578} & 28.488 & -0.089\\
VeRi-776 & D2 S1 & 3407 & 35.059 & \idsBest{36.482} & +1.423 & \idsBest{28.617} & 28.573 & -0.044\\
VeRi-776 & D2 S1 & 7777 & 35.129 & \idsBest{36.742} & +1.613 & \idsBest{28.478} & 28.453 & -0.024\\
VeRi-776 & D3 S1 & 2027 & 49.183 & \idsBest{50.432} & +1.249 & \idsBest{29.924} & 29.871 & -0.054\\
VeRi-776 & D3 S1 & 3407 & 49.264 & \idsBest{50.542} & +1.278 & \idsBest{29.460} & 29.416 & -0.045\\
VeRi-776 & D3 S1 & 7777 & 48.522 & \idsBest{49.729} & +1.207 & \idsBest{29.777} & 29.654 & -0.123\\
VeRi-776 & D3 J4-S & 2027 & 50.299 & \idsBest{51.401} & +1.102 & \idsBest{30.261} & 30.034 & -0.227\\
VeRi-776 & D3 J4-S & 3407 & 50.110 & \idsBest{51.101} & +0.991 & \idsBest{29.958} & 29.834 & -0.124\\
VeRi-776 & D3 J4-S & 7777 & 49.311 & \idsBest{50.238} & +0.927 & \idsBest{30.224} & 30.169 & -0.055\\
Wild & D2 S1 & 2027 & 28.605 & \idsBest{32.692} & +4.087 & 26.967 & \idsBest{27.247} & +0.279\\
Wild & D2 S1 & 3407 & 29.224 & \idsBest{33.684} & +4.459 & 27.023 & \idsBest{27.380} & +0.357\\
Wild & D2 S1 & 7777 & 28.556 & \idsBest{32.645} & +4.089 & 26.958 & \idsBest{27.348} & +0.390\\
Wild & D3 S1 & 2027 & 15.553 & \idsBest{17.272} & +1.719 & 17.674 & \idsBest{18.227} & +0.553\\
Wild & D3 S1 & 3407 & 18.067 & \idsBest{19.251} & +1.183 & 18.398 & \idsBest{18.528} & +0.130\\
Wild & D3 S1 & 7777 & 18.187 & \idsBest{19.893} & +1.706 & 18.969 & \idsBest{19.437} & +0.468\\
Wild & D3 J4-S & 2027 & 23.123 & \idsBest{25.830} & +2.707 & 19.869 & \idsBest{20.179} & +0.309\\
Wild & D3 J4-S & 3407 & 24.263 & \idsBest{26.821} & +2.558 & 20.732 & \idsBest{20.900} & +0.169\\
Wild & D3 J4-S & 7777 & 23.382 & \idsBest{26.621} & +3.239 & 20.965 & \idsBest{21.480} & +0.514\\ 
\midrule
\multicolumn{3}{l}{Mean, equal weights}&33.896&\idsBest{35.967}&+2.071&25.713&\idsBest{25.845}&+0.132\\
\end{grid}
\sub{Primary criterion}
We resampled query identities with replacement 2000 times using seed 841. Within a dataset the same draws applied to all methods and checkpoints. Both mean gains and the lower endpoints of both paired 95\% intervals had to exceed zero. The intervals were $[1.884,2.264]$ pp for HD and $[0.113,0.153]$ pp for VRU. Full IDS-Net improved 27 of 36 comparisons. None lost more than 0.5 pp.
\sub{Source dependence}
On VRU, the nine VeRi-776 checkpoints averaged $-0.087$ pp and the nine Wild checkpoints averaged $+0.352$ pp. The corresponding HD averages were $+1.281$ and $+2.861$ pp. The narrow interval for a mean over a fixed set of checkpoints cannot guarantee a gain for an individual checkpoint.
\note{The original decision compared IDS-Net with raw. S2 audits duplicate images and the 184 shared HD identity codes.}

\panel{S22 \quad F \quad Transfer tests}{First video test}
\sub{Decision recorded before scoring}
We used the training videos of AI City Challenge 2022 Track 1, scenes S01 and S04, for a new retrieval task. The internal lock fixed the estimator, six DINOv3 J4 checkpoints (two sources, three seeds), first head, splits, comparison and criterion. At 2048 dimensions, IDS-GL had to beat unlabeled Equal NAP in mean AP in each scene and the lower 95\% endpoint of the equally weighted difference had to exceed zero. We hashed the fitted projections before computing retrieval scores. This was a local record, without third-party registration.

\sub{Who sees which labels?}
The split builder used annotated boxes and selected 25 vehicle identities per scene by permuting sorted identities with seed 20261231. It sampled 400 boxes without replacement from these identities. The fitting function received only anonymous unit vectors. The scorer used the remaining vehicles, one median observation per vehicle and camera. The lowest camera number supplied the query and all other views entered the gallery. Every query had a cross-camera positive. S01 had 70 queries and 241 gallery images. S04 had 46 and 153. Calibration and scoring shared neither identity codes within a scene nor identical resized crops.

\sub{Table S40. Transfer to AI City scenes S01 and S04, six-checkpoint means}
The first four performance columns give mAP (\%). Base denotes direct PCA at reduced dimensions and raw features at full length. The last two columns give Rank-1 (\%). All compressed comparisons are secondary and follow S19.
\begin{grid}{lrrrrrrr}
Scene & $d$ & Base & Equal NAP & Local & IDS-GL & NAP R1 & GL R1\\\midrule
S01 &64&40.055&46.006&\idsBest{46.593}&41.913&\idsBest{64.048}&63.095\\
&128&42.916&48.551&\idsBest{49.162}&44.814&\idsBest{66.667}&64.048\\
&256&45.257&51.067&\idsBest{51.792}&47.770&\idsBest{68.810}&67.619\\
&2048&49.582&53.315&\idsBest{53.664}&50.689&\idsBest{69.762}&66.429\\\midrule
S04 &64&47.036&\idsBest{51.375}&51.165&49.134&\idsBest{57.609}&55.072\\
&128&52.989&\idsBest{57.080}&56.474&55.567&\idsBest{64.130}&62.319\\
&256&56.599&59.019&\idsBest{59.550}&58.202&\idsBest{65.942}&64.493\\
&2048&53.256&\idsBest{56.815}&56.564&55.399&\idsBest{64.130}&63.406\\
\end{grid}
\sub{Primary outcome}
IDS-GL trailed Equal NAP by 2.626 and 1.416 points. The mean change was $-2.021$ [$-3.165,-0.959$]. We resampled paired query identities within each scene 2000 times, holding both galleries, calibration draws and all models fixed. The criterion failed. IDS-GL improved on direct PCA at each smaller size and on raw mAP at full length.
\note{This task uses curated boxes and one calibration draw per scene. The footage may share sources with earlier CityFlow analyses.}

\panel{S23 \quad F \quad Transfer tests}{Second video test}
\sub{A second internal lock}
Following the S01 and S04 study on S22, we fixed IDS-S as the candidate for a new retrieval split of S03 (AI City 2022 Track 1). The primary comparison at 2048 dimensions required a positive lower limit for the paired 95\% interval against Equal NAP. We used the same six frozen models and camera ordering as S22. S03 has only 18 labeled identities. We reserved four for the 400 calibration crops, leaving 14 queries and 46 gallery images. The estimate was $+0.058$ pp [$-0.313,0.440$]. The criterion failed.
\sub{Table S41. AI City transfer, primary scene S03 and checks on S02 and S05, mAP (\%)}
S02 and S05 contributed earlier tracking analyses and are secondary checks. Reserving 25 calibration identities each left 120 queries and 257 gallery images on S02 and 312 queries and 1339 gallery images on S05. All queries had a positive in another camera. Each scene used one draw. Column definitions follow S16.
\begin{grid}{lrrrrrrr}
Scene & $d$ & Base & Equal & S & Vote & Net & GL\\\midrule
S03&64&71.163&73.834&73.662&\idsBest{73.955}&72.550&71.941\\
&128&75.327&\idsBest{80.733}&80.456&80.223&79.033&79.703\\
&256&80.312&\idsBest{84.660}&84.460&84.336&84.056&83.507\\
&2048&76.887&81.419&\idsBest{81.477}&81.369&80.105&80.774\\
\midrule
S02&64&41.090&47.871&47.397&47.040&\idsBest{48.075}&44.333\\
&128&47.033&53.216&53.052&53.109&\idsBest{53.475}&51.017\\
&256&50.785&56.575&56.217&56.213&\idsBest{56.925}&54.179\\
&2048&48.798&54.927&54.888&55.062&\idsBest{55.322}&53.086\\
\midrule
S05&64&20.838&23.970&23.790&23.816&\idsBest{24.004}&23.081\\
&128&24.430&\idsBest{27.242}&27.219&27.205&27.080&26.627\\
&256&27.063&\idsBest{29.549}&29.395&29.425&29.489&28.993\\
&2048&26.823&28.810&28.844&28.825&\idsBest{28.883}&28.437\\
\end{grid}
\sub{Interpretation across related scenes}
On S02 and S05, IDS-S changed full-length mAP by $-0.039$ [$-0.539,0.435$] and $+0.034$ [$-0.150,0.208$] pp relative to Equal NAP. Vote trailed S on S03 and S05. These are counterexamples to a universal gain from auxiliary branches. We did not use the secondary outcomes to change the primary rule.
\note{All three scenes come from a familiar video collection. We used identities to separate calibration and scoring, and ground-truth boxes to define the retrieval task. The calibration routine saw anonymous features. These results measure retrieval given crops and cannot establish tracking accuracy or independent-site generalization.}

\panel{S24 \quad F \quad Transfer tests}{Nighttime decision}
\sub{Decision and chronology}
The five development datasets motivated one choice. Use four branches to build the reciprocal graph, then suppress four directions using the first branch alone. Compare this rule (Vote) to IDS-S using only the first branch for both operations. We required the lower endpoint of a paired 95\% interval for Vote minus S to exceed zero at 2048 dimensions. We recorded this protocol at 08:19:29 UTC on 2026-12-31 and hashed all fits at 08:27:34 UTC before scoring. These are internal records without external registration.

\sub{Data and filter}
R. Li, NiVe1303, Mendeley Data, v1 (2026), \href{https://doi.org/10.17632/42wv2svztx.1}{doi:10.17632/42wv2svztx.1}, CC BY 4.0. The archive matched the provider checksum. The 17\,070 training images represent 703 identities disjoint from 600 test identities. We used 2887 queries and 11\,778 gallery images. All queries had positives. No byte-identical image crossed splits. We excluded same-vehicle matches sharing the filename prefix N, S, EN or ES. This custom view filter can exclude valid pairs across different cameras. The release describes eight cameras. We used neither masks nor identity or view metadata in the estimator.

\sub{Table S42. Night transfer to NiVe1303, six joint models and 20 draws}
Draw the first 400 rows of each permutation of sorted training filenames, seeds 3300--3319. The same draws apply to both training sources and all three seeds. S16 defines the columns. Entries give mAP (\%) followed by 2048-D Rank-1 and Rank-5 (\%). Compressed results are secondary.
\begin{grid}{lrrrrrr}
Measure & Base & Equal & S & Vote & Net & GL\\\midrule
64&13.457&14.102&14.151&14.201&14.130&\idsBest{14.259}\\
128&15.074&15.713&15.747&15.791&15.700&\idsBest{15.953}\\
256&16.002&16.601&16.627&16.668&16.559&\idsBest{16.875}\\
2048&15.009&15.505&15.576&15.623&15.544&\idsBest{15.715}\\
Rank-1&39.764&40.860&41.000&41.048&40.863&\idsBest{41.757}\\
Rank-5&58.683&60.125&60.341&60.379&60.154&\idsBest{61.212}\\
mINP&1.904&1.950&1.965&1.981&\idsBest{2.024}&1.735\\
\end{grid}
\sub{Primary endpoint}
The mean change was $+0.047$ [$+0.039,+0.054$] pp. The comparison met the prespecified criterion. Vote improved on IDS-S for all six model means and 18 of 20 draw means. We averaged paired query differences across draws and models, resampled identities as clusters 2000 times (seed 331) and divided the sum by the resampled query count each time. The interval conditions on these models, calibration draws and gallery.
\note{Secondary differences relative to Equal NAP were $+0.072$ [$+0.060,+0.084$] for S, $+0.118$ [$+0.104,+0.133$] for Vote, $+0.039$ [$+0.015,+0.063$] for Net and $+0.211$ [$+0.115,+0.310$] for GL, in pp. These exploratory comparisons cannot replace the locked endpoint.}

\panel{S25 \quad G \quad Deployment}{Single-head latency}
A DINOv3 joint checkpoint trained on VeRi-776 with seed 3407 was pruned to the first convolutional branch. The other three heads, classifiers and final normalization layer were removed. The calibration pool contained 200 verified VRIC identities with two images each. The fitted function received features only. Re-encoding all 6022 crops agreed with archived vectors within $1.6\times10^{-7}$ maximum absolute error.
\sub{Table S43. VeRi-776 to VRIC, 2811 queries and 2811 gallery images}
Each query has one valid cross-camera positive. The first three columns use full rankings. Latencies measure top-ten requests from decoded input processing through search, including warm-cache file reading and decoding. Detection, networking and queuing are outside the measurement.
\begin{grid}{lrrrrrr}
Method & mAP & R1 & R5 & P50 (ms) & P95 (ms)&Projection P50 (ms)\\\midrule
Raw &42.380&33.227&52.188&\idsBest{13.86}&14.84&--\\
PCA-Remove &41.443&32.729&51.121&13.96&14.95&0.081\\
IDS-S &\idsBest{42.670}&\idsBest{33.333}&\idsBest{52.401}&\idsBest{13.86}&\idsBest{14.61}&\idsBest{0.077}\\
\end{grid}
IDS-S gained 0.290 pp over raw [$-0.137$, 0.721] and 1.227 pp over PCA [0.721, 1.786]. An RTX 3090 performed 32-bit floating-point (FP32) inference. A single CPU thread on a Threadripper 2990WX ran FAISS 1.11.0 IndexFlatIP. Eight warm-ups per method preceded 64 interleaved timed requests per method.
\sub{Table S44. Repeated VRIC vectors, search load and latency (ms)}
\begin{grid}{llrrrr}
Run & Method &100k P50 &1M P50&1M P95&1M search P50\\\midrule
Separate indexes &Raw&\idsBest{56.25}&960.79&\idsBest{1515.43}&948.06\\
&PCA-Remove&88.63&\idsBest{802.25}&1804.66&\idsBest{788.14}\\
&IDS-S&94.91&897.10&1846.48&883.34\\\midrule
Reused memory &Raw&69.90&504.12&566.18&482.37\\
&PCA-Remove&\idsBest{67.93}&\idsBest{498.29}&569.19&\idsBest{476.58}\\
&IDS-S&68.57&501.50&\idsBest{523.10}&480.00\\
\end{grid}
The second run pinned the process to logical CPU 4 and reused the same vector storage. Each method had four warm-ups followed by 64 timed requests at 100k and 32 at 1M. Several conditions changed together. The lower latency cannot be attributed to affinity alone.
\sub{Offline work and storage}
Calibration encoding took 2.29 s and gallery encoding took 18.57 s. PCA fitting took 0.043 s and IDS-S fitting took 1.191 s including unused enhancement bases. From cached vectors, building one million rows took 14.46, 21.21 and 21.52 s for raw, PCA and IDS-S respectively. Each FP32 index stores $10^6\times2048\times4$ bytes of vectors, or 7.63 GiB.
\note{The load test repeats real vectors. Its timing describes a scan over one million rows. Accuracy is reported only for the original gallery.}

\panel{S26 \quad G \quad Deployment}{Traffic replay}
We replayed AI City 2022 Track 1 validation scenes S02 and S05 [33]. The archived subset contains 2822 crops from 200 evaluation vehicles and 853 annotated single-camera tracks across 23 cameras. We averaged unit descriptors by scene, camera and vehicle, normalized the mean and applied the transformation. Nine VeRi-776 checkpoints received equal weight. Calibration used a separate 200 vehicles with two crops each. Smaller pools were nested prefixes of a single shuffle (seed 1501).
\sub{Two different matching tasks}
For each unordered pair of cameras in one scene, we maximized total cosine similarity by assigning every track in the smaller set to a distinct track in the larger set. Link F1 is the harmonic mean of precision and recall after pooling links across camera pairs for each checkpoint. Forced assignment can create false links for vehicles absent from one camera.

For timing, we used the camera start offset plus the first annotated frame number minus one, divided by ten frames per second for the frame term. For every same-vehicle pair observed at distinct times, we took the earlier track as query and specified the later camera. We chose its highest-scoring track among all later arrivals. The error is the absolute difference between predicted and reference arrival times. There were 1955 events from 199 vehicles, including 13 events with only one candidate.
\sub{Table S45. VeRi-776 to AI City, link F1, accuracy and mean absolute error (MAE)}
\begin{grid}{lrrrr}
Rule & Calibration images & Link F1 (\%) & Accuracy (\%) & MAE (s)\\\midrule
Raw &0&40.081&69.190&24.902\\
IDS-S &50&40.098&69.059&25.289\\
IDS-S &100&39.858&68.843&25.403\\
IDS-S &200&39.960&68.951&25.310\\
IDS-S &400&39.967&68.974&24.657\\
Margin then Cap &400&39.851&68.900&24.718\\
Margin &400&\idsBest{40.102}&\idsBest{69.247}&\idsBest{24.491}\\
\end{grid}
\sub{Table S46. AI City scene changes with 400 calibration images}
\begin{grid}{lrrrrr}
Scene & Events & Raw F1 & IDS-S F1 & Raw MAE (s) & IDS-S MAE (s)\\\midrule
S02 &204&65.507&\idsBest{66.135}&\idsBest{11.880}&12.963\\
S05 &1751&\idsBest{38.074}&37.902&26.419&\idsBest{26.019}\\
\end{grid}
Relative to raw, the change in timing error for IDS-S was $-0.246$ s with a 95\% interval of $[-0.759,0.289]$ s. We resampled vehicles 2000 times, keeping their events and checkpoints together. The two scenes changed in opposite directions.
\note{The replay uses known local tracks, incomplete crop coverage and imperfect camera synchronization. Link F1 differs from the tracking metric identity F1 (IDF1). First-observation times are proxies for passage times.}

\panel{S27 \quad H \quad Robustness and history}{Sampling and source effects}
\begingroup\small\setlength{\parskip}{3pt}\renewcommand{\arraystretch}{1.00}
P901--P1127. At 400 images, labeled pool construction varied the number of identities and views jointly. Fitting used anonymous crops. The first experiment averages seeds 941 and 942. Edge share measures same-code weight. Intervals are paired 95\% limits.
\sub{Table S47. Target suppression gains over raw at a fixed image count}
\begin{grid}{lrrrr}
&\multicolumn{2}{c}{RoundaboutHD}&\multicolumn{2}{c}{VRU}\\
IDs $\times$ images & Gain & Edge share & Gain & Edge share\\\midrule
$400\times1$&0.626 [0.502, 0.748]&0.00&0.368 [0.349, 0.388]&0.00\\
$200\times2$&2.695 [2.516, 2.879]&44.24&0.608 [0.585, 0.632]&27.53\\
$100\times4$&\idsBest{3.664} [3.439, 3.893]&76.92&0.815 [0.786, 0.843]&55.85\\
$50\times8$&3.571 [3.349, 3.793]&95.98&\idsBest{0.898} [0.869, 0.927]&80.09\\
$25\times16$&2.594 [2.418, 2.783]&98.91&0.820 [0.792, 0.848]&94.61\\
\end{grid}
More observations increased purity but reduced gains from eight to sixteen views. P1018 encodes 2400 candidates. Starting at a random anchor, take its three nearest unused neighbors. Repeat with the least similar remaining candidate by maximum cosine to the selected set until 100 groups are filled.
\sub{Table S48. Transfer to previously examined targets (P1018)}
\begin{grid}{lrrrrr}
Target & Mean codes & mAP & Rank-1 & Rank-5 & Gain over raw (pp)\\\midrule
HD &172.9&37.124&60.694&72.284&3.228\\
VRU &371.7&26.341&78.311&88.925&0.628\\
\end{grid}
Adding a second selection head changed mAP by $+0.028$ pp on HD and $-0.074$ on VRU. Internal tests below use training-side crops, disjoint calibration and scoring IDs, 18 checkpoints and seeds 1001--1003. All 150 HD evaluation codes had appeared previously. VRU excluded historical identities.
\sub{Table S49. Cross-dataset retrieval on internal target splits (\%)}
\begin{grid}{llrrrrrr}
&&\multicolumn{3}{c}{HD, 150 valid queries}&\multicolumn{3}{c}{VRU, 1600 valid queries}\\
ID&Method&mAP&R1&R5&mAP&R1&R5\\\midrule
1051&Raw&60.025&74.889&84.963&37.224&65.503&76.469\\
1052&Random, PCA-Remove&62.686&76.815&85.975&\idsBest{38.376}&\idsBest{66.927}&\idsBest{78.137}\\
1053&Random, suppress&64.192&77.160&86.235&37.792&66.172&77.005\\
1054&P1018, PCA-Remove&62.289&76.506&85.667&37.940&66.345&77.522\\
1055&P1018, suppress&64.319&\idsBest{77.370}&86.346&38.192&66.582&77.470\\
1056&P1018, full&\idsBest{64.544}&77.333&\idsBest{86.469}&38.098&66.479&77.377\\
1057&Random, full&64.215&76.926&86.395&37.593&66.034&76.809\\
\end{grid}
On VRU, P1055 beat P1054 by 0.252 pp [0.179, 0.324] but trailed P1052 by 0.184 pp [$-0.281,-0.087$]. Changing the acquisition rule changes the comparison.
\sub{Table S50. DINOv3 S1 transfer gains over raw (pp), P1058--P1127}
\begin{grid}{llrrr}
Target & Source & Local suppression & PCA-Remove & Random axes\\\midrule
HD & VeRi-776 &\idsBest{1.275}&$-0.444$&$-0.012$\\
HD & Wild &\idsBest{6.007}&5.175&0.009\\
VRU & VeRi-776 &0.232&\idsBest{0.345}&$-0.006$\\
VRU & Wild &\idsBest{1.896}&1.469&0.000\\
CityFlow & VeRi-776 &\idsBest{0.774}&$-2.323$&$-0.012$\\
VRIC & VeRi-776 &\idsBest{1.189}&$-0.606$&$-0.022$\\
\end{grid}
\note{For VeRi-776 to VRU the three seeds all favored PCA. The paired interval for local suppression minus PCA was $[-0.252,0.017]$ pp. Training factors vary together.}
\par\endgroup

\panel{S28 \quad H \quad Robustness and history}{Gallery composition}
We used nine VeRi-776 checkpoints per target. Protocol A assembled 200 labeled identities with two images each. Protocol B sampled 400 images without replacement from 1200 candidates. A used ten pools for HD and VRU and one for each other domain. B used ten pools per domain. The resulting 657 fits share images and source weights. VRAI candidates came from an existing paired archive.
\sub{Table S51. VeRi-776 transfer, IDS-S minus PCA at matched sampling (pp)}
The original column uses the diagnostic gallery. Controlled columns use one image per gallery identity and 60 query identities, averaged over 30 draws. CityFlow has insufficient identities for the 100-identity condition. A dash denotes an unavailable cell.
\begin{grid}{lrrrrrr}
&\multicolumn{3}{c}{A. Paired sampling}&\multicolumn{3}{c}{B. Image sampling}\\
Target&Original&60 IDs&100 IDs&Original&60 IDs&100 IDs\\\midrule
VRIC & +2.175 & +3.632 & +3.727 & +0.521 & +3.087 & +2.692\\
CityFlow & +4.318 & +5.321 & -- & +4.359 & +5.407 & --\\
HD & +2.330 & +2.543 & +2.386 & +2.617 & +2.669 & +2.580\\
VRU & +0.222 & +1.899 & +1.374 & -0.201 & +1.319 & +0.743\\
VRAI & -0.426 & +1.418 & +0.911 & -0.471 & +1.808 & +1.298\\
\end{grid}
The most striking change is on VRAI. Both original-gallery comparisons favor PCA. Both controlled 60-identity comparisons favor IDS-S. On VRU, even the original-gallery sign changes with calibration sampling. The acquisition platform alone is therefore insufficient to specify the better transformation.
\sub{Regret under a camera-based rule}
For each evaluation unit $i$ let $M_i(a)$ be the mAP of method $a$ and let $\pi_i$ select one of the two methods. The retrospective opportunity cost is
\[
R_i(\pi)=\max\{M_i(\mathrm{PCA}),M_i(\mathrm{IDS\!-\!S})\}-M_i(\pi_i).
\]
The maximum is an oracle used for evaluation only. The scene rule assigns PCA to the aerial sets and IDS-S elsewhere. With five equally weighted targets, its advantage over always using IDS-S equals the negative sum of the two aerial entries in each column divided by five.
\begin{grid}{lrr}
Gallery & A. Scene minus fixed IDS-S & B. Scene minus fixed IDS-S\\\midrule
Original & +0.041 pp & +0.134 pp\\
60 identities & $-0.663$ pp & $-0.625$ pp\\
\end{grid}
\sub{What changes with the gallery?}
The controlled draws alter the number and identity of distractors as well as the positive-count distribution. A strong positive score may remain unchanged while the maximum negative score changes. The comparison probes sensitivity to the evaluation population, without isolating gallery size as the sole cause.

\panel{S29 \quad H \quad Robustness and history}{Historical benchmarks}
\begingroup\small\setlength{\parskip}{3pt}\renewcommand{\arraystretch}{1.1}
Across nine equally weighted cross-dataset splits, IDS-Net reached \textbf{57.094\% mAP} with a 2048-dimensional DINOv3 descriptor. The corresponding raw concatenation scored 56.281\% with 8192 dimensions. The margin was positive on seven splits. Original Wild and VRAI favored concatenation.
\sub{Table S52. Historical cross-dataset mAP by seed and target (\%)}
The four middle columns average training seeds 2027, 3407 and 7777. The last three give the individual IDS-Net mAP values. Cal, Q and G count calibration images, valid queries and gallery images per seed. The joint model provides J4-S, uncalibrated J4-C and the calibrated first head.
{\renewcommand{\small}{\footnotesize}\begin{grid}{lrrrrrrrrrr}
Target & Cal & Q & G & S1 & J4-S & J4-C & IDS-Net & 2027 & 3407 & 7777\\\midrule
VeRi-776 & 200 & 100 & 1540 & 63.021 & 69.604 & 70.089 & \idsBest{73.492} & 72.357 & 74.259 & 73.860\\
VeRi-Wild & 400 & 200 & 2037 & 78.110 & 78.353 & \idsBest{79.405} & 78.760 & 78.245 & 79.343 & 78.693\\
VeRi-Wild 2.0 & 400 & 199 & 2418 & 64.419 & 64.374 & 64.975 & \idsBest{66.157} & 66.008 & 66.590 & 65.873\\
VehicleX & 400 & 200 & 3200 & 70.490 & 70.897 & 71.446 & \idsBest{72.531} & 72.173 & 72.963 & 72.458\\
UA-DETRAC & 400 & 200 & 1908 & 45.400 & 46.693 & 46.756 & \idsBest{47.301} & 47.928 & 46.846 & 47.128\\
AI City 2022 T1 & 400 & 200 & 2622 & 36.622 & 38.959 & 40.107 & \idsBest{40.475} & 40.238 & 40.662 & 40.526\\
VRIC & 400 & 2811 & 2811 & 41.412 & 42.645 & 42.444 & \idsBest{42.950} & 44.146 & 42.964 & 41.738\\
CityFlow-ReID & 400 & 66 & 7536 & 47.727 & 51.150 & 52.150 & \idsBest{53.037} & 52.817 & 52.491 & 53.803\\
VRAI & 400 & 2397 & 2397 & 37.638 & \idsBest{39.259} & 39.155 & 39.140 & 39.657 & 38.907 & 38.857\\
\midrule
Macro mean & & & &53.871&55.770&56.281&\idsBest{57.094}&57.063&57.225&56.993\\
\end{grid}}
\sub{Sampling, filtering and aggregation}
VeRi-776 used a Wild-trained model and 100 calibration identities. All other targets used VeRi-776 training and 200 calibration identities. Each identity supplied two images. Identities organized the calibration pools, while the graph fit used shuffled features only. Raw references did not use those samples. Each seed covered 6373 valid queries. Splits received equal weight independent of their query counts.

Where available, same-identity matches from the query camera were excluded. Wild 2.0 lacked camera information and one duplicate query was removed. UA-DETRAC used tracks. AI City 2022 T1 uses Track 1 validation crops. CityFlow-ReID uses a separate AI City 2021 Track 2 training split. These are diagnostic subsets, including synthetic VehicleX. Cross-source footage independence is unverified.
\sub{Additional controls and the original primary comparison}
Keeping the calibrated concatenation yielded 57.366\% mAP. Fitting the supervised first-head reference with true pairs yielded 58.713\%. The table concerns the secondary uncompressed comparison. At the prespecified 64 dimensions IDS-Net reached 53.230\% versus 51.161\% for first-head PCA. The storage comparison is 8192 versus 32768 bytes per FP32 vector and excludes fitting, encoder and index overhead.
\sub{Cross-dataset retrieval at 64 dimensions with and without IDS-Net before PCA}
\begin{grid}{lrrrrr}
Metric & PCA-Compress & IDS-Net + PCA & Gain (pp) & Paired 95\% interval & Wins\\\midrule
mAP &51.161&\idsBest{53.230}&+2.068&[1.690, 2.443]&25/27\\
Rank-1 &64.320&\idsBest{65.437}&+1.117&[0.379, 1.875]&19/27\\
Rank-5 &74.992&\idsBest{75.882}&+0.890&[0.221, 1.554]&19/27\\
\end{grid}
\sub{Additional dataset sources}
{\small Wild 2.0, Bai et al., IEEE TPAMI (2022), \href{https://doi.org/10.1109/TPAMI.2021.3099253}{doi:10.1109/TPAMI.2021.3099253}. VehicleX, Yao et al., ECCV (2020), \href{https://doi.org/10.1007/978-3-030-58539-6_46}{doi:10.1007/978-3-030-58539-6\_46}. UA-DETRAC, Wen et al., CVIU (2020), \href{https://doi.org/10.1016/j.cviu.2020.102907}{doi:10.1016/j.cviu.2020.102907}. \href{https://www.aicitychallenge.org/2022-track1-download/}{AI City Challenge 2022, Track 1}. See S1 for the remaining dataset references.}
\par\endgroup

\panel{S30 \quad H \quad Robustness and history}{Historical compression}
\begingroup\small\setlength{\parskip}{3pt}\renewcommand{\arraystretch}{1.1}
The historical test compared direct PCA and IDS-Net followed by PCA on the same first-head checkpoint, pool and split. PCA means direct compression and Net means IDS-Net followed by PCA. Center before compression and normalize afterward. The primary budget was 64 dimensions. Each target receives equal weight.
\sub{Table S53. Historical cross-dataset mAP by compression budget}
{\renewcommand{\small}{\footnotesize}
\begin{grid}{lrrrrrrrrr}
&\multicolumn{3}{c}{64 dimensions}&\multicolumn{3}{c}{128 dimensions}&\multicolumn{3}{c}{256 dimensions}\\
Target & PCA & Net & $\Delta$ & PCA & Net & $\Delta$ & PCA & Net & $\Delta$\\\midrule
VeRi-776 & 59.798 & \idsBest{65.917} & +6.118 & 66.184 & \idsBest{70.494} & +4.310 & -- & -- & --\\
VeRi-Wild & 74.202 & \idsBest{75.329} & +1.127 & 77.119 & \idsBest{77.648} & +0.529 & 78.181 & \idsBest{78.548} & +0.367\\
VeRi-Wild 2.0 & 60.256 & \idsBest{62.726} & +2.470 & 63.262 & \idsBest{65.372} & +2.109 & 64.362 & \idsBest{66.168} & +1.806\\
VehicleX & 67.830 & \idsBest{69.835} & +2.006 & 70.668 & \idsBest{72.370} & +1.701 & 71.634 & \idsBest{73.101} & +1.467\\
UA-DETRAC & 42.459 & \idsBest{44.040} & +1.581 & 45.608 & \idsBest{46.498} & +0.890 & 47.575 & \idsBest{48.285} & +0.710\\
AI City 2022 T1 & 35.579 & \idsBest{37.406} & +1.828 & 38.092 & \idsBest{39.621} & +1.530 & 39.332 & \idsBest{40.697} & +1.365\\
VRIC & 36.225 & \idsBest{37.447} & +1.222 & 40.393 & \idsBest{41.366} & +0.973 & 42.237 & \idsBest{42.987} & +0.751\\
CityFlow-ReID & 48.103 & \idsBest{50.303} & +2.199 & 51.373 & \idsBest{53.212} & +1.839 & 52.135 & \idsBest{53.687} & +1.552\\
VRAI & 36.002 & \idsBest{36.066} & +0.064 & \idsBest{38.470} & 38.328 & -0.142 & 39.460 & \idsBest{39.568} & +0.108\\
\midrule
All eligible & 51.161 & \idsBest{53.230} & +2.068 & 54.574 & \idsBest{56.101} & +1.527 & 54.364 & \idsBest{55.380} & +1.016\\
Matched eight & 50.082 & \idsBest{51.644} & +1.562 & 53.123 & \idsBest{54.302} & +1.179 & 54.364 & \idsBest{55.380} & +1.016\\
\end{grid}}
The 200-image VeRi pool supports at most 199 centered dimensions. Across eight complete targets, gains were 1.562, 1.179 and 1.016 pp at 64, 128 and 256 dimensions. The 128-dimensional difference on VRAI was negative.
\sub{VeRi-776 follow-up with 400 images}
For each of 100 calibration IDs we kept the original pair and added two distinct images from the test directory (sorted paths, NumPy seed 1321, shuffle seed 576). Calibration and retrieval shared no IDs or image hashes. We kept 100 queries and 1540 gallery images.
\sub{Table S54. VeRi-Wild to VeRi-776 with a new calibration pool}
\begin{grid}{lrrrrrrr}
&\multicolumn{2}{c}{mAP}&\multicolumn{2}{c}{Rank-1}&\multicolumn{2}{c}{Rank-5}&\\
Dimensions & PCA & Net & PCA & Net & PCA & Net & Gain in mAP (pp)\\\midrule
64 &59.798&\idsBest{68.633}&84.000&\idsBest{84.667}&91.667&\idsBest{94.000}&+8.835\\
128 &66.060&\idsBest{72.255}&85.667&\idsBest{87.333}&92.333&\idsBest{94.000}&+6.195\\
256 &70.614&\idsBest{74.962}&87.667&\idsBest{88.000}&94.000&\idsBest{95.667}&+4.349\\
\end{grid}
\sub{Table S55. VeRi-Wild to VeRi-776 by seed at 256 dimensions}
\begin{grid}{lrrrrr}
Seed & PCA mAP & Net mAP & Gain (pp) & PCA Rank-1 & Net Rank-1\\\midrule
2027 &69.462&\idsBest{73.601}&+4.139&\idsBest{88}&87\\
3407 &71.724&\idsBest{75.510}&+3.786&87&\idsBest{88}\\
7777 &70.655&\idsBest{75.776}&+5.121&88&\idsBest{89}\\
\end{grid}
The 256-dimensional mAP gain had a paired 95\% interval of [2.820, 6.095] pp (2000 identity draws after seed averaging, seed 1321). Centered rank was 399 before suppression and 395 afterward. Double-precision replay differed by less than 0.000014 pp per query at 256 dimensions. The 64-dimensional maximum was 0.2004 pp. This follow-up changes only the VeRi pool.
\par\endgroup

\panel{S31 \quad H \quad Reproduction index}{From each claim to the underlying comparisons}
\sub{Table S56. Transfer protocols, diagnostics and implementation map}
Paths start under \texttt{Exp\_Debug/} in the project repository. Experiment numbers identify analysis series. A row may reuse the same model, draw or gallery as another row.
\begin{grid}{lll}
Pages & Question & Code or experiment series\\\midrule
S1--S2 & Eligibility and duplicate crops & P841--P900\\
S3--S6 & Isolated and marginal mAP & \texttt{p1151, p1321, p1401}\\
S7--S8 & Pair errors and verified directions & \texttt{p1501, p1303}\\
S9--S11, S20 & Reweighting fixed edges & \texttt{ids\_density}\\
S12--S14 & Agreement, scores and shrinkage & \texttt{p1506, p1304}\\
S15--S17 & Baselines, votes and timing & \texttt{p1302, ids\_family}\\
S18--S19 & Global and local scatter & \texttt{p1505} and S18 extension\\
S21--S24 & External and locked comparisons & S21 fits and S22--S24 protocols\\
S25--S26 & Timing and traffic & \texttt{p1301.sh, p1501}\\
S27--S28 & Sampling and galleries & P901--P1127, \texttt{p1251}\\
S29--S30 & Historical comparisons & \texttt{stage1.py, compression.py}$^*$\\
S32--S33 & Camera offsets & \texttt{camera\_ids}\\
S34--S35 & Direction tests and selection & \texttt{ids\_quadrants, codime, cf\_rank}\\
S36--S38 & Transfer and controls & \texttt{ids\_transfer, ids\_transfer\_ext}\\
\end{grid}
$^*$ These two scripts are in the supplementary source package.
\sub{Reconstructing the per-model tables}
The source package contains the following extracts under \texttt{data/}. Join on target, source, model and seed via the target field and model key. Compute differences before rounding.

\textbf{S6, ranking.} In \texttt{directions.csv}, subtract chance from isolated mAP and subtract residual mAP from intact mAP. The only positive marginal change was on VRU for VeRi-776 DINOv2, seed 2027.

\textbf{S6, weighting.} In \texttt{pair\_intervention.csv}, subtract B\_ids from B\_cap. Multiply the noise difference by 100 and the spectral error difference by 1000. B\_cap applies both the margin and the cap.

\textbf{S6, agreement.} In \texttt{agreement\_means.csv}, shared and weak correspond to High and Low. Compare the means over 20 draws. These pools differ from the single-draw weighting experiment.

\textbf{S11, density.} In \texttt{density\_means.csv}, compare D1 with S and D4 with Vote on each of the 27 rows. Group by target before taking the six-target mean. The geometry columns use the number of offline heads as a suffix.

\sub{Project repository}
\url{https://gitee.com/robertwangwang/Dinov3ForMBR}

Use the repository README for the training and evaluation setup. Match the source model and seed on S21 to the split on S1 before comparing scores. Dataset access follows the cited providers' terms.

For S34, sum \texttt{Q2\_first12} and \texttt{Q2\_total} in \texttt{ids\_quadrants\_v1\_leading.csv} over draws with Q2 cases. Recomputing query-level intervals requires the original predictions.

\panel{S32 \quad H \quad Retrospective camera controls}{Can camera offsets explain the IDS-S gains?}
\textbf{IDS-S won all 36 matched comparisons without camera labels.} Each comparison uses the same checkpoint, unit descriptors, 20 draws of 400 calibration crops and fixed gallery. We average within a checkpoint before giving each checkpoint equal weight. These 36 comparisons form the fixed-camera subset of the 54 diagnostic comparisons. They reuse models and data.
\sub{Table S57. Cross-dataset retrieval with equal projection ranks}
Each entry gives mAP / Rank-1 (\%). HD denotes RoundaboutHD. The last column counts checkpoints where IDS-S beat Camera in mean mAP. Raw uses no projection.
\begin{grid}{lcrrrc}
Target & Rank & Raw & Camera & IDS-S & Wins\\\midrule
HD &3&60.025 / 74.889&61.659 / 75.967&\idsBest{63.841 / 77.007}&18/18\\
VRIC &4&38.974 / 29.981&39.907 / 31.113&\idsBest{40.457 / 31.333}&9/9\\
CityFlow &4&46.304 / 65.993&46.447 / 66.322&\idsBest{47.521 / 67.180}&9/9\\
\end{grid}
\sub{Table S58. Target mAP and rank gains over camera projection (pp)}
Paired 95\% intervals resample query identities 2000 times with models, draws and gallery fixed. Each identity supplies one query. Intervals are unadjusted across comparisons.
\begin{grid}{lrrrr}
Target & mAP gain & 95\% interval & Rank-1 gain & 95\% interval\\\midrule
HD &+2.182&[1.753, 2.636]&+1.041&[0.417, 1.719]\\
VRIC &+0.550&[0.391, 0.710]&+0.220&[0.038, 0.420]\\
CityFlow &+1.074&[0.528, 1.624]&+0.859&[0.227, 1.608]\\
\end{grid}
\sub{How we estimated camera offsets}
For each represented camera $c$, let $\mu_c$ be its mean calibration descriptor. Form a matrix with one row per camera, $(\mu_c-\bar\mu)^\top$, where $\bar\mu$ weights all $C$ cameras equally. Camera uses the leading $k=\min(4,C-1)$ right singular vectors as columns of $U_c$. IDS-S uses the leading $k$ directions $U_s$ of its weighted reciprocal-neighbor scatter. Both return the unit vector along $(I-UU^\top)x$. Only Camera uses camera IDs to fit the projection. Neither projection needs a camera ID at inference.
 
Four HD cameras permit at most three independent offsets. At its usual rank four, IDS-S reaches 63.950\% mAP on HD. The three-direction control isolates the choice of directions. The offset estimate adapts the idea of Vidit et al. [45] to unbalanced vehicle samples. Camera means can therefore also reflect which vehicles each camera sees.
\sub{Populations and checks}
The internal splits on S1 contain 150, 2811 and 66 queries respectively. CityFlow uses training images. Each source contributes DINOv2, independent DINOv3 and the first jointly trained DINOv3 head at seeds 2027, 3407 and 7777. All sites use VeRi-776 models. HD also uses VeRi-Wild models. Calibration and evaluation share neither recorded vehicle IDs nor image hashes. VRU lacks camera IDs in our manifest.

\panel{S33 \quad H \quad Retrospective camera controls}{What remains after camera projection?}
\textbf{Residual IDS-S directions improved retrieval on HD and VRIC.} We projected the original IDS-S basis away from the camera span and orthonormalized the remainder. Removing both spans by QR decomposition suppresses $2k$ directions in total. We kept the original neighborhood graph fixed. The same procedure with principal components or random Gaussian vectors controls for the extra dimensions removed.
\sub{Table S59. Adding $k$ target directions to camera projection}
The first four scores are mAP (\%). The last columns compare the combined camera and IDS-S projection with Camera alone using the paired procedure on S32.
\begin{grid}{lrrrrrr}
Target & Camera & + Random & + PCA & + IDS-S & Gain (pp) & 95\% interval\\\midrule
HD &61.659&61.664&63.545&\idsBest{64.394}&+2.735&[2.308, 3.184]\\
VRIC &39.907&39.906&39.616&\idsBest{40.105}&+0.198&[0.112, 0.291]\\
CityFlow &46.447&46.444&43.296&\idsBest{46.620}&+0.173&[$-0.331$, 0.695]\\
\end{grid}
The reverse comparison matters for deployment. Relative to IDS-S alone, joint removal gained 0.553 pp on HD but lost 0.352 on VRIC and 0.901 on CityFlow. All nine checkpoints on each of the latter two targets favored IDS-S alone.
\sub{Table S60. Target camera metadata and cross-dataset retrieval}
Overlap is the mean squared cosine of principal angles, $100\|U_s^\top U_c\|_F^2/k$. It measures geometry, not the fraction of retrieval gains explained. We permuted labels within each draw, preserving group sizes. The second permutation is a follow-up sensitivity check.
\begin{grid}{lrrrrr}
&\multicolumn{2}{c}{Overlap with IDS-S (\%)}&\multicolumn{3}{c}{Projection mAP (\%)}\\
Target&True IDs&Shuffle 1&True IDs&Shuffle 1&Shuffle 2\\\midrule
HD &13.36&7.26&\idsBest{61.659}&60.379&60.354\\
VRIC &15.95&15.61&39.907&\idsBest{39.948}&39.877\\
CityFlow &17.46&10.71&\idsBest{46.447}&45.714&45.826\\
\end{grid}
On VRIC the true-label advantage over the first shuffle was $-0.041$ pp [$-0.140$, 0.056]. Random grouping can recover similar directions when the descriptor variance concentrates in a few dimensions.
\sub{Camera-specific normalization}
Following the motivation of Song et al. [44], we also used camera IDs at inference. For cameras with at least two calibration samples we subtracted the camera mean, optionally divided by its coordinate standard deviations (floor $10^{-6}$), then normalized. Other images retained the original vector. Coverage was 100.0\%, 86.3\% and 98.2\% on HD, VRIC and CityFlow. Centering gave 62.587, 30.996 and 45.916\% mAP. Standardization gave 61.079, 22.792 and 41.951\%. Sparse coverage limits this comparison.
\sub{Reproduction}
See \texttt{Exp\_Debug/camera\_ids/} and the supplementary extract \texttt{camera\_means.csv}. Scores use the same gallery filters as S1. Only Vote versus IDS-S on S24 was the primary nighttime test.

\panel{S34 \quad I \quad Retrospective direction audit}{When does an informative direction hurt?}
\textbf{A direction can separate vehicles on its own and still hurt the full ranking.} We tested 54 checkpoint--target combinations on the internal splits in S1, using 20 matched draws of 400 calibration images each. For each draw we scanned the global, local and mixed spectra in the centered calibration span (399 axes each). We excluded eigenvalues at or below $10^{-7}$ times the leading value from the main counts. Repeated observations share identities, checkpoints and often similar axes.

\sub{Two measurements per unit direction $u$}
For each valid positive $p$ of query $q$, compare $|u^\top(q-p)|$ with the distance to each of 64 sampled different-vehicle negatives. The win rate $D$ gives half credit to ties and averages first within queries. Let $\Delta$ be the change in mAP in percentage points (pp) after removing $uu^\top x$ from each unit vector $x$, normalizing again and ranking the full gallery. Positive $\Delta$ means the direction hurt retrieval.

We tested $D>0.52$ jointly with $\Delta<-0.05$ (Q1, useful) or $\Delta>0.05$ (Q2, harmful). For Q3 and Q4 the same two effects require equivalence, $0.48<D<0.52$, by two one-sided tests. We took the largest component $p$-value from paired query-level one-sided $t$ tests and applied Holm correction at 5\% across four hypotheses per intervention within each draw and checkpoint--target pair, including controls. There is no study-wide correction. No Q3 or Q4 passed. Inconclusive cases remain unassigned.

\sub{Table S61. Supported direction tests by transfer target and spectrum}
\begin{grid}{lrrrrrr}
Target & Active axes & Q1 & Q2 & Q2 in top 12 & Models with Q2 & Four-axis Q2\\\midrule
HD &406,501&1&166&166&9/18&551\\
VRIC &207,308&61&236&236&5/9&181\\
CityFlow &208,571&95&0&0&0/9&0\\
VRU &402,723&120&730&729&18/18&601\\\midrule
Total &1,225,103&277&1,132&1,131&32/54&1,333\\
\end{grid}
Of the 1,132 Q2 observations, 1,131 (99.91\%) occurred in the first 12 positions of their respective spectra. The global, local and mixed bases contributed 482, 213 and 437. Among local axes, 213 of 215 assigned cases were Q2. Conditioning on detectable effects favors directions that change scores appreciably. S35 measures recovery of these cases at a fixed budget.

\sub{Rotation control}
We split the first and last 32 active axes of each spectrum into disjoint groups of four within each end. The last column counts joint deletions among 51,840 groups, excluding rotated copies. For each local group we also rotated its orthonormal basis $U$ by a random orthogonal matrix $R$. Across the 64 tested local axes, the number with $\Delta<0$ changed in 960 of 1,080 draws (88.89\%). Yet $(UR)(UR)^\top=UU^\top$. The largest absolute change in joint removal gain was below 0.0091 pp. The identity is exact in real arithmetic. The empirical comparison includes finite precision and ranking ties.

\panel{S35 \quad I \quad Retrospective direction selection}{Can unlabeled scores locate harmful directions?}
\textbf{At a budget of four axes, local eigenvalue order recovered 200 of 213 supported Q2 cases.} We ranked the first 64 local axes per draw (69,120 observations). All 213 local Q2 cases from S34 were in this pool. The reference labels used true identity only for evaluation. Each method selected 4,320 axes overall. Unassigned axes have unknown effects, so we report recall among confirmed cases.

\sub{Three rules using the same 400 unlabeled images}
\textbf{IDS-S} takes the four largest eigenvalues of the rank-weighted local scatter. \textbf{Correlation (Corr)} adapts counterfactual dimension importance estimation (CoDIME) [47] to a shared projection. For each calibration query $q$ and its 20 nearest neighbors $g$, we correlated $(q^\top u)(g^\top u)$ with reciprocal top-20 membership. We averaged over queries, assigned zero to constant feedback and selected the four lowest scores. This adaptation uses no clicks, exposure model or query-specific mask.

\textbf{Counterfactual ranking (CF)} first removes all 64 candidate axes to construct a fixed reciprocal top-five graph in the remaining space. For each original axis we then delete only that axis from the intact features, renormalize, and record the change in average precision against these fixed proxy matches. We exclude self and queries without matches. We select the four largest mean gains. Proxy matches can be wrong.

\sub{Table S62. Harmful discriminative directions recovered per target}
\begin{grid}{lrrrr}
Target & Available & Corr & CF & IDS-S\\\midrule
HD &1&0&0&\idsBest{1}\\
VRIC &49&0&1&\idsBest{46}\\
CityFlow &0&---&---&---\\
VRU &163&118&66&\idsBest{153}\\\midrule
All &213&118 (55.40\%)&67 (31.46\%)&\idsBest{200 (93.90\%)}\\
\end{grid}
VRU supplies 163 cases. On the three fixed-camera targets combined, IDS-S recovered 47 of 50, with 49 available on VRIC. No recall estimate is possible on CityFlow.

\sub{Table S63. Internal cross-dataset mAP / Rank-1 (\%)}
Unlike Table IV, this comparison includes independent and joint models (18 checkpoints each on HD and VRU, nine each on VRIC and CityFlow). We average draws within checkpoints, then checkpoints equally. The final column gives the IDS-S gain over CF in mAP points with a paired 95\% interval over query identities (2,000 resamples, fixed models and galleries).
\begin{grid}{lrrrrr}
Target & Raw & Corr & CF & IDS-S & Gain [95\% interval]\\\midrule
HD & 60.025/74.89 & 62.527/76.18 & 61.859/75.82 & \idsBest{63.950/77.07} & 2.091 [1.688, 2.522]\\
VRIC & 38.974/29.98 & 38.825/29.82 & 38.792/29.80 & \idsBest{40.457/31.33} & 1.665 [1.517, 1.825]\\
CityFlow & 46.304/65.99 & 46.391/65.63 & 46.150/65.51 & \idsBest{47.521/67.18} & 1.371 [0.761, 1.994]\\
VRU & 37.224/65.50 & 37.586/66.03 & 37.390/65.77 & \idsBest{37.713/66.12} & 0.323 [0.280, 0.365]\\
\end{grid}
\textbf{Scope of the comparison.} IDS-S led the three four-axis rules. Partial whitening changes the entire spectrum. On the same draws, centering and scaling each global coordinate by $(\lambda_i+0.001\lambda_1)^{-1/4}$ before normalization gave 65.146, 42.244, 46.303 and 40.084\% mAP in row order (\texttt{ra\_ids}, configuration wG05). It outperformed IDS-S on three targets. The source package includes both global and mixed results in \texttt{partial\_whitening.csv}.

\panel{S36 \quad J \quad Frozen-encoder transfer}{How consistent are the gains across sites and seeds?}
\textbf{Every transfer direction improved on average.} The largest change was from VeRi-Wild to VeRi-776 (+4.494 points), versus +0.403 in reverse. Without the internal CityFlow split, 71 of 84 comparisons improved and the mean gain was 1.889 points.
\sub{Table S64. Cross-domain mAP (\%) by source and target}
Each row averages seven configurations and three seeds. Wins count positive paired mAP changes. All differences use unrounded values. R1 denotes rank-1 accuracy.
\begin{grid}{llrrrrr}
Source & Target & Raw & IDS & $\Delta$ mAP & $\Delta$ R1 & Wins\\\midrule
VeRi-776 & VeRi-Wild & 32.080 & \idsBest{32.483} & ${+0.403}$ & ${+0.462}$ & 18/21\\
VeRi-Wild & VeRi-776 & 62.602 & \idsBest{67.096} & ${+4.494}$ & ${+1.098}$ & 18/21\\
VeRi-776 & CityFlow & 36.823 & \idsBest{38.014} & ${+1.191}$ & ${+1.136}$ & 20/21\\
VeRi-Wild & CityFlow & 25.170 & \idsBest{28.304} & ${+3.134}$ & ${+2.219}$ & 18/21\\
VeRi-776 & VRIC & 29.522 & \idsBest{30.708} & ${+1.186}$ & ${+1.066}$ & 16/21\\
VeRi-Wild & VRIC & 11.487 & \idsBest{12.958} & ${+1.471}$ & ${+1.121}$ & 19/21\\
\end{grid}
\sub{Table S65. Mean mAP gain by training seed (percentage points)}
Each seed contributes the same six directions per configuration. The rightmost column counts positive changes across all seeds and directions.
\begin{grid}{lrrrrr}
Configuration & 2027 & 3407 & 7777 & Mean & Wins\\\midrule
DINOv3 joint & ${+1.717}$ & ${+1.788}$ & ${+1.567}$ & ${+1.691}$ & 15/18\\
DINOv3 split losses & ${+1.985}$ & ${+1.986}$ & ${+2.173}$ & ${+2.048}$ & 16/18\\
DINOv2 single & ${+3.250}$ & ${+3.230}$ & ${+3.316}$ & ${+3.265}$ & 18/18\\
ResNet-50 + attention & ${+2.331}$ & ${+2.051}$ & ${+2.034}$ & ${+2.139}$ & 18/18\\
DINOv2 + DINOv3 & ${+2.522}$ & ${+3.126}$ & ${+2.626}$ & ${+2.758}$ & 18/18\\
CLIP single & ${+2.007}$ & ${+2.054}$ & ${+2.024}$ & ${+2.028}$ & 18/18\\
CLIP joint & ${-0.027}$ & ${-0.021}$ & ${-0.162}$ & ${-0.070}$ & 6/18\\
Overall & ${+1.969}$ & ${+2.031}$ & ${+1.940}$ & ${+1.980}$ & 109/126\\
\end{grid}
\sub{Protocol for Tables I and II}
For each frozen source checkpoint, the raw and calibrated runs use identical images, filtering and output heads. We draw 400 images without replacement from the target training pool for each of 20 shared draws and average the scores before comparing models. Draws may overlap. Identity and camera fields serve evaluation and split checks only. Each fit uses the same transformation for queries and gallery.
\par
VeRi-776 retains 1,678 queries. The original VeRi-Wild Small split retains 2,988 of 3,000 after excluding queries without a valid match. VRIC retains 2,811 and the local CityFlow-ReID split retains 66. CityFlow uses the training-side split in S1. The seven-configuration comparison is retrospective and separate from the locked comparisons in Section F.
\note{Of 42 configuration--direction combinations, 35 improved for all three seeds, four declined for all three and three changed sign. Seeds share test queries and galleries.}

\panel{S37 \quad J \quad Calibration and deployment domain}{When does the same calibration help?}
\textbf{The deployment domain matters.} In-domain mAP fell in all 48 comparisons. Across domains, 109 of 126 improved. Rank-1 accuracy rose in 5 of 48 and 106 of 126, respectively.
\sub{Table S66. Paired mAP changes within and across datasets}
Paired bars show mAP change in points with in-domain above and cross-domain below. Orange marks losses and teal marks gains. DINOv3 joint has four in-domain targets. Each other model has two. Each target contributes three seeds.
\begin{grid}{lrrcrr}
Configuration & In-domain & Cross-domain & Change & In wins & Cross wins\\\midrule
DINOv3 joint & ${-0.251}$ & ${+1.691}$ & \raisebox{-1pt}{\shortstack[l]{\makebox[11pt][r]{\textcolor{orange!85!black}{\rule{5.522pt}{3pt}}}\rule[-.5pt]{.4pt}{4pt}\makebox[73pt][l]{\textcolor{sea}{\rule{0.000pt}{3pt}}}\\[-1pt]\makebox[11pt][r]{\textcolor{orange!85!black}{\rule{0.000pt}{3pt}}}\rule[-.5pt]{.4pt}{4pt}\makebox[73pt][l]{\textcolor{sea}{\rule{37.202pt}{3pt}}}}} & 0/12 & 15/18\\
DINOv3 split losses & ${-0.214}$ & ${+2.048}$ & \raisebox{-1pt}{\shortstack[l]{\makebox[11pt][r]{\textcolor{orange!85!black}{\rule{4.708pt}{3pt}}}\rule[-.5pt]{.4pt}{4pt}\makebox[73pt][l]{\textcolor{sea}{\rule{0.000pt}{3pt}}}\\[-1pt]\makebox[11pt][r]{\textcolor{orange!85!black}{\rule{0.000pt}{3pt}}}\rule[-.5pt]{.4pt}{4pt}\makebox[73pt][l]{\textcolor{sea}{\rule{45.056pt}{3pt}}}}} & 0/6 & 16/18\\
DINOv2 single & ${-0.259}$ & ${+3.265}$ & \raisebox{-1pt}{\shortstack[l]{\makebox[11pt][r]{\textcolor{orange!85!black}{\rule{5.698pt}{3pt}}}\rule[-.5pt]{.4pt}{4pt}\makebox[73pt][l]{\textcolor{sea}{\rule{0.000pt}{3pt}}}\\[-1pt]\makebox[11pt][r]{\textcolor{orange!85!black}{\rule{0.000pt}{3pt}}}\rule[-.5pt]{.4pt}{4pt}\makebox[73pt][l]{\textcolor{sea}{\rule{71.830pt}{3pt}}}}} & 0/6 & 18/18\\
ResNet-50 + attention & ${-0.238}$ & ${+2.139}$ & \raisebox{-1pt}{\shortstack[l]{\makebox[11pt][r]{\textcolor{orange!85!black}{\rule{5.236pt}{3pt}}}\rule[-.5pt]{.4pt}{4pt}\makebox[73pt][l]{\textcolor{sea}{\rule{0.000pt}{3pt}}}\\[-1pt]\makebox[11pt][r]{\textcolor{orange!85!black}{\rule{0.000pt}{3pt}}}\rule[-.5pt]{.4pt}{4pt}\makebox[73pt][l]{\textcolor{sea}{\rule{47.058pt}{3pt}}}}} & 0/6 & 18/18\\
DINOv2 + DINOv3 & ${-0.234}$ & ${+2.758}$ & \raisebox{-1pt}{\shortstack[l]{\makebox[11pt][r]{\textcolor{orange!85!black}{\rule{5.148pt}{3pt}}}\rule[-.5pt]{.4pt}{4pt}\makebox[73pt][l]{\textcolor{sea}{\rule{0.000pt}{3pt}}}\\[-1pt]\makebox[11pt][r]{\textcolor{orange!85!black}{\rule{0.000pt}{3pt}}}\rule[-.5pt]{.4pt}{4pt}\makebox[73pt][l]{\textcolor{sea}{\rule{60.676pt}{3pt}}}}} & 0/6 & 18/18\\
CLIP single & ${-0.223}$ & ${+2.028}$ & \raisebox{-1pt}{\shortstack[l]{\makebox[11pt][r]{\textcolor{orange!85!black}{\rule{4.906pt}{3pt}}}\rule[-.5pt]{.4pt}{4pt}\makebox[73pt][l]{\textcolor{sea}{\rule{0.000pt}{3pt}}}\\[-1pt]\makebox[11pt][r]{\textcolor{orange!85!black}{\rule{0.000pt}{3pt}}}\rule[-.5pt]{.4pt}{4pt}\makebox[73pt][l]{\textcolor{sea}{\rule{44.616pt}{3pt}}}}} & 0/6 & 18/18\\
CLIP joint & ${-0.471}$ & ${-0.070}$ & \raisebox{-1pt}{\shortstack[l]{\makebox[11pt][r]{\textcolor{orange!85!black}{\rule{10.362pt}{3pt}}}\rule[-.5pt]{.4pt}{4pt}\makebox[73pt][l]{\textcolor{sea}{\rule{0.000pt}{3pt}}}\\[-1pt]\makebox[11pt][r]{\textcolor{orange!85!black}{\rule{1.540pt}{3pt}}}\rule[-.5pt]{.4pt}{4pt}\makebox[73pt][l]{\textcolor{sea}{\rule{0.000pt}{3pt}}}}} & 0/6 & 6/18\\
\end{grid}
\textbf{Matched targets.} For 54 transfers we also have the same configuration and seed trained on the target. For these transfers mAP rose from 43.613 to 45.803\% (45/54). Shared target controls count once in the 48 in-domain results. CityFlow uses the last development checkpoint. The other real sources use final checkpoints.
\sub{Table S67. Contribution of enhancement to transfer mAP (\%)}
The joint DINOv3 experiment recorded only raw and full scores. The other six configurations provide both interventions on the same draws. The last columns compare the enhanced output to suppression alone.
\begin{grid}{lrrrrr}
Configuration & Raw & Suppress & Enhanced & Extra gain & Extra wins\\\midrule
DINOv3 split losses & 35.377 & \idsBest{37.452} & 37.425 & ${-0.026}$ & 3/18\\
DINOv2 single & 38.977 & \idsBest{42.362} & 42.242 & ${-0.121}$ & 3/18\\
ResNet-50 + attention & 26.016 & \idsBest{28.304} & 28.155 & ${-0.149}$ & 3/18\\
DINOv2 + DINOv3 & 38.361 & 41.095 & \idsBest{41.119} & ${+0.024}$ & 6/18\\
CLIP single & 26.296 & \idsBest{28.464} & 28.324 & ${-0.140}$ & 3/18\\
CLIP joint & \idsBest{27.914} & 27.825 & 27.844 & ${+0.020}$ & 4/18\\
Overall & 32.157 & \idsBest{34.250} & 34.185 & ${-0.065}$ & 22/108\\
\end{grid}
\textbf{One retrieval vector.} DINOv2 and single CLIP use one head. The dual encoder uses both for voting and retains DINOv2 for retrieval. Four-head models use the first head after offline voting. The ResNet-50 model follows Strength in Diversity [5] with camera conditioning off. The DINOv3 split-loss model assigns classification and triplet losses to different heads.
\par
All variants suppress four directions. Enhancement adds half the projection of the residual onto 16 further directions before normalization. The four-head variant is IDS-Net. One- and two-head variants adapt the graph to the available outputs.
\note{Suppression alone improved 93/108 transfers. Enhancement improved 94/108 over raw but only 22/108 over suppression. Its mean incremental change was $-0.065$ points.}

\panel{S38 \quad J \quad Transfer references and auxiliary sources}{What does calibration require at the target site?}
\textbf{IDS fits a projection without updating the encoder.} Each fit uses 400 unlabeled target images. Published domain adaptation methods provide context for the target training requirement.
\sub{Table S68. Published and measured cross-domain mAP (\%)}
The first two rows use VehicleID as the source for both targets. The last two rows transfer from VeRi-Wild to VeRi-776 and from VeRi-776 to VeRi-Wild Small. Only the last two rows share source models and evaluation code.
\begin{grid}{llcrr}
Method & Source & Target training & VeRi-776 & Wild Small\\\midrule
Zhou et al. [20] & VehicleID & Yes & 37.80 & 31.40\\
CORE-ReID V2 [21] & VehicleID & Yes & 49.50 & 40.20\\\midrule
Joint DINOv3, raw & Other dataset & No & 64.810 & 39.074\\
Joint DINOv3, IDS-Net & Other dataset & No & \idsBest{69.738} & \idsBest{39.150}\\
\end{grid}
Zhou et al. report dual-level viewpoint learning in their Table 6. Nguyen et al. report CORE-ReID V2 in Tables 6 and 7. Both use unlabeled target data for training. Model initialization and source populations differ across studies.
\sub{Table S69. Auxiliary source transfer and within-source checks}
Each transfer row averages three seeds on four real targets. VehicleX supplies synthetic vehicles. UA-DETRAC supplies tracks. The final three rows evaluate held-out synthetic identities or time-separated retrieval within video sequences.
\begin{grid}{llrrrr}
Source & Evaluation & Raw mAP & IDS mAP & Gain (pp) & Wins\\\midrule
VehicleX & Transfer, development & 25.532 & \idsBest{25.878} & +0.346 & 12/12\\
VehicleX & Transfer, final & 27.122 & \idsBest{27.661} & +0.539 & 12/12\\
UA-DETRAC & Transfer, development & 46.871 & \idsBest{48.127} & +1.256 & 9/12\\
UA-DETRAC & Transfer, final & 46.195 & \idsBest{47.600} & +1.406 & 9/12\\\midrule
VehicleX & Held out, development & 99.347 & \idsBest{99.353} & +0.006 & 3/3\\
UA-DETRAC & Track, development & 40.279 & \idsBest{40.318} & +0.039 & 1/3\\
UA-DETRAC & Track, final & \idsBest{41.341} & 41.317 & $-0.024$ & 1/3\\
\end{grid}
The UA-DETRAC models share data provenance with VRIC and use VeRi-776 initialization. Their evaluations are separate from the main transfer comparison. Development and final models share training data.
\sub{Reproducing the 231 evaluations}
The supplementary source contains \texttt{data/transfer231.csv}. Group by model, source, target, training seed and checkpoint stage. Each row records raw scores and means across 20 fits. The main comparison has 126 transfer and 48 in-domain rows. The remaining 57 rows appear above. The first 30 evaluations use the joint DINOv3 implementation, and the extension supplies 201 more. See the code index on S31.

\end{document}